\documentclass[letterpaper,twoside,11pt]{article}
\usepackage{amsmath,amssymb,mathtools,amsthm}
\usepackage{array,booktabs,makecell,multirow,tabularx}
\usepackage{graphicx,xcolor,needspace,float,placeins}
\usepackage{tikz}
\usepackage{algorithm,algorithmic}
\let\savedproof\proof
\let\endsavedproof\endproof
\PassOptionsToPackage{hyperfootnotes=false}{hyperref}
\usepackage[preprint]{jmlr2e}
\hypersetup{hidelinks,bookmarksnumbered=true,bookmarksdepth=4,
  bookmarksopen=true,bookmarksopenlevel=1,linktoc=all,
  pdftitle={How Cut Layers and Protocols Shape the Generalization of Split Learning},
  pdfauthor={Yifei Liang, Yan Sun, Peng Wang, Xintong Wang, Liang Ding, Xiaochun Cao and Li Shen}}
\ShortHeadings{Cut Placement and Generalization in Split Learning}{Liang, Sun, Wang, Wang, Ding, Cao and Shen}
\firstpageno{1}

\allowdisplaybreaks[2]
\definecolor{gainblue}{RGB}{0,92,175}
\definecolor{sharedorange}{RGB}{213,94,0}
\newcommand{\gain}[1]{\textcolor{gainblue}{#1}}
\newcommand{\shared}[1]{\textcolor{sharedorange}{#1}}

\theoremstyle{definition}
\newtheorem{assumption}[theorem]{Assumption}
\newtheorem{paperdefinition}[theorem]{Definition}
\let\definition\paperdefinition
\let\enddefinition\endpaperdefinition
\theoremstyle{remark}
\newtheorem{paperremark}[theorem]{Remark}
\let\remark\paperremark
\let\endremark\endpaperremark

\theoremstyle{plain}
\newtheorem{supptheorem}{Theorem}[section]
\newtheorem{supplemma}{Lemma}[section]
\newtheorem{suppproposition}{Proposition}[section]
\newtheorem{suppcorollary}{Corollary}[section]
\theoremstyle{definition}
\newtheorem{suppdefinition}{Definition}[section]
\newtheorem{suppassumption}{Assumption}[section]
\theoremstyle{remark}
\newtheorem{suppremark}{Remark}[section]
\theoremstyle{plain}

\begin{document}
\raggedbottom
\pdfbookmark[0]{Main text}{paper}
\title{How Cut Layers and Protocols Shape the\\
Generalization of Split Learning}
% Keep the seven author blocks aligned without changing the font sizes.
\author{\linespread{0.94}\name Yifei Liang \email liangyf65@mail2.sysu.edu.cn \\
       \addr Shenzhen Campus of Sun Yat-sen University\\
       Shenzhen Loop Area Institute\\
       Shenzhen 518000, China
       \AND
       \name Yan Sun \email sun.yan.95@outlook.com \\
       \addr College of Computing and Data Science\\
       Generative AI Lab\\
       Nanyang Technological University, Singapore
       \AND
       \name Peng Wang \email wangp389@mail.sysu.edu.cn \\
       \addr Shenzhen Campus of Sun Yat-sen University\\
       Shenzhen 518107, China
       \AND
       \name Xintong Wang \email hanfeng.wxt@alibaba-inc.com \\
       \addr Alibaba Group\\
       Hangzhou 310052, China
       \AND
       \name Liang Ding \email liangding.liam@gmail.com \\
       \addr Alibaba Group\\
       Hangzhou 310052, China
       \AND
       \name Xiaochun Cao \email caoxiaochun@mail.sysu.edu.cn \\
       \addr Shenzhen Campus of Sun Yat-sen University\\
       Shenzhen 518107, China
       \AND
       \name Li Shen\thanks{Li Shen is the corresponding author.} \email shenli6@mail.sysu.edu.cn \\
       \addr Shenzhen Campus of Sun Yat-sen University\\
       Shenzhen Loop Area Institute\\
       Shenzhen 518000, China\endgraf}

\setlength{\aftertitskip}{4pt}
\setlength{\interauthorskip}{3.8pt}
\setlength{\aftermaketitskip}{9pt}
\maketitle
\thispagestyle{plain}

\begin{abstract}%
We express each layer's update in split learning as a function of the cut.
With matched initialization, stepsizes and randomness, we prove that exact updates preserve every iterate across cuts in Sequential Split Learning and Split Federated Learning V1 (SFL-V1).
\mbox{SFL-V2} averages only client parameters, so trajectories can differ even with identical client data.
Layer derivatives separate gradient energy from perturbation transfer.
Our on-average \(L_2\) stability analysis accounts for repeated sampling and gives convex and finite-horizon nonconvex generalization bounds without uniformly bounded gradients.
In convex SFL-V2 with \(M\) clients and weak feedback, client gradient energy carries weight \(M^{-2}\) in the squared stability bound but \(M^{-1}\) in the leading optimization residual. Server energy retains full weight.
A Polyak--\L{}ojasiewicz inequality in expectation at the randomized output yields a nonconvex excess-risk bound.
For fixed-design quadratics with \(N\) samples per client, the expected population risk difference between two SFL-V2 cuts is affine in \(1/N\).
In our example, the output rule determines when the risk ranking reverses, while the generalization gaps retain their ordering.
At a fixed budget on AG News, a deeper cut lowers test perplexity with 4,096 records but raises it with 65,536. Validation loss captures this reversal, which training loss misses.
\end{abstract}


\section{Introduction}

A hospital may be able to train the first few layers of an imaging model
locally even when it cannot share its scans or train the full network \citep{poirot2019split}.
Split learning lets a server train the remaining layers by exchanging
activations and gradients with the hospital
\citep{gupta2018distributed,vepakomma2018splithealth}.
The same division of work supports learning on resource-constrained devices
\citep{gao2020iot,wu2023splitwireless} and language model fine-tuning
\citep{lin2024splitlora}.
The layer at which the network is split, or \emph{cut layer}, sets
the client's workload and transmitted activation size.
When several cuts meet the same memory and bandwidth limits, can the
hospital choose the least costly one without sacrificing accuracy at a fixed training budget?

We study this question for Sequential Split Learning (SSL) and two variants
of Split Federated Learning (SFL-V1 and SFL-V2)
\citep{gupta2018distributed,thapa2022splitfed}.
Prior work studies convergence under heterogeneous data and different update schedules \citep{li2023sequentialfed,han2024convergence}.
\citet{dachille2024cutlayer} establish cut invariance for SFL-V1 under matched updates and observe that SFL-V2 accuracy varies with the cut.
What changes in SFL-V2 when a layer moves across the cut, and how does this affect the influence of a single training example on prediction?

For a given model and example, exact backpropagation gives the same gradient at any cut.
To see where the trajectories can diverge, we write each layer's update over a round as a function of the cut.
Consider moving one layer from the shared server to the client side in SFL-V2.
On the server, each client updates the parameters seen by the next.
On the client side, all \(M\) copies of that layer start from the same parameters, and each local update enters the average with weight \(1/M\).
Yet one example can still affect later clients through the server before averaging.
A bound on the full model can obscure how much of the averaging benefit survives this feedback.

Reducing the weight on a layer's gradients can also slow fitting.
A hospital that trains on a small collection of scans may
benefit from limiting the influence of each one. With a larger collection
and the same number of updates, it revisits each scan less often. The
benefit can diminish while the cost of slower fitting remains.

To track the influence of a single example, we follow the forward and backward passes through the cut (Sections~\ref{sec:model} and~\ref{sec:analysis}).
Products of layer Jacobians and derivatives of the server loss separate the gradient energy in each block from the perturbations that pass between them.
Following \citet{lei2025minibatchlocal}, we separate the conditional mean of each sampling indicator from its fluctuation to account for repeated draws.
Bounding gradient energy by the loss \citep{lei2020fine} avoids a uniform gradient bound. For nonconvex losses, we control the growth of perturbations over a finite horizon.
Table~\ref{tab:main-theory-summary} shows how averaging affects the resulting bounds.
In SSL and SFL-V1, the bounds can vary across cuts even when matched updates and a cut-independent output rule yield identical models and risks.

To compare two cuts at the same budget, we fix the output rule and use~\eqref{eq:excess_decomp}.
For cuts with a common empirical minimum, the slower-fitting cut has lower expected population risk exactly when the decrease in the expected signed generalization gap outweighs the increase in expected optimization error.
We derive the exact dependence on sample size for fixed-design quadratics (Section~\ref{sec:main-concrete-cut-cases}) and test whether the preferred cut also changes with sample size in language model fine-tuning (Section~\ref{sec:experiments}).

\begin{table}[!htbp]
\centering
\small
\setlength{\tabcolsep}{4pt}
\renewcommand{\arraystretch}{1.38}
\setlength{\extrarowheight}{2pt}
\setlength{\heavyrulewidth}{0.7pt}
\setlength{\lightrulewidth}{0.35pt}
\renewcommand{\tabularxcolumn}[1]{m{#1}}
\begin{tabularx}{\textwidth}{@{}ll*{2}{>{\centering\arraybackslash}X}@{}}
\toprule
\textbf{Setting} & \textbf{Protocol}
& \textbf{Stability factor} & \textbf{Leading optimization factor}
\tabularnewline
\midrule
\multirow{3}{*}{\textbf{Convex}}
& SSL
& \(\min\{\beta,B_c+B_s\}\)
& \(\eta\min\{\beta,B_c+B_s\}\)
\tabularnewline
& SFL-V1
& \(\gain{\dfrac{\min\{\beta,B_c+B_s\}}{M^2}}\)
& \(\gain{\dfrac{\eta}{M}}\min\{\beta,B_c+B_s\}\)
\tabularnewline
& SFL-V2
& \(\gain{\dfrac{B_c}{M^2}}+\shared{B_s}\)
& \(\eta\left(\gain{\dfrac{B_c}{M}}+\shared{B_s}\right)\)
\tabularnewline
\midrule
\multirow{3}{*}{\textbf{Nonconvex}}
& SSL
& \(\min\{\beta,B_c+B_s\}\)
& \(\eta\beta\min\{\beta,B_c+B_s\}\)
\tabularnewline
& SFL-V1
& \(\gain{\dfrac{\min\{\beta,B_c+B_s\}}{M^2}}\)
& \(\gain{\dfrac{\eta}{M}}\beta\min\{\beta,B_c+B_s\}\)
\tabularnewline
& SFL-V2
& \(\min\left\{\beta,\gain{\dfrac{B_c}{M^2}}+\shared{B_s}\right\}\)
& \(\eta\beta_{L_c}\left(\gain{\dfrac{B_c}{M}}+\shared{MB_s}\right)\)
\tabularnewline
\bottomrule
\end{tabularx}
\caption{Stability and optimization bounds up to universal constants. Blue marks client averaging and orange the shared server.
For \(B_c=B_c(L_c)\), \(B_s=B_s(L_c)\) and \(V\) from~\eqref{eq:common-risk-factors}, stability factors multiply
\(\eta^2VT^{-1}\sum_{t<T}\mathbb E[R_S(\boldsymbol\omega^{(t)})+R(\boldsymbol\omega^{(t)})]\)
in Theorems~\ref{thm:main-convex-stability}, \ref{thm:main-v2-feedback-stability}\textup{(ii)} (weak feedback) and~\ref{thm:main-nonconvex-stability} (finite horizon).
Terms linear in \(\eta\) multiply \(\mathbb E R_S^\ast\) (convex) or \(\mathbb E R_S(\widehat{\boldsymbol\omega})\) (nonconvex squared gradients).
For SFL-V2 these terms use \(B_c,B_s\) in place of \(\min\{B_c,\beta\},\min\{B_s,\beta\}\).}
\label{tab:main-theory-summary}
\end{table}

\Needspace{5\baselineskip}
\noindent\textbf{Contributions.}
\begin{itemize}
\item \textit{From cut placement to model stability.}
We prove that matched exact updates preserve every SSL iterate and every local and averaged SFL-V1 model across cuts (Proposition~\ref{prop:main-exact-cut-invariance}).
In SFL-V2, two cuts can yield different models after one round even with identical client data.
To our knowledge, we are the first to show how client averaging in~\eqref{eq:v2-cut-round-increments} gives client gradient energy different weights in the convex SFL-V2 stability and optimization bounds.
Its weight in the squared stability bound is \(O(1/M)\) with feedback and \(O(1/M^2)\) under weak feedback (Theorem~\ref{thm:main-v2-feedback-stability}). The leading optimization residual retains weight \(1/M\).
\item \textit{When stability and excess risk favor different cuts.}
Our excess-risk bounds account for the cost of slower fitting (Corollaries~\ref{cor:main-convex-population-risk} and~\ref{thm:main-nonconvex-population-risk}).
The nonconvex result uses a Polyak--\L{}ojasiewicz (PL) inequality in expectation at the randomized output.
Proposition~\ref{prop:reversal} gives a necessary and sufficient condition for two cuts to reverse their risk ordering on fixed-design quadratics. In our example, the more stable cut loses its risk advantage as reuse falls, despite a smaller expected generalization gap.
\item \textit{Cut selection at a fixed training budget.}
In a six-layer linear model, a deeper cut reduces replacement distance but slows fitting and raises excess risk.
At a fixed budget on AG News, test perplexity favors the deeper cut with 4,096 records and the shallower cut with 65,536. With fewer records, the validation curves cross while both losses are still falling (Section~\ref{sec:experiments}).
\end{itemize}

\section{Related Work}
\label{sec:related-work}

\textit{Split learning and cut placement.}
Split learning keeps raw data local \citep{vepakomma2018splithealth} and can reproduce centralized backpropagation under matched initialization and sample order \citep{gupta2018distributed}.
SplitFed adds federated averaging \citep{mcmahan2017communication}, using server replicas in SFL-V1 and a shared server in SFL-V2 \citep{thapa2022splitfed}.
\citet[Appendix~A]{li2023sequentialfed} relate SSL and SFL-V1 to sequential and parallel federated updates, respectively. \citet{han2024convergence} study convergence under different client and server update schedules.
Other studies address wireless resource allocation \citep{wu2023splitwireless}, adaptive client clustering \citep{liao2024parallelsfl}, and the joint choice of cut and aggregation interval in hierarchical SFL \citep{lin2025hierarchical}.
With heterogeneous labels, the order in which the server processes clients can affect catastrophic forgetting \citep{tirana2026forgotten}.
\citet{dachille2024cutlayer} show that SFL-V1 reproduces FedAvg updates across cuts under matched conditions and observe that SFL-V2 accuracy varies with the cut.

\smallskip
\noindent\textit{Stability and generalization.}
Stability links generalization to the effect of replacing one example \citep{bousquet2002stability}.
SGD analyses use smoothness and Lipschitz continuity \citep{hardt2016train}. For bounded losses, uniform stability yields high-probability guarantees \citep{feldman2019high}.
Smooth nonnegative losses control gradient energy \citep{srebro2010smoothness}, allowing on-average stability bounds without uniformly bounded gradients \citep{lei2020fine}.
The PL condition can link convergence to stability \citep{charles2018stability,lei2021sharper}. We use it only to bound the nonconvex empirical optimization gap at \(\widehat{\boldsymbol\omega}\).
In local SGD, periodic averaging reduces communication \citep{stich2018local}. Separating the sampling mean and variance reveals how averaging improves stability \citep{lei2025minibatchlocal}.
Federated studies examine heterogeneity \citep{sun2024understanding}, communication frequency \citep{sefidgaran2023lessons} and local inconsistency \citep{sun2023fedinit}. Libra uses model stability and gradient norms to bound excess risk \citep{zeng2024understanding}.

Local SGD averages every layer. In SFL-V2, the shared server can pass a perturbation to later clients before the client blocks are averaged. Even for convex losses, the Euclidean distance between two models can grow over a round. We show how weighting the client block more heavily controls this growth and separates the effects of averaging and transfer across the cut.

% Keep display spacing local to the mathematical sections.
\begingroup
\newcommand{\splitdisplayskip}[1]{%
  \setlength{\abovedisplayskip}{#1 plus 2pt minus 1pt}%
  \setlength{\belowdisplayskip}{\abovedisplayskip}}
\splitdisplayskip{7.5pt}
\setlength{\abovedisplayshortskip}{0pt plus 2pt}
\setlength{\belowdisplayshortskip}{4pt plus 2pt minus 1pt}
\setlength{\jot}{2.5pt}
\setlength{\textfloatsep}{11pt plus 2pt minus 2pt}
\section{Preliminaries}
\label{sec:preliminaries}

%==================================================
\subsection{Problem Setup}
\label{sec:setup}

Consider \(M\) clients indexed by
\(\mathcal M=\{1,\ldots,M\}\). Client \(m\) holds data drawn from a local
distribution \(\mathcal D_m\) on \(\mathcal Z=\mathcal X\times\mathcal Y\),
with each sample written as \(z=(x,y)\).
For equal local sample sizes and client weights, the population risks are
\begin{equation}
\label{eq:pop_risk}
R_m(\boldsymbol\omega)=\mathbb E_{Z\sim\mathcal D_m}f(\boldsymbol\omega;Z),
\quad R(\boldsymbol\omega)=\frac1M\sum_m R_m(\boldsymbol\omega).
\end{equation}

Let $\boldsymbol\omega^\ast\in\arg\min R$ and \(S=(S_1,\ldots,S_M)\), where
\(S_m=\{Z_{im}\}_{i=1}^{N}\) and \(Z_{im}\sim\mathcal D_m\). Define
\begin{equation}
\label{eq:emp_risk}
R_{S_m}(\boldsymbol\omega)=\frac1N\sum_i f(\boldsymbol\omega;Z_{im}),
\quad R_S(\boldsymbol\omega)=\frac1M\sum_m R_{S_m}(\boldsymbol\omega).
\end{equation}
Write $\boldsymbol\omega_S^\ast\in\arg\min R_S$ and
$R_S^\ast=R_S(\boldsymbol\omega_S^\ast)$.

A randomized algorithm \(\mathcal A\) has expected generalization and optimization errors
\begin{align}
\epsilon_{\rm gen}&=\mathbb E[R(\mathcal A(S))-R_S(\mathcal A(S))],
\label{eq:generalization-error-definition}\\
\epsilon_{\rm opt}&=\mathbb E[R_S(\mathcal A(S))-R_S^\ast].
\label{eq:optimization-error-definition}
\end{align}
The population excess risk decomposes exactly as
\begin{equation}
\label{eq:excess_decomp}
\mathbb E[R(\mathcal A(S))-R(\boldsymbol\omega^\ast)]
=\epsilon_{\rm gen}+\epsilon_{\rm opt}
+\mathbb E[R_S^\ast-R(\boldsymbol\omega^\ast)].
\end{equation}
Since $R_S^\ast\le R_S(\boldsymbol\omega^\ast)$ and
$\mathbb E R_S(\boldsymbol\omega^\ast)=R(\boldsymbol\omega^\ast)$, the last term
is nonpositive, so $\epsilon_{\rm gen}+\epsilon_{\rm opt}$ upper-bounds the expected population excess risk.

%==================================================
\subsection{Split Model and Elementary Update}
\label{sec:model}

An \(L\)-layer model with cut
\(L_c\in\{1,\ldots,L-1\}\) computes
\begin{equation}
\label{eq:layer_recursion}
a^i=g_i(W^i,a^{i-1}),
\qquad i=1,\ldots,L,
\end{equation}
where \(a^0=x\) and
\(\boldsymbol\omega=(W^1,\ldots,W^L)\). The cut assigns
\(\boldsymbol\omega_c=(W^1,\ldots,W^{L_c})\) to the client and
\(\boldsymbol\omega_s=(W^{L_c+1},\ldots,W^L)\) to the server.
With client representation \(a^{L_c}=h_{L_c}(\boldsymbol\omega_c;x)\)
and server network \(h_s\), the sample loss is
\begin{equation}
\label{eq:compositional_loss}
f(\boldsymbol\omega;z)
=
\ell\!\left(
h_s\!\left(
\boldsymbol\omega_s;
h_{L_c}(\boldsymbol\omega_c;x)
\right),y
\right).
\end{equation}

Given \(z=(x,y)\), the server returns the loss gradient with respect to the client representation.
Let \(J_c=\partial h_{L_c}/\partial\boldsymbol\omega_c\). We use Euclidean distances for vectorized parameters and induced operator norms for Jacobians. The block gradients are
\begin{equation}
\label{eq:compact_grads}
\mathbf g_c
=J_c^\top\nabla_{a^{L_c}}\ell\!\left(h_s(\boldsymbol\omega_s;a^{L_c}),y\right),\qquad
\mathbf g_s
=\nabla_s\ell\!\left(h_s(\boldsymbol\omega_s;a^{L_c}),y\right).
\end{equation}
For \(1\le i\le L_c\), the chain rule gives
\begin{equation}
\label{eq:client-layer-sensitivity}
\left\|\frac{\partial a^{L_c}}{\partial W^i}\right\|_2
\le
\left(\prod_{j=i+1}^{L_c}
\left\|\frac{\partial g_j}{\partial a^{j-1}}\right\|_2\right)
\left\|\frac{\partial g_i}{\partial W^i}\right\|_2.
\end{equation}
The empty product at $i=L_c$ equals one, and \(\nabla_c,\nabla_s\) differentiate with respect to \(\boldsymbol\omega_c,\boldsymbol\omega_s\). Both gradients are evaluated at the current model before updating with stepsize \(\eta\ge0\):
\begin{equation}
\label{eq:elem_update}
\boldsymbol\omega_c^+=\boldsymbol\omega_c-\eta\mathbf g_c,
\qquad
\boldsymbol\omega_s^+=\boldsymbol\omega_s-\eta\mathbf g_s,
\end{equation}
which equals \(\boldsymbol\omega^+=\boldsymbol\omega-\eta\nabla f(\boldsymbol\omega;z)\) on the complete model.

%==================================================
\subsection{Algorithms}
\label{sec:alg}
\label{sec:main-cut-layer-geometry}

We study SSL \citep{gupta2018distributed} and SplitFed \citep{thapa2022splitfed} with the following update rules. We use \eqref{eq:elem_update} with a common stepsize \(\eta\), equal aggregation weights and data-independent initialization \(\boldsymbol\omega^{(0)}\).
The round anchor \(\boldsymbol\omega^{(t)}\) is the full model at the start of round \(t\in\{0,\ldots,T-1\}\).
In each round, \(\pi_t\) orders clients uniformly without replacement, independently of the data, initialization and past rounds.

\Needspace{4\baselineskip}
Each client \(\pi_t(j)\) takes \(K\) consecutive local steps. At each step it draws one of its \(N\) indices uniformly with replacement, independently of the data and prior history (Figure~\ref{fig:protocols}).

\begin{figure}[!t]
\centering
% Vector schematic used in Figure 1.
\includegraphics[width=\textwidth]{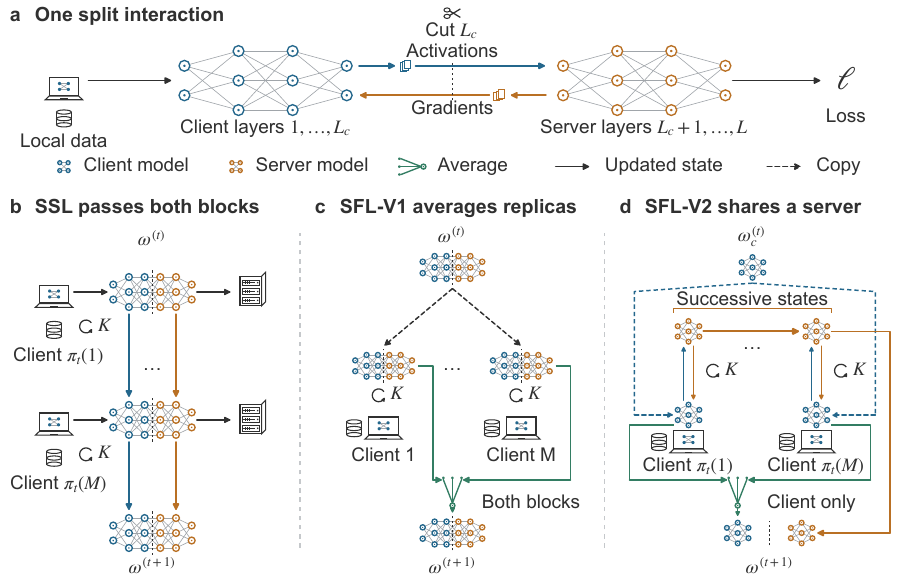}

\caption{One round of split learning. (a) Clients send activations and receive gradients. (b) SSL passes both blocks to the next client. (c) SFL-V1 averages both blocks of parallel replicas. (d) SFL-V2 averages client blocks and updates one server sequentially. Solid and dashed arrows indicate updates and copies, respectively. Each loop represents \(K\) local steps.}
\label{fig:protocols}
\end{figure}

\noindent\textit{SSL}.
Both blocks start at \(\boldsymbol\omega^{(t)}\), traverse \(\pi_t\) with \(K\) steps per client, and form \(\boldsymbol\omega^{(t+1)}\) at the end of the round.

\noindent\textit{SFL-V1}.
Each client trains a full replica from \(\boldsymbol\omega^{(t)}\) for \(K\) steps in parallel, and both blocks are averaged:
\begin{equation}
\label{eq:protocol-v1-round-update}
\boldsymbol\omega_c^{(t+1)}=\frac1M\sum_{m=1}^{M}\boldsymbol\omega_{c,m},
\qquad
\boldsymbol\omega_s^{(t+1)}=\frac1M\sum_{m=1}^{M}\boldsymbol\omega_{s,m}.
\end{equation}

\noindent\textit{SFL-V2}.
Clients start from \(\boldsymbol\omega_c^{(t)}\) and take \(K\) steps each in order \(\pi_t\). The server starts at \(\boldsymbol\omega_s^{(t)}\) and carries its state across clients. We average the client endpoints and keep the final server state \(\boldsymbol\omega_s\).
\begin{equation}
\label{eq:protocol-v2-round-update}
\boldsymbol\omega_c^{(t+1)}=\frac1M\sum_{m=1}^{M}\boldsymbol\omega_{c,m},
\qquad
\boldsymbol\omega_s^{(t+1)}=\boldsymbol\omega_s.
\end{equation}

\Needspace{6\baselineskip}
\begin{proposition}[Cut invariance of SSL and SFL-V1]
\label{prop:main-exact-cut-invariance}
Under the exact split update \eqref{eq:elem_update}, consider two cuts
\(L_c,L_c'\) of the same full network with matched initialization, stepsize
and training randomness. With the full parameters written in the same order,
SSL and SFL-V1 satisfy, for \(t=0,\ldots,T\),
\begin{equation}
\label{eq:exact-cut-trajectories}
\boldsymbol\omega_{\rm SSL}^{(t)}(L_c)
=\boldsymbol\omega_{\rm SSL}^{(t)}(L_c'),\qquad
\boldsymbol\omega_{\rm V1}^{(t)}(L_c)
=\boldsymbol\omega_{\rm V1}^{(t)}(L_c').
\end{equation}
These equalities hold after each SSL interaction and for each pair of corresponding
full-model replicas during local training in SFL-V1.
\end{proposition}

Each step~\eqref{eq:elem_update} updates the full model. SSL passes both blocks together, and SFL-V1 averages them with identical weights.
For SFL-V2, let \(\mathbf g_{c,q}(L_c),\mathbf g_{s,q}(L_c)\) denote the block gradients at interaction \(q\).
Summing~\eqref{eq:elem_update} over a round and applying~\eqref{eq:protocol-v2-round-update} gives
\begin{equation}
\label{eq:v2-cut-round-increments}
\boldsymbol\omega_c^{(t+1)}-\boldsymbol\omega_c^{(t)}
=-\frac{\eta}{M}\sum\nolimits_{q=1}^{MK}\mathbf g_{c,q}(L_c),\qquad
\boldsymbol\omega_s^{(t+1)}-\boldsymbol\omega_s^{(t)}
=-\eta\sum\nolimits_{q=1}^{MK}\mathbf g_{s,q}(L_c).
\end{equation}
Moving a layer to the client side changes the coefficient of its gradient sum from \(-\eta\) to \(-\eta/M\).
Consider a scalar parameter \(\theta\ne0\) between identity layers, with loss \(\theta^2/2\).
With \(M=2\), \(K=1\), \(0<\eta<1\) and identical client data, one round gives \((1-\eta)\theta\) by client averaging and \((1-\eta)^2\theta\) by sequential server updates.
Scaling client steps by \(M\) cancels the averaging factor. The two clients still evaluate gradients at the same anchor, whereas the server uses successive iterates.

%==================================================
\splitdisplayskip{6pt}
\subsection{Stability and Generalization}
\label{sec:stability-generalization-prelim}

The observations \(Z_{im}\sim\mathcal D_m\) are mutually independent, with possibly different client distributions. Let \(S'\) be an independent copy of \(S\), and form the neighboring dataset
\begin{equation}
\label{eq:neighboring-dataset}
S^{(im)}=S\text{ with }Z_{im}\text{ replaced by }Z'_{im}.
\end{equation}
The two runs share algorithmic randomness independent of \((S,S')\). On client \(m\), each draw selects index \(i\) with conditional probability \(1/N\), even after earlier selections.

\begin{definition}[On-average \(L_2\) model stability, adapted from {\citealp[Def.~4]{lei2020fine}}]
\label{def:on-average-l2-stability}
For a randomized algorithm \(\mathcal A\), define its mean squared output distance by
\begin{equation}
\label{eq:on-average-l2-stability}
\Delta_{\mathcal A}^2
:=\frac1{MN}\sum\nolimits_{m=1}^{M}\sum\nolimits_{i=1}^{N}
\mathbb E_{S,S',\mathcal A}
\left\|\mathcal A(S)-\mathcal A(S^{(im)})\right\|_2^2.
\end{equation}
We call \(\mathcal A\) \(\varepsilon_{\mathcal A}\)-stable if
\(\Delta_{\mathcal A}^2\le\varepsilon_{\mathcal A}\).
\end{definition}

\begin{lemma}[Generalization via stability, adapted from {\citealp[Theorem~2(b)]{lei2020fine}}]
\label{lem:smooth-stability-to-generalization}
Let \(S,S'\), and \(S^{(im)}\) be constructed as above, and let
\(\mathcal A\) be any randomized algorithm. Suppose the loss is nonnegative
and satisfies Assumption~\ref{ass:smooth} and the loss self-bound in
Remark~\ref{rmk:main-constant-roles}, with \(\mathcal A(S)\) and
\(\mathcal A(S^{(im)})\) in its domain. If the expected training risk and
\(\Delta_{\mathcal A}^2\) are finite, then so is the expected population risk,
and for every \(\gamma>0\),
\begin{equation}
\label{eq:smooth-stability-to-generalization}
\epsilon_{\rm gen}
\le\frac{\beta}{\gamma}\mathbb E R_S(\mathcal A(S))
+\frac{\beta+\gamma}{2}\Delta_{\mathcal A}^2.
\end{equation}
\end{lemma}

Combining Lemma~\ref{lem:smooth-stability-to-generalization} with empirical optimization control via \eqref{eq:excess_decomp} yields our excess-risk bounds (using an expected PL inequality in the nonconvex case).

%====================================================================
%====================================================================
\section{Theoretical Analysis}
\label{sec:analysis}

%====================================================================
\subsection{Basic Assumptions}
\label{sec:ass}

We use smoothness and derivative bounds to track how perturbations propagate within and between the client and server parameter blocks. For optimization and excess-risk results, the initial distances and risks appearing in the bounds are assumed finite. Generalization and excess-risk bounds also require \(\mathbb E R(\boldsymbol\omega^{(0)})<\infty\), and any bound containing \(1/\eta\) assumes \(\eta>0\). On each analysis region, the loss is nonnegative and obeys the assumptions below.

\begin{assumption}[Loss \(\beta\)-smoothness]
\label{ass:smooth}
For a fixed cut \(L_c\), let \(\Omega_{L_c}\subseteq\mathbb R^d\)
be a deterministic convex product region containing all iterates and auxiliary
states used in the analysis. For optimization and excess risk, also require
\(\boldsymbol\omega_S^\ast,\boldsymbol\omega^\ast\in\Omega_{L_c}\).
For every \(z\in\mathcal Z\), the loss satisfies
\begin{equation}
\label{eq:pointwise-smoothness}
\|\nabla f(\boldsymbol\omega;z)
-\nabla f(\boldsymbol\omega';z)\|_2
\le
\beta\|\boldsymbol\omega-\boldsymbol\omega'\|_2,
\qquad
\boldsymbol\omega,\boldsymbol\omega'\in\Omega_{L_c}.
\end{equation}
The self-bound requirements in Remark~\ref{rmk:main-constant-roles} also apply.
\end{assumption}

\begin{assumption}[Gradient and Jacobian bounds]
\label{ass:cut-layer-regularity}
For every \(z\in\mathcal Z\) and
\(\boldsymbol\omega,\boldsymbol\omega'\in\Omega_{L_c}\), let
\(a=h_{L_c}(\boldsymbol\omega_c;x)\) and
\(a'=h_{L_c}(\boldsymbol\omega_c';x)\), and define
\(\phi(\boldsymbol\omega_s,a):=
\ell(h_s(\boldsymbol\omega_s;a),y)\).
There exist finite constants
\(\Lambda_{L_c}\ge0\), \(L_a(L_c)>0\), \(L_s(L_c)>0\),
\(L_{sa}(L_c)\ge0\), and \(\beta_c(L_c)\ge0\) such that
\begin{equation}
\label{eq:cut-jacobian-bound}
\|D_{\boldsymbol\omega_c}
h_{L_c}(\boldsymbol\omega_c;x)\|_2
\le
\Lambda_{L_c},
\end{equation}
\begin{equation}
\label{eq:cut-block-self-bounding}
\|\nabla_a\phi(\boldsymbol\omega_s,a)\|_2^2\le 2L_a(L_c)\phi(\boldsymbol\omega_s,a),
\qquad
\|\nabla_s\phi(\boldsymbol\omega_s,a)\|_2^2\le 2L_s(L_c)\phi(\boldsymbol\omega_s,a).
\end{equation}
\begin{equation}
\label{eq:cut-block-sensitivity}
\begin{gathered}
\left\{
\begin{aligned}
\|\nabla_a\phi(\boldsymbol\omega_s,a)
-\nabla_a\phi(\boldsymbol\omega_s,a')\|_2
&\le L_a(L_c)\|a-a'\|_2,\\
\|\nabla_s\phi(\boldsymbol\omega_s,a)
-\nabla_s\phi(\boldsymbol\omega_s',a)\|_2
&\le L_s(L_c)\|\boldsymbol\omega_s-\boldsymbol\omega_s'\|_2,
\end{aligned}
\right.\\[4pt]
\left\{
\begin{aligned}
\|\nabla_s\phi(\boldsymbol\omega_s,a)
-\nabla_s\phi(\boldsymbol\omega_s,a')\|_2
&\le L_{sa}(L_c)\|a-a'\|_2,\\
\|\nabla_a\phi(\boldsymbol\omega_s,a)
-\nabla_a\phi(\boldsymbol\omega_s',a)\|_2
&\le L_{sa}(L_c)\|\boldsymbol\omega_s-\boldsymbol\omega_s'\|_2,
\end{aligned}
\right.\\[4pt]
\|\nabla_c f(\boldsymbol\omega_c,\boldsymbol\omega_s;z)
-\nabla_c f(\boldsymbol\omega_c',\boldsymbol\omega_s;z)\|_2
\le\beta_c(L_c)\|\boldsymbol\omega_c-\boldsymbol\omega_c'\|_2.
\end{gathered}
\end{equation}
\end{assumption}

Set \(\lambda_{L_c}:=\Lambda_{L_c}L_{sa}(L_c)\),
\(B_c(L_c):=\Lambda_{L_c}^2L_a(L_c)\), and
\(B_s(L_c):=L_s(L_c)\). Under Assumption~\ref{ass:smooth}, we use the following Lipschitz bound for the full gradient
\begin{equation}
\label{eq:cut-smoothness-envelope}
\beta_{L_c}
:=
\max\!\left\{
\beta,\,
\left\|
\begin{pmatrix}
\beta_c(L_c) & \lambda_{L_c}\\
\lambda_{L_c} & L_s(L_c)
\end{pmatrix}
\right\|_2
\right\}.
\end{equation}
\begin{remark}[Regularity and network scope]
\label{rmk:main-constant-roles}
\label{rmk:main-assumption-scope}
Smoothness can relate gradient energy to the loss \citep{srebro2010smoothness}. On $\Omega_{L_c}$ we require the self-bound $\|\nabla f(\boldsymbol\omega;z)\|_2^2\le 2\beta f(\boldsymbol\omega;z)$, which holds for globally nonnegative, globally $\beta$-smooth losses \citep[Supplement, Lemma~A.1]{lei2020fine}. For convex optimization and excess risk, we also require $\|\nabla R_S(\boldsymbol\omega^{(t)})\|_2^2\le 2\beta(R_S(\boldsymbol\omega^{(t)})-R_S^\ast)$ at every round anchor.
Here $B_c(L_c)$ and $B_s(L_c)$ bound client and server gradient energy, $\lambda_{L_c}$ bounds cross-block sensitivity, and $\beta_{L_c}$ bounds the full-gradient Lipschitz constant. Cut comparisons use a common family of regions and a consistent bounding rule.
With bounded inputs, targets and parameters, deep linear, tanh and softplus networks admit finite derivative bounds under squared loss or softmax cross entropy. ReLU networks satisfy them on bounded regions with fixed activation patterns and preactivations bounded away from zero.
\end{remark}

%====================================================================
%====================================================================
\splitdisplayskip{8.5pt}
\subsection{Convex Results}
\label{sec:main-convex-results}

Assume \(f(\cdot;z)\) is jointly convex in \(\boldsymbol\omega=(\boldsymbol\omega_c,\boldsymbol\omega_s)\) for every \(z\in\mathcal Z\), and output the anchor average \(\mathcal A(S)=\bar{\boldsymbol\omega}:=T^{-1}\sum_{t=0}^{T-1}\boldsymbol\omega^{(t)}\).
Fixing a cut, set $B_c=B_c(L_c)$, $B_s=B_s(L_c)$ and
\begin{equation}
\label{eq:common-risk-factors}
V=\frac{TK}{N}\left(1-\frac1N\right)+\frac{T^2K^2}{N^2},
\end{equation}
capturing the variance and squared mean of local sample reuse.
Although SSL and SFL-V1 trajectories are invariant to the cut (Proposition~\ref{prop:main-exact-cut-invariance}), their upper bounds still reflect the cut-dependent energy constants of Assumption~\ref{ass:cut-layer-regularity}.

\begin{theorem}[Stability of SSL and SFL-V1]
\label{thm:main-convex-stability}
Suppose Assumptions~\ref{ass:smooth} and
\ref{ass:cut-layer-regularity} hold, \(f(\cdot;z)\) is jointly convex for
every \(z\), and \(\eta\beta\le2\). For a sufficiently small universal
constant \(c>0\), assume \(\eta K\beta\le c\) for SFL-V1 and
\(\eta MK\beta\le c\) for SSL.
Then
\begin{equation}
\label{eq:main-convex-stability-direct}
\Delta_{\mathcal A}^2
\lesssim \frac{\eta^2 V}{T}
\sum_{t<T}\mathbb E\bigl[R_S(\boldsymbol\omega^{(t)})+R(\boldsymbol\omega^{(t)})\bigr]
\times\begin{cases}
\min\{\beta,B_c+B_s\}/M^2, & \text{SFL-V1},\\
\min\{\beta,B_c+B_s\}, & \text{SSL}.
\end{cases}
\end{equation}
\end{theorem}

\begin{theorem}[Stability of SFL-V2]
\label{thm:main-v2-feedback-stability}
Suppose Assumptions~\ref{ass:smooth} and \ref{ass:cut-layer-regularity} hold, \(f(\cdot;z)\) is jointly convex for every \(z\), and \(\eta\beta\le2\).
For SFL-V2, let both blocks use the same stepsize \(\eta\) and assume that \(\eta MK\beta_{L_c}\le c\) and \(\eta^2\beta_{L_c}[K(K-1)B_c+MK(MK-1)B_s]\le c\), where \(c>0\) is a sufficiently small universal constant.

\noindent\textup{\textbf{(i) Feedback.}}
If \(\eta MK[\beta_c(L_c)+L_s(L_c)+\lambda_{L_c}]\le c\), then
\begin{equation}
\label{eq:main-convex-stability-v2-feedback}
\begin{aligned}
\Delta_{\rm V2}^2
&\lesssim\frac{\eta^2V}{T}
\sum_{t<T}\mathbb E\bigl[R_S(\boldsymbol\omega^{(t)})+R(\boldsymbol\omega^{(t)})\bigr]\\
&\quad\times\left[B_s+B_c\min\left\{\frac1M,\frac1{M^2}+(\eta KT\lambda_{L_c})^2\right\}\right].
\end{aligned}
\end{equation}

\noindent\textup{\textbf{(ii) Weak feedback.}}
If the condition in \textup{(i)} holds and \(\eta KT\lambda_{L_c}\le c_1/M\) for a sufficiently small universal constant \(c_1>0\), then
\begin{equation}
\label{eq:main-v2-weak-stability-direct}
\Delta_{\rm V2}^2
\lesssim\frac{\eta^2V}{T}
\sum_{t<T}\mathbb E\bigl[R_S(\boldsymbol\omega^{(t)})+R(\boldsymbol\omega^{(t)})\bigr]
\left[\frac{B_c}{M^2}+B_s\right].
\end{equation}
\end{theorem}

\begin{remark}[Client averaging and server feedback]
\label{rmk:main-convex-stability-comparison}
\citet[Theorem~9]{lei2025minibatchlocal} analyze local SGD on a shared dataset. Here only one client holds the replaced record. Averaging its contribution in SFL-V1 gives the $M^{-2}$ factor in Theorem~\ref{thm:main-convex-stability}, absent in SSL.
In SFL-V2, a client perturbation can reach the server before averaging, giving the term \((\eta KT\lambda_{L_c})^2\) in~\eqref{eq:main-convex-stability-v2-feedback}.
To see the \(1/M\) bound, consider an isolated perturbation to one client. Weight the squared client distance by \(M\) and the squared server distance by one. After averaging, this sum is \(O(1/M)\) times the initial squared perturbation and cannot increase in later rounds.
Weak feedback restores the \(1/M^2\) weight on client energy in the squared stability bound. Server energy retains full weight, and trajectory risks can still vary with the cut.
\end{remark}

\Needspace{8\baselineskip}
\splitdisplayskip{6pt}
\begin{theorem}[Generalization gap]
\label{thm:main-convex-generalization}
Suppose Assumptions~\ref{ass:smooth} and~\ref{ass:cut-layer-regularity}
hold, \(f(\cdot;z)\) is jointly convex for every \(z\), and \(\eta\beta\le2\).
For SSL and SFL-V1, assume \(\eta MK\beta\le c\) and \(\eta K\beta\le c\),
respectively. For SFL-V2, assume \(\eta MK\beta_{L_c}\le c\) and
\(\eta^2\beta_{L_c}[K(K-1)B_c+MK(MK-1)B_s]\le c\), together with
\(\eta MK[\beta_c(L_c)+L_s(L_c)+\lambda_{L_c}]\le c\) and
\(\eta KT\lambda_{L_c}\le c_1/M\).
\par\Needspace{4\baselineskip}
Here \(c,c_1>0\) are sufficiently small universal constants.
With \(H=\frac{TK}{N}(1+\frac{TK}{N})\ge V\) and the weak-feedback SFL-V2 bound of Theorem~\ref{thm:main-v2-feedback-stability}\textup{(ii)} capped by \(\beta\), define
\begin{equation}
\label{eq:main-convex-generalization-smallness}
b=\begin{cases}
\min\{\beta,B_c+B_s\}/M^2, & \text{SFL-V1},\\
\min\{\beta,B_c/M^2+B_s\}, & \text{SFL-V2},\\
\min\{\beta,B_c+B_s\}, & \text{SSL}.
\end{cases}
\end{equation}
If \(\beta\eta^2Hb\le c\), then
\begin{equation}
\label{eq:main-convex-generalization-v1}
\epsilon_{\rm gen}\lesssim
\left(\frac1T\sum_{t<T}\mathbb E R_S(\boldsymbol\omega^{(t)})\right)
\left[\eta\sqrt{\beta Hb}+\beta\eta^2Hb\right].
\end{equation}
\end{theorem}

We combine Theorem~\ref{thm:main-convex-generalization} with the optimization bounds to obtain excess-risk rates. For SFL-V2, the leading optimization residual scales with \(B_c/M+B_s\). Write \(D_0^2=\mathbb E\|\boldsymbol\omega^{(0)}-\boldsymbol\omega_S^\ast\|^2\).

\begin{corollary}[Excess risk rates]
\label{cor:main-convex-population-risk}
Suppose Assumptions~\ref{ass:smooth} and~\ref{ass:cut-layer-regularity}
hold and \(f(\cdot;z)\) is jointly convex for every \(z\).
Let \(K=1\), \(T=N\), and \(\beta>0\).
Assume that \(D_0^2,\beta,\beta_{L_c},B_c(L_c),B_s(L_c)\) are uniformly
bounded over \(M,N\) and the candidate cuts. The last rate additionally
requires uniformly bounded \(N\lambda_{L_c}\). For each protocol, one can
choose a constant stepsize \(\eta>0\) such that the averaged output satisfies
\begin{equation}
\label{eq:main-convex-excess-rates}
\mathbb E[R(\bar{\boldsymbol\omega})-R(\boldsymbol\omega^\ast)]
=\begin{cases}
\displaystyle O\!\left(\sqrt{\frac{R(\boldsymbol\omega^\ast)}{MN}}+\frac1N\right),
& \text{SSL},\ \text{SFL-V1},\\[5pt]
\displaystyle O\!\left(\sqrt{\frac{R(\boldsymbol\omega^\ast)}{N}}+\frac MN\right),
& \text{SFL-V2},\\[5pt]
\displaystyle O\!\left(\sqrt{\frac{R(\boldsymbol\omega^\ast)}{MN}}+\frac MN\right),
& \text{SFL-V2 if } B_s(L_c)\le B_c(L_c)/M^2.
\end{cases}
\end{equation}
\end{corollary}

\begin{remark}[Statistical gains and excess risk]
\label{rmk:main-convex-generalization-comparison}
In SFL-V2, when \(B_c/M^2<B_s<B_c/M\) and \(B_c/M^2+B_s<\beta\), the server dominates the stability coefficient \(b\) while the client dominates the simplified optimization coefficient \(B_c/M+B_s\).
As for minibatch SGD \citep[Theorem~3 and Corollary~4]{lei2025minibatchlocal}, the bound sharpens when \(R(\boldsymbol\omega^\ast)\) is small. Under \(B_s\le B_c/M^2\) and the tuning conditions of Corollary~\ref{cor:main-convex-population-risk} (including uniformly bounded \(N\lambda_{L_c}\), which requires weaker coupling as \(N\) grows), the square-root term improves from \(O(\sqrt{R(\boldsymbol\omega^\ast)/N})\) to \(O(\sqrt{R(\boldsymbol\omega^\ast)/(MN)})\).
Initialization, drift and stepsize caps still affect the bound. At \(R(\boldsymbol\omega^\ast)=0\), both SFL-V2 rates retain the \(O(M/N)\) remainder.
\end{remark}

%====================================================================
\subsection{Nonconvex Results}
\label{sec:main-nonconvex-results}

We return a uniformly sampled round start \(\mathcal A(S)=\widehat{\boldsymbol\omega}:=\boldsymbol\omega^{(\widehat t)}\), where \(\widehat t\sim\text{Unif}\{0,\ldots,T-1\}\) is independent of the data and training randomness and shared across neighboring runs. Given the data and trajectory, the expected squared empirical gradient norm at this output equals the mean over all round starts.

\Needspace{8\baselineskip}
\splitdisplayskip{9pt}
\begin{theorem}[Model stability]
\label{thm:main-nonconvex-stability}
Suppose Assumptions~\ref{ass:smooth} and
\ref{ass:cut-layer-regularity} hold. Let \(c>0\) be a sufficiently small
universal constant. The stepsizes satisfy \(\eta KT\beta\le c\) for SFL-V1
and \(\eta MKT\beta\le c\) for SSL.
\par\Needspace{5\baselineskip}
For SFL-V2 with a common stepsize, assume
\(\eta MKT\beta_{L_c}\le c\) and
\(\eta^2\beta_{L_c}[K(K-1)B_c+MK(MK-1)B_s]\le c\).
Then, for each protocol,
\begin{equation}
\label{eq:main-nonconvex-stability}
\Delta_{\mathcal A}^2
\lesssim \frac{\eta^2 V}{T}
\sum_{t<T}\mathbb E\bigl[R_S(\boldsymbol\omega^{(t)})+R(\boldsymbol\omega^{(t)})\bigr]
\times\begin{cases}
\min\{\beta,B_c+B_s\}/M^2, & \text{SFL-V1},\\
\min\{\beta,B_c/M^2+B_s\}, & \text{SFL-V2},\\
\min\{\beta,B_c+B_s\}, & \text{SSL}.
\end{cases}
\end{equation}
\end{theorem}

\begin{remark}[Stepsize and training horizon]
\label{rmk:main-nonconvex-stability-comparison}
Without convexity, an update on the same example can increase the distance between the two runs. Smoothness bounds the growth factor per step by \(1+\eta\beta\) for SGD \citep{hardt2016train,lei2025minibatchlocal}. Applying the same argument to the active blocks of SFL-V2 gives \(1+\eta\beta_{L_c}\).
We bound this growth over \(T\) rounds before averaging over sample draws. Relative to Theorems~\ref{thm:main-convex-stability} and~\ref{thm:main-v2-feedback-stability}, the stepsize must now control the effect of smoothness over the full training horizon.
For SFL-V2, \(\eta MKT\beta_{L_c}\le c\) limits growth in both blocks. In the convex case, the horizon enters the weak-feedback condition \(\eta KT\lambda_{L_c}\le c_1/M\) through cross-block transfer alone. The within-round loss condition is unchanged.
The coefficient \(B_c/M^2+B_s\) thus persists over a finite horizon. A larger \(\beta_{L_c}\) lowers the maximum stepsize allowed by this condition at fixed \(T\).
\end{remark}

\begin{theorem}[Generalization gap]
\label{thm:main-nonconvex-generalization}
Suppose Assumptions~\ref{ass:smooth} and~\ref{ass:cut-layer-regularity} hold.
For SSL and SFL-V1, assume \(\eta MKT\beta\le c\) and
\(\eta KT\beta\le c\), respectively. For SFL-V2 with a common stepsize,
assume \(\eta MKT\beta_{L_c}\le c\) and
\(\eta^2\beta_{L_c}[K(K-1)B_c+MK(MK-1)B_s]\le c\).
Here \(c>0\) is a sufficiently small universal constant.
Let \(H=\frac{TK}{N}(1+\frac{TK}{N})\), with \(b\) as in
\eqref{eq:main-convex-generalization-smallness}. If
\begin{equation}
\label{eq:main-nonconvex-generalization-smallness}
\beta\eta^2H
\begin{cases}
\min\{\beta,B_c+B_s\}/M^2, & \text{SFL-V1},\\
\min\{\beta,B_c+B_s\}, & \text{SFL-V2},\ \text{SSL}
\end{cases}
\le c,
\end{equation}
then the expected generalization gap satisfies
\begin{equation}
\label{eq:main-nonconvex-generalization}
\epsilon_{\rm gen}\lesssim\mathbb E R_S(\widehat{\boldsymbol\omega})
\left[\eta\sqrt{\beta Hb}+\beta\eta^2Hb\right].
\end{equation}
\end{theorem}

For SFL-V2, \eqref{eq:main-nonconvex-generalization-smallness} uses \(\min\{\beta,B_c+B_s\}\) while \(b\) retains the \(1/M^2\) weight on \(B_c\).
Set \(\chi_M=\mathbf1_{\{M>1\}}\) and \(\Delta_0=\mathbb E[R_S(\boldsymbol\omega^{(0)})-\inf_{\boldsymbol\omega\in\Omega_{L_c}}R_S(\boldsymbol\omega)]\).

\begin{definition}[Polyak--\L{}ojasiewicz condition]
\label{def:main-pl-condition}
For \(\mu>0\), the empirical risk \(R_S\) satisfies the PL
condition~\citep{karimi2016linear} on \(\Omega_{L_c}\) if
\begin{equation}
\label{eq:main-pl-condition}
R_S(\boldsymbol\omega)-R_S^\ast
\le\frac{1}{2\mu}\|\nabla R_S(\boldsymbol\omega)\|_2^2
\quad\text{for every }\boldsymbol\omega\in\Omega_{L_c}.
\end{equation}
\end{definition}

Theorem~\ref{thm:main-nonconvex-generalization} bounds the generalization gap at a uniformly sampled round start. To control the empirical optimization gap at the same output, we use \eqref{eq:main-pl-condition} in expectation.

\Needspace{8\baselineskip}
\splitdisplayskip{6pt}
\begin{corollary}[Excess risk under a PL inequality]
\label{thm:main-nonconvex-population-risk}
Suppose Assumptions~\ref{ass:smooth} and~\ref{ass:cut-layer-regularity}
hold and \eqref{eq:main-nonconvex-generalization-smallness} is satisfied.
For SSL and SFL-V1, assume \(\eta MKT\beta\le c\) and
\(\eta KT\beta\le c\), respectively. For SFL-V2 with a common stepsize,
assume \(\eta MKT\beta_{L_c}\le c\) and
\(\eta^2\beta_{L_c}[K(K-1)B_c+MK(MK-1)B_s]\le c\).
Here \(c>0\) is a sufficiently small universal constant.
Assume that the inequality in \eqref{eq:main-pl-condition} holds in
expectation at the randomized output \(\widehat{\boldsymbol\omega}\).
\par\Needspace{6\baselineskip}
In the applicable branch of \eqref{eq:main-nonconvex-pl-closure}, assume that the full coefficient of
\(R(\boldsymbol\omega^\ast)\) inside the brace, before multiplication by \(1/\mu\), is at most \(c\mu\). Then
\begin{equation}
\label{eq:main-nonconvex-pl-closure}
\begin{aligned}
&\mathbb E[R(\widehat{\boldsymbol\omega})-R(\boldsymbol\omega^\ast)]
\lesssim R(\boldsymbol\omega^\ast)\left[\eta\sqrt{\beta Hb}+\beta\eta^2Hb\right]\\
&\quad+\frac1\mu
\begin{cases}
\displaystyle\frac{\Delta_0}{\eta KT}
 +\min\{\beta,B_c+B_s\}\bigl[\eta\beta/M+\eta^2K(K-1)\beta^2\bigr]R(\boldsymbol\omega^\ast)
 &\text{SFL-V1},\\[7pt]
\begin{aligned}
\frac{\Delta_0}{\eta KT}+\Bigl[&\eta\beta_{L_c}\bigl(B_c/M+MB_s\bigr)\\
 &+\eta^2K(K-1)(\beta_{L_c}^2+M\lambda_{L_c}^2)B_c\\
 &+\eta^2\chi_M(M^2K^2+M)\bigl(B_s^2+\lambda_{L_c}^2/M\bigr)B_s\Bigr]R(\boldsymbol\omega^\ast)
\end{aligned}
 &\text{SFL-V2},\\[7pt]
\displaystyle\frac{\Delta_0}{\eta MKT}
 +\min\{\beta,B_c+B_s\}\bigl[\eta\beta+\eta^2MK^2\beta^2\bigr]R(\boldsymbol\omega^\ast)
 &\text{SSL}.
\end{cases}
\end{aligned}
\end{equation}
\end{corollary}

\begin{remark}[PL control and cut selection]
\label{rmk:main-nonconvex-pl-comparison}
In Corollary~\ref{thm:main-nonconvex-population-risk}, the expected PL inequality at \(\widehat{\boldsymbol\omega}\) scales the fitting term by \(1/\mu\). The finite horizon caps the cumulative stepsize, so increasing \(T\) alone cannot eliminate the initialization term.
At fixed \(M\), the nonconvex SFL-V2 energy terms alone cannot reverse the ranking of cuts. Before truncation at \(\beta\), \(B_c/M+MB_s=M(B_c/M^2+B_s)\), so the two combinations give the same ranking. Truncation can create ties. The convex rankings can differ. A larger \(\beta_{L_c}\) tightens the cap on \(\eta KT\) and can raise the leading optimization coefficient.
With other factors fixed, feedback and drift terms in the bound can dominate as the statistical terms decay at \(O(N^{-1/2})+O(N^{-1})\).
\end{remark}

%====================================================================

\splitdisplayskip{7pt}
\section{Cut Selection in Network Models}
\label{sec:main-concrete-cut-cases}

Can the cut with a smaller generalization gap lose its advantage in population risk? For fixed-design quadratics, we can determine exactly when the ranking changes with \(N\) at a fixed budget.

\begin{proposition}[Reversal of the risk ordering]
\label{prop:reversal}
Consider SFL-V2 with the sampling rules of Section~\ref{sec:alg} and
independent observations as in Section~\ref{sec:stability-generalization-prelim}.
Let \(f(\boldsymbol\omega;X_m,Y)=\tfrac12\|X_m\boldsymbol\omega-Y\|^2\)
with fixed designs \(X_m\) and finite expected initial risk.
Fix two cuts and one output rule. Let \(\mathcal A\) return the averaged model
\(\bar{\boldsymbol\omega}\), a uniformly sampled round start
\(\widehat{\boldsymbol\omega}\), or the final model \(\boldsymbol\omega^{(T)}\).
Vary only the sample size \(N\) per client. Let \(D_N\) be the difference
in expected population risk (shallow minus deep) and \(D_\infty\) the
difference under fresh independent draws. Then
\[
D_N=D_\infty+\frac{D_1-D_\infty}{N},\qquad
\epsilon_{\rm gen}(N)=\frac{\epsilon_{\rm gen}(1)}{N}\quad\text{at each cut}.
\]
The ordering strictly reverses as \(N\) increases if and only if \(D_1D_\infty<0\).
\end{proposition}

Conditional on initialization, client permutations and the output round, the iterate is affine in the sampled responses. Their covariance depends on \(N\) only through the probability \(1/N\) that two distinct draws by the same client select the same record.

\Needspace{3\baselineskip}
Replacing each response by its client's population mean isolates the fitting bias. Relative to that mean trajectory, the excess expected risk equals \(MN/4\) times the mean squared prediction-space replacement distance using \(M^{-1}\sum_m\|X_m(\boldsymbol\omega-\boldsymbol\omega')\|^2\) in \eqref{eq:on-average-l2-stability}.

\Needspace{5\baselineskip}
Consider three layers, each setting one output coordinate, with \(X_m=I\). The coordinates of \(Y\) are independent Rademacher variables shifted by \(1/20\). We start at zero with \(M=4,K=1,T=64,\eta=1/512\).
Only the second coordinate changes sides. The variance term is \(MN\Delta_{\mathcal A}^2/4\). Even when the bounds in Table~\ref{tab:main-theory-summary} use identical energy coefficients, the response weights and covariances can differ.
Cut~2 has smaller \(\Delta_{\mathcal A}^2\) and \(\epsilon_{\rm gen}\) for every \(N\), whereas cut~1 fits the mean faster.
Cut~1's bias reduction first outweighs its extra variance at \(N=23\) for \(\bar{\boldsymbol\omega}\), \(N=44\) for \(\widehat{\boldsymbol\omega}\), and \(N=75\) for \(\boldsymbol\omega^{(T)}\).
Thus at \(N=32\), \(\bar{\boldsymbol\omega}\) favors cut~1 while both \(\widehat{\boldsymbol\omega}\) and \(\boldsymbol\omega^{(T)}\) favor cut~2. The risk of \(\bar{\boldsymbol\omega}\) depends on cross-round covariances, whereas the average of anchor risks does not.

For the three networks below (\(M>1\)), we compare \(B_c/M^2+B_s\) before truncation at \(\beta\), using a common bounding rule.

\subsection{Deep Linear Networks}
\label{sec:case-deep-linear}
For the scalar deep linear loss
\({\tfrac12(x\prod_{j=1}^Lw_j-y)^2}\), assume
\(|w_j|\le\rho\), \(|x|\le R_x\), and \({|x\prod_jw_j-y|\le R_{\rm res}}\),
with \(\rho,R_x>0\). The statistical and feedback coefficients are
\begin{align}
\frac{B_c(L_c)}{M^2}+B_s(L_c)
&=R_x^2\rho^{2(L-1)}\left(\frac{L_c}{M^2}+L-L_c\right)
 +R_{\rm res}R_x\rho^{L-2}\sqrt{(L-L_c)(L-L_c-1)},\notag\\*[4pt]
\lambda_{L_c}
&=\bigl(R_x^2\rho^{2(L-1)}+R_{\rm res}R_x\rho^{L-2}\bigr)\sqrt{L_c(L-L_c)}.
\label{eq:main-deep-linear-direct-profile}
\end{align}
The statistical coefficient falls with depth. The feedback bound peaks near the middle.
Moving layer \(L_c+1\) to the client reduces the expected one-round drop in empirical risk by \(\eta K(M{-}1)(\partial_{w_{L_c+1}}R_S)^2\) to first order as \(\eta\to0\) for fixed \(S,M,K\) and a common anchor.

\subsection{Linear Softmax Heads}
\label{sec:case-linear-softmax}
For a server consisting of a single linear map \(a\mapsto Wa\) with softmax cross-entropy loss, take positive bounds
\(\|W\|_2\le R_W\) (spectral norm) and \(\|a\|_2\le R_a(L_c)\). Then
\begin{equation}
\label{eq:main-linear-softmax-profile}
\begin{aligned}
\frac{B_c(L_c)}{M^2}+B_s(L_c)
&=\frac12\left[R_a(L_c)^2+
\frac{R_W^2\Lambda_{L_c}^2}{M^2}\right],\\[4pt]
\frac{B_c(L_c)}{M}+B_s(L_c)
&=\frac12\left[R_a(L_c)^2+
\frac{R_W^2\Lambda_{L_c}^2}{M}\right],\\[4pt]
\lambda_{L_c}&=\Lambda_{L_c}
\left(\frac12R_WR_a(L_c)+\sqrt2\right).
\end{aligned}
\end{equation}
With other bounds fixed, a smaller activation bound lowers the server coefficient, while a larger client Jacobian bound raises the client and feedback coefficients.
Joint training is generally nonconvex. In \eqref{eq:main-nonconvex-pl-closure}, \(B_c/M+MB_s\) is \(M\) times the first line of \eqref{eq:main-linear-softmax-profile}.
At fixed \(M\), these two expressions rank cuts identically, but \(\beta_{L_c}\) can change the ranking in the leading optimization term.
In the convex case, the first two lines can favor different cuts.
Earlier cuts require bounds for additional trainable server layers.

\subsection{Smooth Feedforward and Residual Networks}
\label{sec:case-smooth-feedforward}
\label{sec:case-residual-network}
Let $a_j,b_j$ bound layer $j$'s input and parameter Jacobian norms, with $a_j\le1+\varepsilon_j$ ($\varepsilon_j\ge0$) for residual blocks $a\mapsto a+F_j(a;W_j)$. This gives
\begin{equation}
\label{eq:main-feedforward-certificate}
B_c(L_c)=L_a(L_c)
\begin{cases}
\displaystyle\sum_{i\le L_c}b_i^2\prod_{j=i+1}^{L_c}a_j^2,
&\text{feedforward},\\[4pt]
\displaystyle\sum_{i\le L_c}b_i^2e^{2\sum_{j=i+1}^{L_c}\varepsilon_j},
&\text{residual}.
\end{cases}
\end{equation}
Factors $a_j<1$ reduce this bound on client energy, while factors $a_j>1$ (or large cumulative $\varepsilon_j$ in residual blocks) can enlarge it.
Under the common bounding rule, moving the cut from $L_c$ to $L_c+1$ lowers $B_c/M^2+B_s$ if and only if
\[
B_s(L_c)-B_s(L_c+1)
>\frac{B_c(L_c+1)-B_c(L_c)}{M^2}.
\]
A sharp drop in this coefficient identifies adjacent cuts worth comparing at the intended training budget. The full bound also reflects feedback, curvature, initialization and, without convexity, the PL constant.

\endgroup

\section{Experimental Results}
\label{sec:experiments}
\label{sec:experimental-setup}
\begingroup
\setlength{\intextsep}{9pt plus 2pt minus 1pt}
\setlength{\textfloatsep}{12pt plus 2pt minus 1pt}
\setlength{\floatsep}{12pt plus 2pt minus 1pt}

We first measure how averaging and data reuse affect stability, then compare fitting and prediction across cuts. We use plain SGD with a common stepsize across cuts.

\subsection{Convex and Nonconvex Comparisons}
\label{sec:analytical-experiments}

For each of 100 seeds, we replace one uniformly chosen record and share all training randomness across the two runs. The mean squared distance at round starts bounds the squared distance between the averaged outputs \(\bar{\boldsymbol\omega}\). We report pointwise 95\% Student-\(t\) intervals.

\begin{figure}[!p]
\centering
\includegraphics[width=\linewidth]{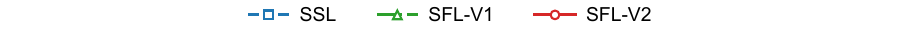}\par
\begin{minipage}[t]{.485\linewidth}
\centering
\includegraphics[width=\linewidth,trim=0bp 3bp 0bp 2bp,clip]{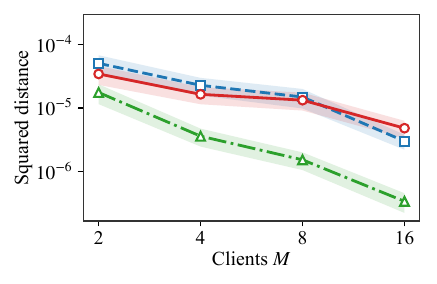}
\par\vspace{1pt}
{\footnotesize\sffamily (a) Mean squared distance at round starts\par}
\end{minipage}\hfill
\begin{minipage}[t]{.485\linewidth}
\centering
\includegraphics[width=\linewidth,trim=0bp 3bp 0bp 2bp,clip]{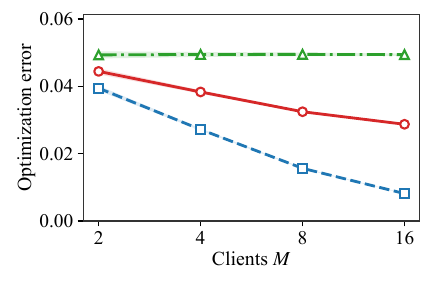}
\par\vspace{1pt}
{\footnotesize\sffamily (b) Optimization error across client counts\par}
\end{minipage}
\par\smallskip
\includegraphics[width=\linewidth]{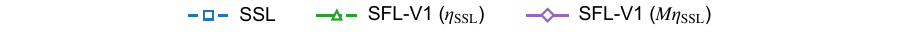}\par
\begin{minipage}[t]{.485\linewidth}
\centering
\includegraphics[width=\linewidth,trim=0bp 3bp 0bp 2bp,clip]{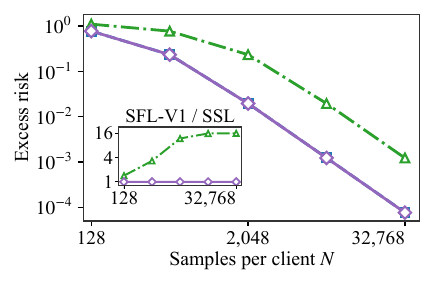}
\par\vspace{1pt}
{\footnotesize\sffamily (c) Excess risk across local data sizes\par}
\end{minipage}\hfill
\begin{minipage}[t]{.485\linewidth}
\centering
\includegraphics[width=\linewidth,trim=0bp 3bp 0bp 2bp,clip]{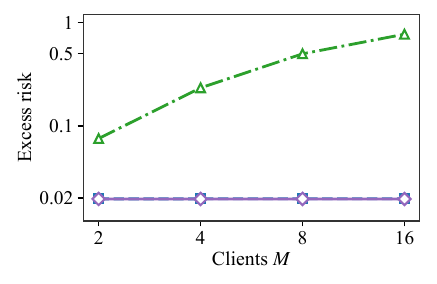}
\par\vspace{1pt}
{\footnotesize\sffamily (d) Excess risk across client counts\par}
\end{minipage}
\caption{Client averaging on convex quadratics. Panels~(a,b) use \(N=64,K=2,T=128,\eta=1/128\). In (c,d), \(K=1,T=N\), with \(M=4\) in (c) and \(N=2,048\) in (d). The SSL curve nearly coincides with SFL-V1 at \(M\eta_{\mathrm{SSL}}\). The inset compares the two SFL-V1/SSL risk ratios on a log scale.}
\label{fig:convex-paired}
\end{figure}

On the convex objectives at fixed $N$, increasing $M$ lowers SFL-V1's mean squared replacement distance while leaving its mean optimization error nearly unchanged (Figure~\ref{fig:convex-paired}(a,b)). This trend is consistent with the $M^{-2}$ factor in Theorem~\ref{thm:main-convex-stability}, whereas SFL-V2 in panel~(a) is outside the weak-feedback regime.

On the two-dimensional quadratic, we compare SFL-V1 at the SSL stepsize \(\eta_{\mathrm{SSL}}=(320M)^{-1}\) and at \(M\eta_{\mathrm{SSL}}\). At a common stepsize, the initialization term in the proof of Corollary~\ref{cor:main-convex-population-risk} is \(M\) times as large for SFL-V1 as for SSL. Scaling the SFL-V1 stepsize by \(M\) offsets this difference. The excess risks of the averaged outputs then agree to within \(0.4\%\) (Figure~\ref{fig:convex-paired}(c,d)).

% Figure 3 uses inline vector graphics with coordinates in bp.
\begin{figure}[!p]\centering
\definecolor{sslline}{HTML}{1F77B4}
\definecolor{voneline}{HTML}{2CA02C}
\definecolor{vtwoline}{HTML}{D62728}
\tikzset{ssltrace/.style={sslline,dash pattern=on 5bp off 2.15bp},
  vonetrace/.style={voneline,dash pattern=on 8.6bp off 2.15bp on 1.35bp off 2.15bp},
  vtwotrace/.style={vtwoline}}
\newcommand{\sslmarker}[1]{\draw[sslline,fill=white,line width=.9bp] #1 ++(-1.9,-1.9) rectangle ++(3.8,3.8);}
\newcommand{\vonemarker}[1]{\draw[voneline,fill=white,line width=.9bp] #1 ++(0,2.1) -- ++(-2,-3.9) -- ++(4,0) -- cycle;}
\newcommand{\vtwomarker}[1]{\draw[vtwoline,fill=white,line width=.9bp] #1 circle[radius=1.9bp];}
\newcommand{\nonconvexaxes}[3]{%
  \path[use as bounding box] (0,0) rectangle (209.5,114);
  \draw[black!80,line width=.65bp] (42,30) rectangle (202.5,107);
  \foreach \pos/\val in {#1}
    \draw[line width=.6bp] (\pos,30) -- ++(0,-2.4) node[below=2.2bp]{\val};
  \foreach \pos/\val in {#2}
    \draw[line width=.6bp] (42,\pos) -- ++(-2.4,0)
      node[left=2.1bp]{10\raisebox{3.5bp}{\fontsize{6.6bp}{7bp}\selectfont\textminus\val}};
  \node[rotate=90] at (9,68.5) {\fontsize{9.5bp}{11bp}\selectfont Squared distance};
  \node at (122.25,10.5) {\fontsize{9.5bp}{11bp}\selectfont #3};}
\includegraphics[width=\linewidth]{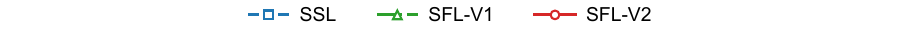}\par
\begin{minipage}[t]{.485\linewidth}\centering
\begin{tikzpicture}[x=1bp,y=1bp,inner sep=0pt,outer sep=0pt,
  font=\fontencoding{OT1}\fontfamily{ptm}\fontsize{9.3bp}{11bp}\selectfont]
\nonconvexaxes{49.2955/8,97.9318/32,146.5682/128,195.2045/512}{30.2467/10,53.8737/8,77.5007/6,101.1277/4}{Samples per client \textit{N}}
\fill[fill=sslline,fill opacity=.13] (49.2955,91.1294)--(97.9318,76.8525)--(146.5682,63.2002)--(195.2045,47.0751)--(195.2045,56.0116)--(146.5682,67.1378)--(97.9318,79.6200)--(49.2955,93.2795)--cycle;
\fill[fill=voneline,fill opacity=.13] (49.2955,77.1500)--(97.9318,62.8557)--(146.5682,49.2117)--(195.2045,33.0133)--(195.2045,41.9367)--(146.5682,53.1525)--(97.9318,65.6316)--(49.2955,79.3002)--cycle;
\fill[fill=vtwoline,fill opacity=.13] (49.2955,88.2781)--(97.9318,73.6743)--(146.5682,59.3495)--(195.2045,36.1339)--(195.2045,51.3848)--(146.5682,64.3538)--(97.9318,77.2515)--(49.2955,90.7844)--cycle;
\draw[ssltrace,line width=1.35bp] (49.2955,92.3163)--(97.9318,78.4206)--(146.5682,65.5378)--(195.2045,53.2836);
\foreach \pt in {(49.2955,92.3163),(97.9318,78.4206),(146.5682,65.5378),(195.2045,53.2836)} {\sslmarker{\pt}}
\draw[vonetrace,line width=1.35bp] (49.2955,78.3369)--(97.9318,64.4291)--(146.5682,51.5515)--(195.2045,39.2107);
\foreach \pt in {(49.2955,78.3369),(97.9318,64.4291),(146.5682,51.5515),(195.2045,39.2107)} {\vonemarker{\pt}}
\draw[vtwotrace,line width=1.35bp] (49.2955,89.6828)--(97.9318,75.7686)--(146.5682,62.4391)--(195.2045,48.0846);
\foreach \pt in {(49.2955,89.6828),(97.9318,75.7686),(146.5682,62.4391),(195.2045,48.0846)} {\vtwomarker{\pt}}
\end{tikzpicture}
\par\vspace{1pt}{\footnotesize\sffamily (a) Stability across data sizes\par}\end{minipage}%
\hfill%
\begin{minipage}[t]{.485\linewidth}\centering
\begin{tikzpicture}[x=1bp,y=1bp,inner sep=0pt,outer sep=0pt,
  font=\fontencoding{OT1}\fontfamily{ptm}\fontsize{9.3bp}{11bp}\selectfont]
\nonconvexaxes{49.2955/2,97.9318/4,146.5682/8,195.2045/16}{39.8099/10,62.1745/9,84.5391/8,106.9038/7}{Clients \textit{M}}
\fill[fill=sslline,fill opacity=.13] (49.2955,51.0231)--(97.9318,62.8728)--(146.5682,79.3208)--(195.2045,86.3360)--(195.2045,93.2795)--(146.5682,85.5152)--(97.9318,73.3530)--(49.2955,67.9204)--cycle;
\fill[fill=voneline,fill opacity=.13] (49.2955,37.5820)--(97.9318,36.0518)--(146.5682,39.1604)--(195.2045,33.0133)--(195.2045,39.9783)--(146.5682,45.3532)--(97.9318,46.5316)--(49.2955,54.4821)--cycle;
\fill[fill=vtwoline,fill opacity=.13] (49.2955,44.9006)--(97.9318,56.4845)--(146.5682,72.3732)--(195.2045,80.4776)--(195.2045,89.1987)--(146.5682,79.4966)--(97.9318,67.7541)--(49.2955,62.9423)--cycle;
\draw[ssltrace,line width=1.35bp] (49.2955,62.7591)--(97.9318,69.4628)--(146.5682,82.9037)--(195.2045,90.4154);
\foreach \pt in {(49.2955,62.7591),(97.9318,69.4628),(146.5682,82.9037),(195.2045,90.4154)} {\sslmarker{\pt}}
\draw[vonetrace,line width=1.35bp] (49.2955,49.3204)--(97.9318,42.6414)--(146.5682,42.7422)--(195.2045,37.1072);
\foreach \pt in {(49.2955,49.3204),(97.9318,42.6414),(146.5682,42.7422),(195.2045,37.1072)} {\vonemarker{\pt}}
\draw[vtwotrace,line width=1.35bp] (49.2955,57.6184)--(97.9318,63.6696)--(146.5682,76.5738)--(195.2045,85.7857);
\foreach \pt in {(49.2955,57.6184),(97.9318,63.6696),(146.5682,76.5738),(195.2045,85.7857)} {\vtwomarker{\pt}}
\end{tikzpicture}
\par\vspace{1pt}{\footnotesize\sffamily (b) Stability at fixed $MN$\par}\end{minipage}%
\par
\caption{Mean squared distance at round starts for the cosine loss (\(K=2,T=128\)). We fix (a) \(M=4\), \(\eta=2^{-12}\) and (b) \(MN=1{,}024\), \(\eta=2^{-14}\).}
\label{fig:main-data-budget-controls}
\end{figure}

For the nonconvex loss \(1-\cos(x^\top\boldsymbol\omega-y)\), all three protocols become more stable as \(N\) grows (Figure~\ref{fig:main-data-budget-controls}(a)). At fixed \(MN=1,024\), adding clients instead increases the expected number of draws \(KT/N\) per record. The squared distance then rises for SSL and SFL-V2 (Figure~\ref{fig:main-data-budget-controls}(b)), consistent with the sampling factor in Theorem~\ref{thm:main-nonconvex-stability}. In the SFL-V1 bound, the \(M^{-2}\) weight offsets this increase in the sampling factor.

\FloatBarrier
\subsection{Cut Placement and Excess Risk}
\label{sec:case-risk-experiments}
\label{sec:cut-experiments}
\label{sec:network-tradeoff}

In six-layer linear SFL-V2 (\(M=4\)), we replace client~1's first record. Moving from cut~1 to cut~5 lowers the final mean squared replacement distance by \(73.97\%\) but raises population excess risk by \(20.69\%\) (95\% interval \([19.75,21.69]\%\), Figure~\ref{fig:case-excess-trace}(a)).

\Needspace{5\baselineskip}
Table~\ref{tab:case-risk-decomposition} attributes the increase to optimization error. The interval for the change in the signed generalization gap includes zero.
Section~\ref{sec:case-deep-linear} explains the slower start. To first order, moving a layer to the client divides its contribution to the initial predictor update by \(M\). The coefficient \(\sum_{j\le L_c}\prod_{i\ne j}(w_i^{(0)})^2+M\sum_{j>L_c}\prod_{i\ne j}(w_i^{(0)})^2\) at cut~5 is \(43\%\) of that at cut~1. By round~64, cut~5 achieves \(44\%\) of cut~1's risk reduction (Figure~\ref{fig:case-excess-trace}(b)).

\begin{figure}[!htbp]\centering
\begin{minipage}[t]{.485\linewidth}\centering
\includegraphics[width=\linewidth]{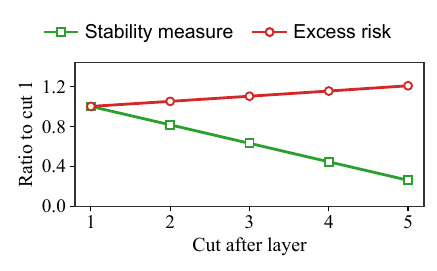}
\par\vspace{1pt}{\footnotesize\sffamily (a) Model distance and excess risk\par}
\end{minipage}\hfill%
\begin{minipage}[t]{.485\linewidth}\centering
\includegraphics[width=\linewidth]{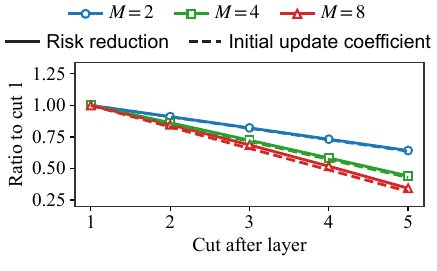}
\par\vspace{1pt}{\footnotesize\sffamily (b) Predictor update coefficient and risk reduction\par}
\end{minipage}%
\par

\caption{Six-layer linear SFL-V2 relative to cut~1 (\(N=8,K=2,T=64,\eta=0.001\)). Panel~(a) shows final squared replacement distance and population excess risk at \(M=4\). Panel~(b) compares the initial update coefficient (dashed) with the risk reduction \mbox{\(R(\boldsymbol\omega^{(0)})-R(\boldsymbol\omega^{(64)})\)} (solid) for \(M=2,4,8\). Bands are pointwise 95\% intervals from 10,000 paired bootstrap resamples of 100 seeds.}
\label{fig:case-excess-trace}
\end{figure}

\begin{table}[!htbp]
\centering\small
\setlength{\tabcolsep}{3pt}
\renewcommand{\arraystretch}{1.16}
\setlength{\heavyrulewidth}{0.7pt}
\setlength{\lightrulewidth}{0.35pt}
\setlength{\cmidrulewidth}{0.3pt}
\newcommand{\riskchange}[2]{\makebox[3.9em][r]{$#1$}\hspace{2pt}\raisebox{-0.45pt}{{\footnotesize\color{black!72}$[#2]$}}}
\begin{tabular*}{.86\linewidth}{@{\extracolsep{\fill}}lr@{}}
\toprule
\textbf{Quantity} & \textbf{Paired change} {\scriptsize($\times10^{-3}$)} \\
\midrule
Optimization error & \riskchange{\mathbf{+2.1924}}{+2.0444,+2.3486} \\
Signed generalization gap & \riskchange{-0.0498}{-0.1339,+0.0287} \\
\midrule
\textbf{Excess risk} & \riskchange{\mathbf{+2.1426}}{+2.0703,+2.2172} \\
\bottomrule
\end{tabular*}
\caption{Decomposition of the excess-risk increase from cut~1 to cut~5 in six-layer SFL-V2 (\(M=4\), \(\eta=0.001\)). Brackets give pointwise 95\% intervals from 10,000 paired bootstrap resamples of 100 seeds. The common empirical minimum cancels in~\eqref{eq:excess_decomp}.}
\label{tab:case-risk-decomposition}
\end{table}

We train ResNet-18 \citep{he2016deep} with GroupNorm \citep{wu2018groupnorm} on CIFAR-10 \citep{krizhevsky2009learning} and fine-tune Pythia-410M \citep{biderman2023pythia} on 4,096 AG News records \citep{zhang2015character}.
With IID partitions, SSL and SFL-V1 each give identical test metrics across cuts for all five seeds, consistent with Proposition~\ref{prop:main-exact-cut-invariance}. In SFL-V2, shallower cuts improve CIFAR-10 accuracy and deeper cuts lower AG News perplexity (Figure~\ref{fig:network-cut-main}).

\begin{figure}[!htbp]\centering
\includegraphics[width=\linewidth]{figures/protocol_legend.pdf}\par
\begin{minipage}[t]{.485\linewidth}\centering
\includegraphics[width=\linewidth]{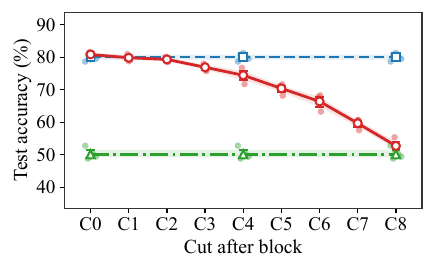}
\par\vspace{1pt}{\footnotesize\sffamily (a) CIFAR-10 test accuracy\par}\end{minipage}%
\hfill%
\begin{minipage}[t]{.485\linewidth}\centering
\includegraphics[width=\linewidth]{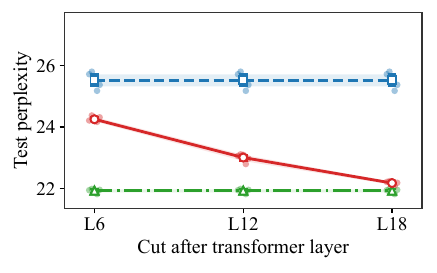}
\par\vspace{1pt}{\footnotesize\sffamily (b) AG News test perplexity\par}\end{minipage}%
\par

\caption{IID test performance for (a) ResNet-18 on CIFAR-10 (819,200 draws, C0 after the stem) and (b) Pythia-410M on AG News (4,096 records, 16,384 draws). Each task uses independent minibatches and a common stepsize. We fine-tune all Pythia parameters without dropout. Dots show the five matched runs. Open markers show seed means and bars give exploratory pointwise 95\% bootstrap intervals.}
\label{fig:network-cut-main}
\end{figure}

\FloatBarrier
\setlength{\intextsep}{8pt plus 2pt minus 1pt}
\subsection{Data Reuse and Cut Selection in Language Models}
\label{sec:network-regime}

In the quadratic example following Proposition~\ref{prop:reversal}, less reuse shifts the advantage toward the faster-fitting cut. On AG News, we compare cuts after transformer blocks 6 and 18 (L6 and L18) at a fixed budget of 131,072 draws. Each record is sampled 32 times on average with 4,096 records and twice with 65,536. L6 fits faster than L18 in both regimes (Figure~\ref{fig:main-llm-learning}).

\Needspace{4\baselineskip}
With heavy reuse, L6's validation loss eventually rises as its training loss falls, and L18 attains lower test perplexity (PPL). With 65,536 records, L6 outperforms L18 on validation and test for all five seeds under both IID and non-IID partitions (Table~\ref{tab:llm-formal-cut-contrasts}).

\begin{figure}[!htbp]\centering
\includegraphics[width=\linewidth]{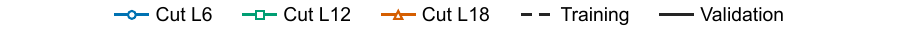}
\par\vspace{1pt}
\begin{minipage}[t]{.485\linewidth}\centering
\includegraphics[width=\linewidth]{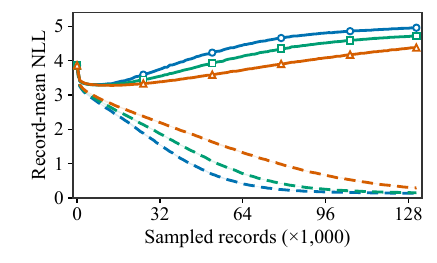}
\par\vspace{1pt}{\footnotesize\sffamily (a) AG News with 4,096 training records\par}\end{minipage}%
\hfill%
\begin{minipage}[t]{.485\linewidth}\centering
\includegraphics[width=\linewidth]{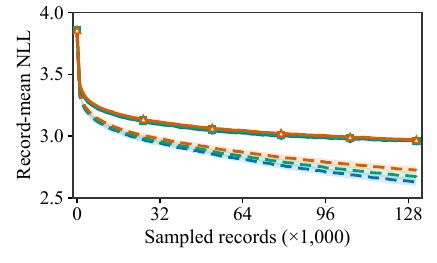}
\par\vspace{1pt}{\footnotesize\sffamily (b) AG News with 65,536 training records\par}\end{minipage}%
\par

\caption{Training and validation curves for Pythia-410M on AG News under IID SFL-V2 (\(M=4\), \(K=2\), batch size four, \(T=4,096\)). Dashed training and solid validation curves show mean per-record NLL on 256 fixed records per split. Shading gives exploratory pointwise 95\% intervals (10,000 bootstrap resamples of five seeds).}
\label{fig:main-llm-learning}
\end{figure}

\begin{table}[!htbp]
\centering\small
\setlength{\tabcolsep}{1.5pt}
\renewcommand{\arraystretch}{1.12}
\setlength{\heavyrulewidth}{0.7pt}
\setlength{\lightrulewidth}{0.35pt}
\setlength{\cmidrulewidth}{0.3pt}
\newcommand{\agchange}[2]{\makebox[2.9em][r]{$#1$}\hspace{2pt}\raisebox{-0.45pt}{{\footnotesize\color{black!72}$[#2]$}}}
\begin{tabular*}{\linewidth}{@{\extracolsep{\fill}}lccc@{}}
\toprule
\multirow{2}{*}{\makecell[l]{\textbf{Records}\\{\scriptsize($MN$)}}}
& \multicolumn{2}{c}{\textbf{Test PPL change (\%)}}
& \multirow{2}{*}{\makecell{\textbf{Lower}\\\textbf{PPL}}} \\
\cmidrule(lr){2-3}
& \textbf{IID} & \textbf{Non-IID} {\scriptsize($\alpha=0.1$)} & \\
\midrule
4,096 & \agchange{-42.70}{-43.18,-42.11} & \agchange{-42.08}{-42.83,-41.40} & \textbf{L18} \\
65,536 & \agchange{+1.23}{+1.11,+1.35} & \agchange{+0.97}{+0.88,+1.09} & \textbf{L6} \\
\bottomrule
\end{tabular*}
\caption{AG News test PPL change from L6 to L18 after 131,072 draws (Pythia-410M, SFL-V2). PPL is the exponential of mean negative log-likelihood (NLL) per token. We report the geometric mean of paired L18/L6 ratios minus one (\%) and exploratory pointwise 95\% bootstrap intervals (10,000 resamples of five seeds).}
\label{tab:llm-formal-cut-contrasts}
\end{table}

We also evaluate both cuts at the same uniformly sampled round start within each pair. Mean per-record test NLL shows the same reversal for all five seeds under both partitions.

\Needspace{5\baselineskip}
This shift toward the faster-fitting cut is consistent with Remark~\ref{rmk:main-nonconvex-pl-comparison}. In the finite-horizon bound for the randomized output under the expected PL condition, increasing \(N\) reduces the statistical term with other factors fixed. The fitting terms have no explicit \(1/N\) factor.

We compare token-weighted validation NLL at 12 checkpoints under both AG News partitions. With 4,096 records, L18 overtakes L6 between rounds 128 and 256 while both validation losses are still falling. With 65,536 records, L6 leads at all 12 checkpoints. At round 256 (8,192 draws), training NLL favors L6 at both data sizes. Validation NLL already agrees with the final test ranking of the two cuts in all ten comparisons per data size.

\endgroup

\section{Conclusion}
\label{sec:conclusion}

Under matched exact updates and a cut-independent output rule, SSL and SFL-V1 preserve the learned model across cuts. Clients can therefore choose a cut on resource grounds alone.
In convex SFL-V2 under weak feedback, averaging reduces the client contribution more in the squared stability bound than in the leading optimization residual. In our fixed-design example, less reuse narrows the variance gap at unchanged bias, and averaging the iterates can favor a different cut from returning the final model.
In the six-layer model, the more stable cut incurs enough extra optimization error to raise excess risk. On AG News, training loss alone misses the change in the preferred cut.
We therefore recommend comparing feasible SFL-V2 cuts on validation loss at the intended data size and training budget, using the output rule planned for deployment.

Future work will use layerwise gradients and Jacobians to screen cuts, test whether early validation saves time after accounting for cut selection and analyze SFL-V2 with blockwise stepsizes and adaptive optimizers.

\Needspace{5\baselineskip}
\acks{The authors have no funding or competing financial interests to disclose.}

\pdfbookmark[1]{References}{references}
\setlength{\bibsep}{5.6pt plus 1pt minus 1pt}
\renewcommand{\bibfont}{\normalfont\normalsize\interlinepenalty=10000\relax}
\bibliography{reference}

\begin{thebibliography}{34}
\providecommand{\natexlab}[1]{#1}
\providecommand{\url}[1]{\texttt{#1}}
\expandafter\ifx\csname urlstyle\endcsname\relax
  \providecommand{\doi}[1]{doi: #1}\else
  \providecommand{\doi}{doi: \begingroup \urlstyle{rm}\Url}\fi

\bibitem[Biderman et~al.(2023)Biderman, Schoelkopf, Anthony, Bradley, O'Brien,
  Hallahan, Khan, Purohit, Prashanth, Raff, Skowron, Sutawika, and van~der
  Wal]{biderman2023pythia}
Stella Biderman, Hailey Schoelkopf, Quentin~Gregory Anthony, Herbie Bradley,
  Kyle O'Brien, Eric Hallahan, Mohammad~Aflah Khan, Shivanshu Purohit,
  USVSN~Sai Prashanth, Edward Raff, Aviya Skowron, Lintang Sutawika, and Oskar
  van~der Wal.
\newblock {Pythia}: A suite for analyzing large language models across training
  and scaling.
\newblock In \emph{International Conference on Machine Learning}, volume 202 of
  \emph{PMLR}, pages 2397--2430, 2023.

\bibitem[Bousquet and Elisseeff(2002)]{bousquet2002stability}
Olivier Bousquet and Andr{\'e} Elisseeff.
\newblock Stability and generalization.
\newblock \emph{Journal of Machine Learning Research}, 2\penalty0
  (Mar):\penalty0 499--526, 2002.

\bibitem[Charles and Papailiopoulos(2018)]{charles2018stability}
Zachary Charles and Dimitris Papailiopoulos.
\newblock Stability and generalization of learning algorithms that converge to
  global optima.
\newblock In \emph{International Conference on Machine Learning}, volume~80 of
  \emph{PMLR}, pages 745--754, 2018.

\bibitem[Dachille et~al.(2024)Dachille, Huang, and Liu]{dachille2024cutlayer}
Justin Dachille, Chao Huang, and Xin Liu.
\newblock The impact of cut layer selection in split federated learning.
\newblock \emph{arXiv preprint arXiv:2412.15536}, 2024.

\bibitem[Feldman and Vondrak(2019)]{feldman2019high}
Vitaly Feldman and Jan Vondrak.
\newblock High probability generalization bounds for uniformly stable
  algorithms with nearly optimal rate.
\newblock In \emph{Conference on Learning Theory}, volume~99 of \emph{PMLR},
  pages 1270--1279, 2019.

\bibitem[Gao et~al.(2020)Gao, Kim, Abuadbba, Kim, Thapa, Kim, Camtepe, Kim, and
  Nepal]{gao2020iot}
Yansong Gao, Minki Kim, Sharif Abuadbba, Yeonjae Kim, Chandra Thapa, Kyuyeon
  Kim, Seyit~A. Camtepe, Hyoungshick Kim, and Surya Nepal.
\newblock End-to-end evaluation of federated learning and split learning for
  {Internet of Things}.
\newblock In \emph{2020 IEEE 39th International Symposium on Reliable
  Distributed Systems (SRDS)}, pages 91--100, 2020.
\newblock \doi{10.1109/SRDS51746.2020.00017}.

\bibitem[Gupta and Raskar(2018)]{gupta2018distributed}
Otkrist Gupta and Ramesh Raskar.
\newblock Distributed learning of deep neural network over multiple agents.
\newblock \emph{Journal of Network and Computer Applications}, 116:\penalty0
  1--8, 2018.
\newblock \doi{10.1016/j.jnca.2018.05.003}.

\bibitem[Han et~al.(2024)Han, Huang, Tian, Tang, and Liu]{han2024convergence}
Pengchao Han, Chao Huang, Geng Tian, Ming Tang, and Xin Liu.
\newblock Convergence analysis of split federated learning on heterogeneous
  data.
\newblock In \emph{Advances in Neural Information Processing Systems},
  volume~37, pages 103476--103544, 2024.
\newblock \doi{10.52202/079017-3287}.

\bibitem[Hardt et~al.(2016)Hardt, Recht, and Singer]{hardt2016train}
Moritz Hardt, Ben Recht, and Yoram Singer.
\newblock Train faster, generalize better: Stability of stochastic gradient
  descent.
\newblock In \emph{International Conference on Machine Learning}, volume~48 of
  \emph{PMLR}, pages 1225--1234, 2016.

\bibitem[He et~al.(2016)He, Zhang, Ren, and Sun]{he2016deep}
Kaiming He, Xiangyu Zhang, Shaoqing Ren, and Jian Sun.
\newblock Deep residual learning for image recognition.
\newblock In \emph{Proceedings of the IEEE Conference on Computer Vision and
  Pattern Recognition}, pages 770--778, 2016.
\newblock \doi{10.1109/CVPR.2016.90}.

\bibitem[Karimi et~al.(2016)Karimi, Nutini, and Schmidt]{karimi2016linear}
Hamed Karimi, Julie Nutini, and Mark Schmidt.
\newblock Linear convergence of gradient and proximal-gradient methods under
  the {Polyak--\L{}ojasiewicz} condition.
\newblock In \emph{Machine Learning and Knowledge Discovery in Databases ({ECML
  PKDD})}, volume 9851 of \emph{LNCS}, pages 795--811. Springer, 2016.
\newblock \doi{10.1007/978-3-319-46128-1_50}.

\bibitem[Krizhevsky(2009)]{krizhevsky2009learning}
Alex Krizhevsky.
\newblock Learning multiple layers of features from tiny images.
\newblock Technical report, University of Toronto, 2009.

\bibitem[Lei and Ying(2020)]{lei2020fine}
Yunwen Lei and Yiming Ying.
\newblock Fine-grained analysis of stability and generalization for stochastic
  gradient descent.
\newblock In \emph{International Conference on Machine Learning}, volume 119 of
  \emph{PMLR}, pages 5809--5819, 2020.

\bibitem[Lei and Ying(2021)]{lei2021sharper}
Yunwen Lei and Yiming Ying.
\newblock Sharper generalization bounds for learning with gradient-dominated
  objective functions.
\newblock In \emph{International Conference on Learning Representations}, 2021.

\bibitem[Lei et~al.(2025)Lei, Sun, and Liu]{lei2025minibatchlocal}
Yunwen Lei, Tao Sun, and Mingrui Liu.
\newblock Minibatch and local {SGD}: Algorithmic stability and linear speedup
  in generalization.
\newblock \emph{Applied and Computational Harmonic Analysis}, 79:\penalty0
  101795, 2025.
\newblock \doi{10.1016/j.acha.2025.101795}.

\bibitem[Li and Lyu(2023)]{li2023sequentialfed}
Yipeng Li and Xinchen Lyu.
\newblock Convergence analysis of sequential federated learning on
  heterogeneous data.
\newblock In \emph{Advances in Neural Information Processing Systems},
  volume~36, pages 56700--56755, 2023.
\newblock \doi{10.52202/075280-2477}.

\bibitem[Liao et~al.(2024)Liao, Xu, Xu, Yao, Huang, and
  Qiao]{liao2024parallelsfl}
Yunming Liao, Yang Xu, Hongli Xu, Zhiwei Yao, Liusheng Huang, and Chunming
  Qiao.
\newblock {ParallelSFL}: A novel split federated learning framework tackling
  heterogeneity issues.
\newblock In \emph{Proceedings of the 30th Annual International Conference on
  Mobile Computing and Networking}, pages 845--860, 2024.
\newblock \doi{10.1145/3636534.3690665}.

\bibitem[Lin et~al.(2024)Lin, Hu, Zhang, Chen, Fang, Chen, Li, Vepakomma, and
  Gao]{lin2024splitlora}
Zheng Lin, Xuanjie Hu, Yuxin Zhang, Zhe Chen, Zihan Fang, Xianhao Chen, Ang Li,
  Praneeth Vepakomma, and Yue Gao.
\newblock {SplitLoRA}: A split parameter-efficient fine-tuning framework for
  large language models.
\newblock \emph{arXiv preprint arXiv:2407.00952}, 2024.

\bibitem[Lin et~al.(2025)Lin, Wei, Chen, Lam, Chen, Gao, and
  Luo]{lin2025hierarchical}
Zheng Lin, Wei Wei, Zhe Chen, Chan-Tong Lam, Xianhao Chen, Yue Gao, and Jun
  Luo.
\newblock Hierarchical split federated learning: Convergence analysis and
  system optimization.
\newblock \emph{IEEE Transactions on Mobile Computing}, 24\penalty0
  (10):\penalty0 9352--9367, 2025.
\newblock \doi{10.1109/TMC.2025.3565509}.

\bibitem[McMahan et~al.(2017)McMahan, Moore, Ramage, Hampson, and {Ag{\"u}era y
  Arcas}]{mcmahan2017communication}
H.~Brendan McMahan, Eider Moore, Daniel Ramage, Seth Hampson, and Blaise
  {Ag{\"u}era y Arcas}.
\newblock Communication-efficient learning of deep networks from decentralized
  data.
\newblock In \emph{International Conference on Artificial Intelligence and
  Statistics}, volume~54 of \emph{PMLR}, pages 1273--1282, 2017.

\bibitem[Merity et~al.(2017)Merity, Xiong, Bradbury, and
  Socher]{merity2017pointer}
Stephen Merity, Caiming Xiong, James Bradbury, and Richard Socher.
\newblock Pointer sentinel mixture models.
\newblock In \emph{International Conference on Learning Representations}, 2017.

\bibitem[Poirot et~al.(2019)Poirot, Vepakomma, Chang, Kalpathy-Cramer, Gupta,
  and Raskar]{poirot2019split}
Maarten~G. Poirot, Praneeth Vepakomma, Ken Chang, Jayashree Kalpathy-Cramer,
  Rajiv Gupta, and Ramesh Raskar.
\newblock Split learning for collaborative deep learning in healthcare.
\newblock \emph{arXiv preprint arXiv:1912.12115}, 2019.

\bibitem[Sefidgaran et~al.(2024)Sefidgaran, Chor, Zaidi, and
  Wan]{sefidgaran2023lessons}
Milad Sefidgaran, Romain Chor, Abdellatif Zaidi, and Yijun Wan.
\newblock Lessons from generalization error analysis of federated learning: You
  may communicate less often!
\newblock In \emph{International Conference on Machine Learning}, volume 235 of
  \emph{PMLR}, pages 44093--44135, 2024.

\bibitem[Srebro et~al.(2010)Srebro, Sridharan, and
  Tewari]{srebro2010smoothness}
Nathan Srebro, Karthik Sridharan, and Ambuj Tewari.
\newblock Smoothness, low noise and fast rates.
\newblock In \emph{Advances in Neural Information Processing Systems},
  volume~23, pages 2199--2207, 2010.

\bibitem[Stich(2019)]{stich2018local}
Sebastian~U. Stich.
\newblock Local {SGD} converges fast and communicates little.
\newblock In \emph{International Conference on Learning Representations}, 2019.

\bibitem[Sun et~al.(2023)Sun, Shen, and Tao]{sun2023fedinit}
Yan Sun, Li~Shen, and Dacheng Tao.
\newblock Understanding how consistency works in federated learning via
  stage-wise relaxed initialization.
\newblock In \emph{Advances in Neural Information Processing Systems},
  volume~36, pages 80543--80574, 2023.
\newblock \doi{10.52202/075280-3530}.

\bibitem[Sun et~al.(2024)Sun, Niu, and Wei]{sun2024understanding}
Zhenyu Sun, Xiaochun Niu, and Ermin Wei.
\newblock Understanding generalization of federated learning via stability:
  Heterogeneity matters.
\newblock In \emph{International Conference on Artificial Intelligence and
  Statistics}, volume 238 of \emph{PMLR}, pages 676--684, 2024.

\bibitem[Thapa et~al.(2022)Thapa, Mahawaga~Arachchige, Camtepe, and
  Sun]{thapa2022splitfed}
Chandra Thapa, Pathum~Chamikara Mahawaga~Arachchige, Seyit Camtepe, and Lichao
  Sun.
\newblock {SplitFed}: When federated learning meets split learning.
\newblock In \emph{Proceedings of the AAAI Conference on Artificial
  Intelligence}, volume~36, pages 8485--8493, 2022.
\newblock \doi{10.1609/aaai.v36i8.20825}.
\newblock Issue 8.

\bibitem[Tirana et~al.(2026)Tirana, Tsigkari, Solans~Noguero, and
  Kourtellis]{tirana2026forgotten}
Joana Tirana, Dimitra Tsigkari, David Solans~Noguero, and Nicolas Kourtellis.
\newblock Data heterogeneity and forgotten labels in split federated learning.
\newblock In \emph{Proceedings of the AAAI Conference on Artificial
  Intelligence}, volume~40, pages 25940--25948, 2026.
\newblock \doi{10.1609/aaai.v40i31.39794}.
\newblock Issue 31.

\bibitem[Vepakomma et~al.(2018)Vepakomma, Gupta, Swedish, and
  Raskar]{vepakomma2018splithealth}
Praneeth Vepakomma, Otkrist Gupta, Tristan Swedish, and Ramesh Raskar.
\newblock Split learning for health: Distributed deep learning without sharing
  raw patient data.
\newblock \emph{arXiv preprint arXiv:1812.00564}, 2018.

\bibitem[Wu et~al.(2023)Wu, Li, Qu, Zhou, Shen, Zhuang, Li, and
  Shi]{wu2023splitwireless}
Wen Wu, Mushu Li, Kaige Qu, Conghao Zhou, Xuemin Shen, Weihua Zhuang, Xu~Li,
  and Weisen Shi.
\newblock Split learning over wireless networks: Parallel design and resource
  management.
\newblock \emph{IEEE Journal on Selected Areas in Communications}, 41\penalty0
  (4):\penalty0 1051--1066, 2023.
\newblock \doi{10.1109/JSAC.2023.3242704}.

\bibitem[Wu and He(2018)]{wu2018groupnorm}
Yuxin Wu and Kaiming He.
\newblock Group normalization.
\newblock In \emph{Proceedings of the European Conference on Computer Vision
  (ECCV)}, pages 3--19, 2018.
\newblock \doi{10.1007/978-3-030-01261-8_1}.

\bibitem[Zeng et~al.(2024)Zeng, Wu, Liu, Pan, Tang, and
  Xu]{zeng2024understanding}
Dun Zeng, Zheshun Wu, Shiyu Liu, Yu~Pan, Xiaoying Tang, and Zenglin Xu.
\newblock Understanding generalization of federated learning: The trade-off
  between model stability and optimization.
\newblock \emph{arXiv preprint arXiv:2411.16303}, 2024.

\bibitem[Zhang et~al.(2015)Zhang, Zhao, and LeCun]{zhang2015character}
Xiang Zhang, Junbo Zhao, and Yann LeCun.
\newblock Character-level convolutional networks for text classification.
\newblock In \emph{Advances in Neural Information Processing Systems},
  volume~28, pages 649--657, 2015.

\end{thebibliography}
\clearpage

% Keep page numbers continuous and give the appendix unique PDF destinations.
\setcounter{section}{0}
\setcounter{equation}{0}
\setcounter{figure}{0}
\setcounter{table}{0}
\setcounter{algorithm}{0}
\renewcommand{\theHsection}{S\arabic{section}}
\renewcommand{\theHsubsection}{\theHsection.\arabic{subsection}}
\renewcommand{\theHsubsubsection}{\theHsubsection.\arabic{subsubsection}}
\renewcommand{\theHequation}{S\arabic{equation}}
\renewcommand{\theHtable}{S\arabic{table}}
\renewcommand{\theHfigure}{S\arabic{figure}}
\renewcommand{\thesection}{S\arabic{section}}
\renewcommand{\thesubsection}{\thesection.\arabic{subsection}}
\renewcommand{\thesubsubsection}{\thesubsection.\arabic{subsubsection}}
\renewcommand{\theequation}{S\arabic{equation}}
\renewcommand{\thefigure}{S\arabic{figure}}
\renewcommand{\thetable}{S\arabic{table}}
\renewcommand{\thealgorithm}{S\arabic{algorithm}}

\let\proof\savedproof
\let\endproof\endsavedproof
\renewcommand{\qedsymbol}{\BlackBox}
\setcounter{secnumdepth}{3}
\let\theorem\supptheorem
\let\endtheorem\endsupptheorem
\let\lemma\supplemma
\let\endlemma\endsupplemma
\let\proposition\suppproposition
\let\endproposition\endsuppproposition
\let\corollary\suppcorollary
\let\endcorollary\endsuppcorollary
\let\definition\suppdefinition
\let\enddefinition\endsuppdefinition
\let\assumption\suppassumption
\let\endassumption\endsuppassumption
\let\remark\suppremark
\let\endremark\endsuppremark
\newcommand{\proofmark}[3]{\pdfbookmark[#1]{#2}{proof.#3}}
\AddToHook{env/theorem/before}{\Needspace{4\baselineskip}}
\AddToHook{env/corollary/before}{\Needspace{4\baselineskip}}

\AddToHook{env/lemma/before}{\Needspace{4\baselineskip}}
\AddToHook{env/proof/before}{\Needspace{4\baselineskip}}
\AddToHook{cmd/subsection/before}{\Needspace{6\baselineskip}}
\AddToHook{cmd/subsubsection/before}{\Needspace{6\baselineskip}}
\AddToHook{env/remark/before}{\Needspace{7\baselineskip}}

\ShortHeadings{\hyperlink{appendix.0}{Appendix}\enspace\textbar\enspace Cut Placement and Generalization in Split Learning}{Liang, Sun, Wang, Wang, Ding, Cao and Shen}
\thispagestyle{plain}
\pdfbookmark[0]{Appendix}{appendix}
\begin{center}
{\Large\bfseries Appendix\par}
\medskip
{\small Equation and result numbers without an S refer to the main text.
Table~\ref{tab:notation} lists the notation.\par}
\end{center}

% The appendix contents start with S1. The PDF outline covers the entire paper.
\addtocontents{toc}{\protect\setcounter{tocdepth}{3}}
\begingroup
\makeatletter
\setcounter{tocdepth}{-1}
\setlength{\parskip}{0pt}
\setlength{\parindent}{0pt}
\renewcommand*\l@section[2]{%
  \ifnum\c@tocdepth>\z@
    \addpenalty{-\@highpenalty}\vskip 10pt
    \begingroup
      \normalsize\bfseries\setlength{\baselineskip}{12pt}%
      \@dottedtocline{1}{0em}{2.15em}{#1}{#2}%
    \endgroup
  \fi}
\renewcommand*\l@subsection{\@dottedtocline{2}{1.6em}{2.8em}}
\renewcommand*\l@subsubsection{\@dottedtocline{3}{3.4em}{3.6em}}
\small\setlength{\baselineskip}{13.3pt}
\renewcommand{\@dotsep}{4.4}
\@starttoc{toc}
\makeatother
\endgroup
\clearpage

\section{Algorithms and Outputs}
\label{sec:supp-algorithms}

Each client takes \(K\) steps per round. Algorithm~\ref{alg:supp-local}
computes both gradients before updating either block. Algorithm~\ref{alg:supp-round}
specifies which updates reach the next client.

\begin{algorithm}[H]
\caption{Local updates on client \(m\) at cut \(L_c\), denoted by \(\mathrm{Local}_m\)}
\label{alg:supp-local}
\begin{algorithmic}[1]
\REQUIRE Pair \((\boldsymbol\omega_c,\boldsymbol\omega_s)\), data \(S_m\), stepsize \(\eta\ge0\) and \(K\ge1\).
\FOR{\(k=0,\ldots,K-1\)}
  \STATE Draw \(i\) uniformly with replacement from \(\{1,\ldots,N\}\) and set \((x,y)=Z_{im}\).
  \STATE Client \(m\) sends \(a^{L_c}=h_{L_c}(\boldsymbol\omega_c;x)\) to the server.
  \STATE The server computes \(\mathbf g_s=\nabla_s\ell(h_s(\boldsymbol\omega_s;a^{L_c}),y)\) and sends
  \(\nabla_{a^{L_c}}\ell(h_s(\boldsymbol\omega_s;a^{L_c}),y)\) to client \(m\).
  \STATE Client \(m\) computes \(\mathbf g_c=J_c^\top\nabla_{a^{L_c}}\ell(h_s(\boldsymbol\omega_s;a^{L_c}),y)\).
  \STATE \((\boldsymbol\omega_c,\boldsymbol\omega_s)\gets
  (\boldsymbol\omega_c-\eta\mathbf g_c,\boldsymbol\omega_s-\eta\mathbf g_s)\).
\ENDFOR
\STATE \textbf{return} \((\boldsymbol\omega_c,\boldsymbol\omega_s)\).
\end{algorithmic}
\end{algorithm}

\begin{algorithm}[H]
\caption{One round from \(\boldsymbol\omega^{(t)}\) to \(\boldsymbol\omega^{(t+1)}\)}
\label{alg:supp-round}
\begin{algorithmic}[1]
\IF{SSL}
  \STATE \((\boldsymbol\omega_c,\boldsymbol\omega_s)\gets\boldsymbol\omega^{(t)}\).
  \FOR{\(m=\pi_t(1),\ldots,\pi_t(M)\) in order}
    \STATE \((\boldsymbol\omega_c,\boldsymbol\omega_s)\gets\mathrm{Local}_m(\boldsymbol\omega_c,\boldsymbol\omega_s)\).
  \ENDFOR
  \STATE \(\boldsymbol\omega^{(t+1)}\gets(\boldsymbol\omega_c,\boldsymbol\omega_s)\).
\ELSIF{SFL-V1}
  \FOR{each client \(m\) in parallel}
    \STATE \((\boldsymbol\omega_{c,m},\boldsymbol\omega_{s,m})\gets\mathrm{Local}_m(\boldsymbol\omega_c^{(t)},\boldsymbol\omega_s^{(t)})\).
  \ENDFOR
  \STATE \(\boldsymbol\omega^{(t+1)}\gets M^{-1}\sum_m(\boldsymbol\omega_{c,m},\boldsymbol\omega_{s,m})\).
\ELSIF{SFL-V2}
  \STATE \(\boldsymbol\omega_s\gets\boldsymbol\omega_s^{(t)}\).
  \FOR{\(m=\pi_t(1),\ldots,\pi_t(M)\) in order}
    \STATE \((\boldsymbol\omega_{c,m},\boldsymbol\omega_s)\gets\mathrm{Local}_m(\boldsymbol\omega_c^{(t)},\boldsymbol\omega_s)\).
  \ENDFOR
  \STATE \(\boldsymbol\omega^{(t+1)}\gets(M^{-1}\sum_m\boldsymbol\omega_{c,m},\boldsymbol\omega_s)\).
\ENDIF
\end{algorithmic}
\end{algorithm}

Starting from data-independent \(\boldsymbol\omega^{(0)}\), run Algorithm~\ref{alg:supp-round} for \(t=0,\ldots,T-1\) with independent uniform client permutations \(\pi_t\) (without replacement) and uniform local index draws (with replacement) independent of data and prior history.
Main-text Section~\ref{sec:analysis} outputs \(\bar{\boldsymbol\omega}=T^{-1}\sum_{t<T}\boldsymbol\omega^{(t)}\) (convex) or \(\widehat{\boldsymbol\omega}=\boldsymbol\omega^{(\widehat t)}\) with independent uniform \(\widehat t\in\{0,\ldots,T-1\}\) (nonconvex); Proposition~\ref{prop:reversal} also compares \(\boldsymbol\omega^{(T)}\). Neighboring runs share all randomness, including \(\boldsymbol\omega^{(0)}\) and \(\widehat t\).

\section{Proof Setting and Notation}
\label{sec:supp-proof-setting}

We use main-text Section~\ref{sec:preliminaries}, Assumptions~\ref{ass:smooth}--\ref{ass:cut-layer-regularity} and the loss and
convex empirical-gap self-bounds in Remark~\ref{rmk:main-constant-roles}. Additional conditions are
stated where needed. Parameter norms are Euclidean (Frobenius for matrices) and written \(\|\cdot\|\) (or \(\|\cdot\|_2\) when contrasted with Frobenius norms), and derivative norms are induced operator norms \(\|\cdot\|_2\). The notation
\(\phi_{z,L_c}\) makes the sample and cut explicit when necessary. We suppress \(L_c\) when the cut is fixed.
Stability and moment bounds allow the marginal data laws in
Section~\ref{sec:common-tools}; generalization uses independent observations.

\begin{table}[!htbp]
\centering
\small
\setlength{\heavyrulewidth}{0.7pt}
\setlength{\lightrulewidth}{0.35pt}
\setlength{\cmidrulewidth}{0.3pt}
\setlength{\tabcolsep}{5pt}
\renewcommand{\arraystretch}{1.12}
\begin{tabular}{@{}>{\raggedright\arraybackslash}p{0.21\linewidth}
                  >{\raggedright\arraybackslash}p{\dimexpr0.79\linewidth-10pt\relax}@{}}
\toprule
\textbf{Symbol} & \textbf{Meaning} \\
\midrule
\multicolumn{2}{@{}l}{\textbf{Data, model and training}}\\[2pt]
\(M,N\) & Clients and examples per client; \(MN\) examples in total.\\
\(K,T,\eta\) & Local steps per client per round, rounds and stepsize.\\
\(\mathcal D_m,S_m,S\) & Client distribution, local dataset and collection \(S=(S_1,\ldots,S_M)\).\\
\(Z_{im},S^{(im)}\) & Example \(i\) on client \(m\) and dataset with that example replaced.\\
\(\pi_t(j)\) & Client visited at position \(j\) in round \(t\).\\
\(L,L_c\) & Network depth and cut layer; client layers are \(1,\ldots,L_c\).\\
\(\boldsymbol\omega=(\boldsymbol\omega_c,\boldsymbol\omega_s)\) & Full model and its client and server blocks. \(W^i\) denotes layer \(i\)'s parameters.\\
\(h_{L_c},h_s,a,J_c\) & Client and server networks, cut representation and client Jacobian.\\
\(f,\phi\) & Sample loss and server loss, \(f(\boldsymbol\omega;z)=\phi(\boldsymbol\omega_s,a)\).\\
\(\boldsymbol\omega^{(t)},\mathcal A(S)\) & Round start and output. The bounds use the mean \(\bar{\boldsymbol\omega}\) or a uniform draw \(\widehat{\boldsymbol\omega}\) over \(t<T\). Proposition~\ref{prop:reversal} also considers \(\boldsymbol\omega^{(T)}\).\\
\midrule
\multicolumn{2}{@{}l}{\textbf{Risks and stability}}\\[2pt]
\(R_{S_m},R_m;\ R_S,R\) & Local empirical and population risks; corresponding client averages.\\
\(\boldsymbol\omega_S^\ast,\boldsymbol\omega^\ast,R_S^\ast\) & Empirical and population minimizers; \(R_S^\ast=R_S(\boldsymbol\omega_S^\ast)\).\\
\(\epsilon_{\rm gen},\epsilon_{\rm opt}\) & Expected generalization error and empirical optimization gap.\\
\(\Delta_{\mathcal A}^2,\Delta_{\boldsymbol\omega^{(t)}}^2\) & Mean squared distances over replacements at output and after \(t\) rounds.\\
\(\Delta_{\rm V2}^2\) & SFL-V2 output stability; \(\Delta_{\rm V2}^2=\Delta_{\bar{\boldsymbol\omega}}^2\) in convex results.\\
\(D_c^2,D_s^2,D_0^2\) & Mean squared initial distances to the empirical minimizer. \(D_0^2=D_c^2+D_s^2\).\\
\(\Delta_0\) & Initial optimization gap \(\mathbb E[R_S(\boldsymbol\omega^{(0)})-\inf_{\boldsymbol\omega\in\Omega_{L_c}}R_S(\boldsymbol\omega)]\).\\
\(V,\chi_M\) & Sampling factor \(V=\frac{TK}{N}(1-\frac1N)+\frac{T^2K^2}{N^2}\); \(\chi_M=\mathbf1_{\{M>1\}}\).\\
\(H\) & Sampling factor \(H=\frac{TK}{N}(1+\frac{TK}{N})\).\\
\(b\) & Protocol-dependent energy coefficient in main-text Eq.~(\ref{eq:main-convex-generalization-smallness}).\\
\(\mu,\gamma\) & PL constant and free parameter in the generalization bound, both positive.\\
\midrule
\multicolumn{2}{@{}l}{\textbf{Regularity at the cut}}\\[2pt]
\(\Omega_{L_c},\beta\) & Analysis region and loss smoothness constant.\\
\(\Lambda_{L_c}\) & Client Jacobian bound.\\
\(L_a,L_s,L_{sa},\beta_c\) & Gradient Lipschitz bounds for cut features, server, coupling and client.\\
\(B_c,B_s\) & Client and server gradient-energy constants; \(B_c=\Lambda_{L_c}^2L_a\), \(B_s=L_s\).\\
\(\lambda_{L_c},\beta_{L_c}\) & Cross-block and full-gradient Lipschitz bounds; \(\lambda_{L_c}=\Lambda_{L_c}L_{sa}\).\\
\bottomrule
\end{tabular}
\caption{Notation used in the main text and appendix.}
\label{tab:notation}
\end{table}

% Keep the normal text size and leading throughout the proof sections.
\begingroup
\setlength{\abovedisplayskip}{6pt plus 2pt minus 1pt}
\setlength{\belowdisplayskip}{6pt plus 2pt minus 1pt}
\setlength{\abovedisplayshortskip}{0pt plus 2pt}
\setlength{\belowdisplayshortskip}{4pt plus 2pt minus 1pt}
\setlength{\jot}{2.5pt}
\section{Technical Lemmas}
\label{sec:technical-tools}

%====================================================================
\subsection[Protocol updates and cut invariance (Proposition~\ref*{prop:main-exact-cut-invariance})]{Protocol updates and cut invariance}
\label{sec:common-tools}

Throughout, \(C>0\) denotes a universal numerical constant that may change
from line to line, and \(c>0\) denotes a sufficiently small universal
constant. We write \(A\lesssim B\) if \(A\le CB\).

For
\(m=\pi_t(j)\) and \(0\le k<K\), the chronological index is
\(\tau=(j-1)K+k\). In SFL-V1, \(\tau=(m-1)K+k\) only enumerates the parallel
branches. We write \(\boldsymbol\omega_m^{(t,k)}\) for the actual full pair
before client \(m\)'s \(k\)-th update. In SFL-V2, this pair consists of the client's own
replica and the current shared server; the server subscript identifies the
interaction rather than a replica. Sampling and shared randomness follow
main-text Sections~\ref{sec:alg} and \ref{sec:stability-generalization-prelim}.

For stability and moment bounds, each \(Z_{im}\) has marginal law
\(\mathcal D_m\), and \(S'\) is an independent copy of the entire dataset
\(S\); observations within \(S\) need not be independent. Let \(U\) denote
the common algorithmic randomness, independent of \((S,S')\), including
initialization, client orders, local sample indices and the random output index.
The generalization arguments use the independent observation setting of
main-text Section~\ref{sec:stability-generalization-prelim}.

\begin{proof}[Proof of Proposition~\ref{prop:main-exact-cut-invariance}]
Use the same initialization, stepsize and randomness as in Proposition~\ref{prop:main-exact-cut-invariance}.
Main-text Eq.~(\ref{eq:elem_update}) updates both blocks using the gradient on one sampled example.
Identical parameters at cuts $r,r'$ therefore remain identical after that update. This argument also allows a
common stepsize that varies between interactions.
For SSL, induction over the $MK$ interactions and then the rounds uses
\[
\boldsymbol\omega_{[r]}^{(t+1,0)}
=\boldsymbol\omega_{[r]}^{(t,MK)}
=\boldsymbol\omega_{[r']}^{(t,MK)}
=\boldsymbol\omega_{[r']}^{(t+1,0)}.
\]
For SFL-V1, equal anchors initialize equal replicas; applying
main-text Eq.~(\ref{eq:elem_update}) at every local step gives
\[
\begin{aligned}
\boldsymbol\omega_{m,[r]}^{(t,0)}
&=\boldsymbol\omega_{[r]}^{(t)}
=\boldsymbol\omega_{[r']}^{(t)}
=\boldsymbol\omega_{m,[r']}^{(t,0)},\\
\boldsymbol\omega_{m,[r]}^{(t,k+1)}
&=\boldsymbol\omega_{m,[r]}^{(t,k)}
-\eta\nabla f(\boldsymbol\omega_{m,[r]}^{(t,k)};z)
=\boldsymbol\omega_{m,[r']}^{(t,k+1)},\\
\boldsymbol\omega_{[r]}^{(t+1)}
&=\frac1M\sum\nolimits_{m=1}^M\boldsymbol\omega_{m,[r]}^{(t,K)}
=\frac1M\sum\nolimits_{m=1}^M\boldsymbol\omega_{m,[r']}^{(t,K)}
=\boldsymbol\omega_{[r']}^{(t+1)}.
\end{aligned}
\]
The common initialization starts both inductions.
Applying these identities separately to \(S\) and \(S^{(im)}\) shows
that any common cut-independent output rule also preserves the distance
in Definition~\ref{def:on-average-l2-stability} and the output risks whenever defined.
\end{proof}

\begin{remark}[Cut dependence in SFL-V2]
\label{rmk:sflv2-cut-dependence}
\label{rmk:scope-cut-invariance}
A network with one active scalar parameter $\theta$ and loss $\theta^2/2$
illustrates the SFL-V2 cut dependence in main-text Eq.~(\ref{eq:v2-cut-round-increments}). With $M=2$, $K=1$
and identical client data, placing the parameter on the client or server gives
\[
\theta^+_{\rm client}
=\tfrac12[(1-\eta)\theta+(1-\eta)\theta]=(1-\eta)\theta,
\qquad
\theta^+_{\rm server}=(1-\eta)^2\theta.
\]
The updates differ for $0<\eta<1$ and $\theta\ne0$. Placing an identity layer
before and after the trainable layer realizes both cuts within the same network.
\end{remark}

\subsection{Gradient energy}
\label{sec:gradient-representation-tools}

All derivative comparisons use the common convex product region, including
mixed states, with ambient derivatives and the norms in Section~\ref{sec:supp-proof-setting}.
Empty sums and derivatives of empty blocks are zero; empty products are one.

The chain rule gives separate bounds on client and server gradient energy.

\begin{lemma}[Gradient energy]
\label{lem:cutlayer-gradient}
Under Assumption~\ref{ass:cut-layer-regularity}, for every
\(\boldsymbol\omega=(\boldsymbol\omega_c,\boldsymbol\omega_s)\) in the common
regularity region and every \(z=(x,y)\),
\[
\begin{aligned}
\|\nabla_c f(\boldsymbol\omega;z)\|_2^2
&\le 2B_c f(\boldsymbol\omega;z),\qquad
\|\nabla_s f(\boldsymbol\omega;z)\|_2^2
\le 2B_s f(\boldsymbol\omega;z),\\
\|\nabla f(\boldsymbol\omega;z)\|_2^2
&\le 2\bigl(B_c+B_s\bigr)f(\boldsymbol\omega;z).
\end{aligned}
\]
\end{lemma}

\begin{proof}
Fix \(\boldsymbol\omega\) and \(z\), with \(a=h_{L_c}(\boldsymbol\omega_c;x)\). By the chain rule and Assumption~\ref{ass:cut-layer-regularity},
\begin{align*}
\|\nabla_c f(\boldsymbol\omega;z)\|_2^2
&=\|D_{\boldsymbol\omega_c}h_{L_c}(\boldsymbol\omega_c;x)^\top\nabla_a\phi_{z,L_c}(\boldsymbol\omega_s,a)\|_2^2\\*
&\le\Lambda_{L_c}^2\cdot 2L_a(L_c)\phi_{z,L_c}(\boldsymbol\omega_s,a)=2B_c f(\boldsymbol\omega;z),\\*
\|\nabla_s f(\boldsymbol\omega;z)\|_2^2
&=\|\nabla_s\phi_{z,L_c}(\boldsymbol\omega_s,a)\|_2^2
\le 2L_s(L_c)\phi_{z,L_c}(\boldsymbol\omega_s,a)=2B_s f(\boldsymbol\omega;z),
\end{align*}
and adding the two orthogonal block norms gives \(\|\nabla f(\boldsymbol\omega;z)\|_2^2\le 2(B_c+B_s)f(\boldsymbol\omega;z)\).
\end{proof}

\subsection{Local drift and losses within a round}
\label{sec:drift-loss-tools}

\begin{lemma}[Local drift]
\label{lem:local-drift-cut}
Let \(\boldsymbol\omega^{(h+1)}=\boldsymbol\omega^{(h)}
-\eta\nabla f(\boldsymbol\omega^{(h)};Z_h)\), \(h=0,\ldots,K-1\).
For every \(1\le k\le K\),
\[
\mathbb E\|\boldsymbol\omega^{(k)}-\boldsymbol\omega^{(0)}\|_2^2
\le2\eta^2k\min\{\beta,B_c+B_s\}
\sum\nolimits_{h=0}^{k-1}\mathbb E f(\boldsymbol\omega^{(h)};Z_h),
\]
and the cumulative drift of the pre-update states satisfies
\[
\sum\nolimits_{k=0}^{K-1}
\mathbb E\|\boldsymbol\omega^{(k)}-\boldsymbol\omega^{(0)}\|_2^2
\le\eta^2K(K-1)\min\{\beta,B_c+B_s\}
\sum\nolimits_{h=0}^{K-1}\mathbb E f(\boldsymbol\omega^{(h)};Z_h).
\]
\end{lemma}

\begin{proof}
For any sequence of updates \(v^{(h+1)}=v^{(h)}-\eta g_h\) (\(h=0,\ldots,\ell-1\), \(\ell\ge1\)), telescoping and Cauchy--Schwarz give
\(\mathbb E\|v^{(k)}-v^{(0)}\|_2^2\le \eta^2 k\sum_{h=0}^{k-1}\mathbb E\|g_h\|_2^2\) for \(1\le k\le\ell\).
Reversing sums for \(\ell\ge2\) (and noting the sum is zero for \(\ell=1\)) gives the triangular bound
\begin{equation}
\label{eq:triangular-drift-sum}
\begin{aligned}
\sum_{k=0}^{\ell-1}\mathbb E\|v^{(k)}-v^{(0)}\|_2^2
&\le\eta^2\sum_{h=0}^{\ell-2}\!\left(\sum_{k=h+1}^{\ell-1}k\right)\!\mathbb E\|g_h\|_2^2
=\frac{\eta^2}{2}\sum_{h=0}^{\ell-2}[\ell(\ell-1)-h(h+1)]\mathbb E\|g_h\|_2^2\\
&\le\frac{\eta^2\ell(\ell-1)}{2}\sum_{h=0}^{\ell-1}\mathbb E\|g_h\|_2^2.
\end{aligned}
\end{equation}
By Lemma~\ref{lem:cutlayer-gradient} and the loss self-bound, \(\|\nabla f(\boldsymbol\omega;z)\|_2^2\le2\min\{\beta,B_c+B_s\}f(\boldsymbol\omega;z)\).
Substituting this with \(\ell=K\) and \(g_h=\nabla f(\boldsymbol\omega^{(h)};Z_h)\) proves both claims, using \(f\ge0\) and no independence among draws. If \(\eta=0\), all updates are zero; if \(\beta=0\), the explicit self-bound makes all gradients zero; both give zero drift.
\end{proof}

\begin{lemma}[Losses within a round]
\label{lem:path-loss-pullback}
Fix \((i_0,m_0)\in[N]\times[M]\) and a run on
\(\widehat S\in\{S,S^{(i_0m_0)}\}\) with stepsize \(\eta\ge0\).
Let \(\boldsymbol\omega^{(t)}\) be its round anchor and
\(\boldsymbol\omega_m^{(t,k)}\) the actual client--server pair immediately
before client \(m\)'s \(k\)-th update in that round,
\(m\in[M]\), \(k=0,\ldots,K-1\).
Assume the corresponding stepsize condition:
\[
\begin{aligned}
&\eta MK\beta\le\tfrac12\quad\text{(SSL)},
\qquad \eta K\beta\le\tfrac12\quad\text{(SFL-V1)},\\
&\eta^2\beta_{L_c}[K(K-1)B_c+MK(MK-1)B_s]
\le\tfrac12\quad\text{(SFL-V2)}.
\end{aligned}
\]
The empirical and combined losses along the update path satisfy
\begin{gather}
\label{eq:empirical-path-loss-pullback}
\frac1{MK}\sum_{m=1}^M\sum_{k=0}^{K-1}\mathbb E
R_{\widehat S_m}(\boldsymbol\omega_m^{(t,k)})
\le4\mathbb E R_{\widehat S}(\boldsymbol\omega^{(t)}),
\\*
\label{eq:path-loss-pullback}
\frac1{MK}\sum_{m=1}^M\sum_{k=0}^{K-1}\mathbb E\!\left[
R_{\widehat S_m}(\boldsymbol\omega_m^{(t,k)})
+R_m(\boldsymbol\omega_m^{(t,k)})\right]
\le6\mathbb E\!\left[R_{\widehat S}(\boldsymbol\omega^{(t)})
+R(\boldsymbol\omega^{(t)})\right].
\end{gather}
For SFL-V2, \(\eta MK(\beta_{L_c}+B_c+B_s)\le1/2\) is a simpler
sufficient condition.
\end{lemma}

\begin{proof}
If \(\eta=0\), every update is zero, so all pre-update states equal \(\boldsymbol\omega^{(t)}\). If \(\beta=0\), the explicit self-bound forces every gradient to vanish, giving the same conclusion. In both cases the bounds are immediate; suppose therefore that \(\eta,\beta>0\).

For any \(\boldsymbol u,\boldsymbol v\in\Omega_{L_c}\), smoothness, the self-bound \(\|\nabla f(\boldsymbol u;z)\|_2^2\le2\beta f(\boldsymbol u;z)\), and Young's inequality give
\[
f(\boldsymbol v;z)
\le f(\boldsymbol u;z)+\sqrt{2\beta f(\boldsymbol u;z)}\|\boldsymbol v-\boldsymbol u\|_2+\frac\beta2\|\boldsymbol v-\boldsymbol u\|_2^2
\le 2f(\boldsymbol u;z)+\beta\|\boldsymbol v-\boldsymbol u\|_2^2,
\]
which is preserved under empirical averaging and integration against \(\mathcal D_m\).

Condition on \(\widehat S\) and the complete history before round \(t\); expectations remain conditional until the final paragraph. Since only finitely many permutation and local-index sequences occur in one round, all conditional empirical sums below are finite, and fresh uniform local draws satisfy \(\mathbb E[f(\boldsymbol\omega_m^{(t,k)};Z)\mid\text{pre-draw}]=R_{\widehat S_m}(\boldsymbol\omega_m^{(t,k)})\).
Write
\[
\mathcal L:=\sum_{m=1}^M\sum_{k=0}^{K-1}\mathbb E R_{\widehat S_m}(\boldsymbol\omega_m^{(t,k)}),
\qquad
\mathcal E:=\sum_{m=1}^M\sum_{k=0}^{K-1}\mathbb E\|\boldsymbol\omega_m^{(t,k)}-\boldsymbol\omega^{(t)}\|_2^2.
\]
We instantiate the triangular drift bound \eqref{eq:triangular-drift-sum} for each protocol.

\proofmark{3}{SSL along the full client sequence}{ssl-path}%
For SSL, indexing chronologically by \(\tau=(j-1)K+k\) with \(m_\tau=\pi_t(j)\) and path length \(\ell=MK\), the full-gradient self-bound \(\|\mathbf g^{(t,r)}\|_2^2\le2\beta f\) and \(\eta MK\beta\le1/2\) give
\[
\beta\mathcal E\le\eta^2\beta^2 MK(MK-1)\mathcal L\le\tfrac14\mathcal L\le\tfrac12\mathcal L.
\]

\proofmark{3}{SFL-V1 along a local path}{v1-path}%
For SFL-V1, summing \eqref{eq:triangular-drift-sum} over \(M\) parallel replicas of length \(\ell=K\) with \(\|\mathbf g_m^{(t,h)}\|_2^2\le2\beta f\) and \(\eta K\beta\le1/2\) gives
\[
\beta\mathcal E\le\eta^2\beta^2 K(K-1)\mathcal L\le\tfrac14\mathcal L\le\tfrac12\mathcal L.
\]

\proofmark{3}{SFL-V2 and the shared server}{v2-path}%
For SFL-V2, split \(\mathcal E=\mathcal E_c+\mathcal E_s\) into client and server displacements. Applying \eqref{eq:triangular-drift-sum} to each client replica (length \(\ell=K\), \(\|\mathbf g_c\|_2^2\le2B_c f\) by Lemma~\ref{lem:cutlayer-gradient}) and to the shared server chronologically (length \(\ell=MK\), \(\|\mathbf g_s\|_2^2\le2B_s f\)), then using \(\beta\le\beta_{L_c}\) and the stated SFL-V2 condition, gives
\[
\beta\mathcal E=\beta(\mathcal E_c+\mathcal E_s)\le\eta^2\beta[K(K-1)B_c+MK(MK-1)B_s]\mathcal L\le\tfrac12\mathcal L.
\]
The simpler sufficient condition follows from
\begin{align*}
\eta^2\beta_{L_c}[K(K-1)B_c+MK(MK-1)B_s]
&\le(\eta MK)^2\beta_{L_c}(B_c+B_s)\\*
&\le\tfrac14[\eta MK(\beta_{L_c}+B_c+B_s)]^2\le\tfrac1{16}\le\tfrac12.
\end{align*}

Because every client appears exactly \(K\) times in each protocol, the loss comparison at \(\boldsymbol\omega^{(t)}\) yields
\[
\mathcal L\le 2MK R_{\widehat S}(\boldsymbol\omega^{(t)})+\beta\mathcal E\le 2MK R_{\widehat S}(\boldsymbol\omega^{(t)})+\tfrac12\mathcal L.
\]
Since the conditional sum \(\mathcal L\) is finite, subtracting \(\frac12\mathcal L\) gives \(\mathcal L\le 4MK R_{\widehat S}(\boldsymbol\omega^{(t)})\) and \(\beta\mathcal E\le\frac12\mathcal L\le2MK R_{\widehat S}(\boldsymbol\omega^{(t)})\).
Integrating the pointwise comparison against \(\mathcal D_m\) (counting each anchor risk \(K\) times) then gives
\begin{align*}
\sum_{m=1}^M\sum_{k=0}^{K-1}\mathbb E\!\left[R_{\widehat S_m}(\boldsymbol\omega_m^{(t,k)})+R_m(\boldsymbol\omega_m^{(t,k)})\right]
&\le 4MK R_{\widehat S}(\boldsymbol\omega^{(t)})+2MK R(\boldsymbol\omega^{(t)})+\beta\mathcal E\\*
&\le 6MK\!\left[R_{\widehat S}(\boldsymbol\omega^{(t)})+R(\boldsymbol\omega^{(t)})\right].
\end{align*}
Dividing by \(MK\) and taking total expectations proves \eqref{eq:empirical-path-loss-pullback} and \eqref{eq:path-loss-pullback}. If population anchor risk is infinite, \eqref{eq:path-loss-pullback} holds trivially; absorption used only finite conditional empirical sums. In SFL-V2 with \(K=1\), pre-update client displacement vanishes, but server displacement need not vanish when \(M>1\).
\end{proof}

%====================================================================
\subsection{Permutation identities and perturbation bounds}
\label{sec:common-sampling-tools}

The identity also holds conditional on the dataset and pre-round history when they fix the vectors, since the new permutation remains uniform.

\begin{lemma}[Partial sums under a random permutation]
\label{lem:client-order-prefix-identity}
Let \(u_1,\ldots,u_M\) be vectors satisfying
\(\sum_{m=1}^{M}u_m=0\), and let
\(\pi=(\pi_1,\ldots,\pi_M)\) be a uniformly random permutation of \([M]\),
independent of these vectors. If \(M\ge2\), then for every
\(q\in\{0,\ldots,M\}\),
\begin{equation}
\label{eq:client-order-prefix-identity}
\mathbb E_{\pi}
\left\|
\sum_{j=1}^{q}u_{\pi_j}
\right\|_2^2
=
\frac{q(M-q)}{M-1}
\cdot
\frac1M\sum_{m=1}^{M}\|u_m\|_2^2.
\end{equation}
Moreover,
\(\mathbb E_{\pi}[\sum_{j=1}^{q}u_{\pi_j}]=0\), and
\(\sum_{j=1}^{M}u_{\pi_j}=0\) almost surely. If \(M=1\), then \(u_1=0\), so
every partial sum is zero.
\end{lemma}

\begin{proof}
For \(M=1\), centering gives \(u_1=0\). For \(M\ge2\), \(\sum_{m\ne m'}\langle u_m,u_{m'}\rangle=\|\sum_m u_m\|_2^2-\sum_m\|u_m\|_2^2=-\sum_m\|u_m\|_2^2\).
Each client appears among the first \(q\) positions with probability \(q/M\), and each ordered pair of distinct clients with probability \(q(q-1)/(M(M-1))\). Hence \(\mathbb E_\pi[\sum_{j=1}^q u_{\pi_j}]=\frac qM\sum_m u_m=0\), \(\sum_{j=1}^M u_{\pi_j}=\sum_m u_m=0\), and
\[
\mathbb E_\pi\Bigl\|\sum\nolimits_{j=1}^q u_{\pi_j}\Bigr\|_2^2
=\left(\frac qM-\frac{q(q-1)}{M(M-1)}\right)\sum\nolimits_{m=1}^M\|u_m\|_2^2
=\frac{q(M-q)}{M-1}\frac1M\sum\nolimits_{m=1}^M\|u_m\|_2^2.\qedhere
\]
\end{proof}

We next sum the squared norms of the partial sums when each client takes \(K\) consecutive steps under the same conditioning.

\begin{lemma}[Partial sums for consecutive local updates]
\label{lem:client-prefix-contiguous-final}
Let \(u_1,\ldots,u_M\) be vectors, \(\bar u=M^{-1}\sum_{m=1}^{M}u_m\), and \(\pi=(\pi_1,\ldots,\pi_M)\) a uniformly random permutation of \([M]\). If \(M\ge2\), then
\begin{equation}
\label{eq:client-contiguous-basic}
\mathbb E_\pi\sum\nolimits_{q=0}^{M-1}\Bigl\|\sum\nolimits_{\ell=1}^{q}(u_{\pi_\ell}-\bar u)\Bigr\|_2^2
=\frac{M+1}6\sum\nolimits_{m=1}^{M}\|u_m-\bar u\|_2^2
\le\frac M4\sum\nolimits_{m=1}^{M}\|u_m-\bar u\|_2^2.
\end{equation}
For \(K\ge1\) consecutive steps per client in order \(\pi\), writing \(m_{qK+i}=\pi_{q+1}\) (\(0\le q<M\), \(0\le i<K\)),
\begin{equation}
\label{eq:client-contiguous-K}
\mathbb E_\pi\sum_{\tau=0}^{MK-1}\Bigl\|\sum_{j=0}^{\tau-1}(u_{m_j}-\bar u)\Bigr\|_2^2
=\frac{K(MK^2+1)}6\sum_{m=1}^{M}\|u_m-\bar u\|_2^2
\le\frac{MK^3}4\sum_{m=1}^{M}\|u_m-\bar u\|_2^2.
\end{equation}
For \(M=1\), \(u_1-\bar u=0\), so both identities hold trivially.
\end{lemma}

\begin{proof}
The case \(M=1\) is trivial; assume \(M\ge2\) and set \(S_u:=M^{-1}\sum_{m=1}^M\|u_m-\bar u\|_2^2\).
By Lemma~\ref{lem:client-order-prefix-identity} and \(\sum_{q=0}^{M-1}q(M-q)=M(M-1)(M+1)/6\), summing \eqref{eq:client-order-prefix-identity} over \(0\le q<M\) gives \(\frac{M(M+1)}{6}S_u\le\frac{M^2}{4}S_u\) (since \(M+1\le3M/2\)), proving \eqref{eq:client-contiguous-basic}.

For \(\tau=qK+i\) (\(0\le q<M\), \(0\le i<K\)), split \(\sum_{j=0}^{\tau-1}(u_{m_j}-\bar u)=K\sum_{\ell=1}^q(u_{\pi_\ell}-\bar u)+i(u_{\pi_{q+1}}-\bar u)\).
Each ordered pair of distinct clients occupies any two positions with probability \(1/(M(M-1))\), so
\[
\mathbb E_\pi\Bigl\langle\sum\nolimits_{\ell=1}^q(u_{\pi_\ell}-\bar u),u_{\pi_{q+1}}-\bar u\Bigr\rangle
=\frac{q}{M(M-1)}\sum\nolimits_{m\ne m'}\langle u_m-\bar u,u_{m'}-\bar u\rangle
=-\frac{q}{M-1}S_u,
\]
and \(\mathbb E_\pi\|u_{\pi_{q+1}}-\bar u\|_2^2=S_u\). Expanding the square and using Lemma~\ref{lem:client-order-prefix-identity} yields
\[
\mathbb E_\pi\Bigl\|\sum\nolimits_{j=0}^{qK+i-1}(u_{m_j}-\bar u)\Bigr\|_2^2
=\left[\frac{K^2q(M-q)-2Kiq}{M-1}+i^2\right]S_u.
\]
Summing the bracket over \(0\le q<M\) and \(0\le i<K\) using the first and second power sums gives
\[
\frac{MK^3(M+1)}{6}-\frac{MK^2(K-1)}{2}+\frac{MK(K-1)(2K-1)}{6}=\frac{M^2K^3+MK}{6}.
\]
Multiplying by \(S_u\) gives \eqref{eq:client-contiguous-K}, where \(MK\le M^2K^3/2\) since \(M\ge2\) and \(K\ge1\).
\end{proof}

\begin{lemma}[Block gradient differences]
\label{lem:cut-resolved-block-perturbation}
For \(\boldsymbol\omega=(\boldsymbol\omega_c,\boldsymbol\omega_s),\,\boldsymbol\omega'=(\boldsymbol\omega_c',\boldsymbol\omega_s')\in\Omega_{c,L_c}\times\Omega_{s,L_c}\) under Assumption~\ref{ass:cut-layer-regularity},
\[
\begin{aligned}
\|\nabla_c f(\boldsymbol\omega;z)-\nabla_c f(\boldsymbol\omega';z)\|_2
&\le\beta_c(L_c)\|\boldsymbol\omega_c-\boldsymbol\omega_c'\|_2+\lambda_{L_c}\|\boldsymbol\omega_s-\boldsymbol\omega_s'\|_2,\\
\|\nabla_s f(\boldsymbol\omega;z)-\nabla_s f(\boldsymbol\omega';z)\|_2
&\le\lambda_{L_c}\|\boldsymbol\omega_c-\boldsymbol\omega_c'\|_2+L_s(L_c)\|\boldsymbol\omega_s-\boldsymbol\omega_s'\|_2,
\end{aligned}
\]
and consequently \(\|\nabla f(\boldsymbol\omega;z)-\nabla f(\boldsymbol\omega';z)\|_2\le\bigl\|\bigl(\begin{smallmatrix}\beta_c(L_c)&\lambda_{L_c}\\\lambda_{L_c}&L_s(L_c)\end{smallmatrix}\bigr)\bigr\|_2\|\boldsymbol\omega-\boldsymbol\omega'\|_2\le\beta_{L_c}\|\boldsymbol\omega-\boldsymbol\omega'\|_2\).
\end{lemma}

\begin{proof}
Set \(a=h_{L_c}(\boldsymbol\omega_c;x)\) and \(a'=h_{L_c}(\boldsymbol\omega_c';x)\). Applying the scalar mean-value theorem to \(\langle v,h_{L_c}(\cdot;x)\rangle\) along the segment in \(\Omega_{c,L_c}\) for every unit vector \(v\) gives
\begin{align*}
\|a-a'\|_2=\sup_{\|v\|_2=1}|\langle v,a-a'\rangle|
&\le\sup_{0<\theta<1}\|D_{\boldsymbol\omega_c}h_{L_c}(\boldsymbol\omega_c'+\theta(\boldsymbol\omega_c-\boldsymbol\omega_c');x)\|_2\|\boldsymbol\omega_c-\boldsymbol\omega_c'\|_2\\*
&\le\Lambda_{L_c}\|\boldsymbol\omega_c-\boldsymbol\omega_c'\|_2.
\end{align*}
Inserting the admissible mixed state \((\boldsymbol\omega_c',\boldsymbol\omega_s)\) and applying Assumption~\ref{ass:cut-layer-regularity} yields
\begin{align*}
&\|\nabla_c f(\boldsymbol\omega;z)-\nabla_c f(\boldsymbol\omega';z)\|_2\\*
&\quad\le\|\nabla_c f(\boldsymbol\omega_c,\boldsymbol\omega_s;z)-\nabla_c f(\boldsymbol\omega_c',\boldsymbol\omega_s;z)\|_2\\*
&\qquad +\|D_{\boldsymbol\omega_c}h_{L_c}(\boldsymbol\omega_c';x)^\top[\nabla_a\phi_{z,L_c}(\boldsymbol\omega_s,a')-\nabla_a\phi_{z,L_c}(\boldsymbol\omega_s',a')]\|_2\\*
&\quad\le\beta_c(L_c)\|\boldsymbol\omega_c-\boldsymbol\omega_c'\|_2+\Lambda_{L_c}L_{sa}(L_c)\|\boldsymbol\omega_s-\boldsymbol\omega_s'\|_2,\\[4pt]
&\|\nabla_s f(\boldsymbol\omega;z)-\nabla_s f(\boldsymbol\omega';z)\|_2\\*
&\quad\le\|\nabla_s\phi_{z,L_c}(\boldsymbol\omega_s,a)-\nabla_s\phi_{z,L_c}(\boldsymbol\omega_s,a')\|_2
 +\|\nabla_s\phi_{z,L_c}(\boldsymbol\omega_s,a')-\nabla_s\phi_{z,L_c}(\boldsymbol\omega_s',a')\|_2\\*
&\quad\le L_{sa}(L_c)\|a-a'\|_2+L_s(L_c)\|\boldsymbol\omega_s-\boldsymbol\omega_s'\|_2
\le\lambda_{L_c}\|\boldsymbol\omega_c-\boldsymbol\omega_c'\|_2+L_s(L_c)\|\boldsymbol\omega_s-\boldsymbol\omega_s'\|_2.
\end{align*}
Squaring, adding, and bounding the resulting 2-vector norm by the induced spectral norm of \(\bigl(\begin{smallmatrix}\beta_c(L_c)&\lambda_{L_c}\\\lambda_{L_c}&L_s(L_c)\end{smallmatrix}\bigr)\) gives
\[
\|\nabla f(\boldsymbol\omega;z)-\nabla f(\boldsymbol\omega';z)\|_2^2
\le\left\|\begin{pmatrix}\beta_c(L_c)&\lambda_{L_c}\\\lambda_{L_c}&L_s(L_c)\end{pmatrix}\right\|_2^2\|\boldsymbol\omega-\boldsymbol\omega'\|_2^2
\le\beta_{L_c}^2\|\boldsymbol\omega-\boldsymbol\omega'\|_2^2,
\]
and taking square roots completes the proof.
\end{proof}

After \(t\) rounds, the mean squared distance between the two models is
\begin{equation}
\label{eq:delta-round-anchor}
\Delta_{\boldsymbol\omega^{(t)}}^2:=\frac1{MN}\sum_{m=1}^{M}\sum_{i=1}^{N}
\mathbb E_{S,S',\mathcal A}
\left\|\boldsymbol\omega^{(t)}(S)
-\boldsymbol\omega^{(t)}(S^{(im)})\right\|_2^2,
\end{equation}
where \(S^{(im)}\) replaces \(Z_{im}\) in \(S\) by its independent copy \(Z_{im}^\prime\).
Both runs share \(U\), including initialization, client orders and sample indices.

%====================================================================
\subsection[Generalization from model stability (Lemma~\ref*{lem:smooth-stability-to-generalization})]{Generalization from model stability}
\label{sec:smooth-stability-proof}

\begin{proof}[Proof of Lemma~\ref{lem:smooth-stability-to-generalization}]
Following \citet{lei2020fine}, for each \((i,m)\), exchanging \(Z_{im}\) and \(Z'_{im}\) conditionally on all other records and \(U\) preserves the joint law of \((S,S^{(im)},Z_{im},Z'_{im},U)\). By nonnegativity and independence of \(Z'_{im}\) from \((S,U)\),
\begin{equation}
\label{eq:smooth-generalization-risk-exchange}
\begin{aligned}
\frac1{MN}\sum_{m,i}\mathbb E f(\mathcal A(S^{(im)});Z_{im})
&=\frac1{MN}\sum_{m,i}\mathbb E f(\mathcal A(S);Z'_{im})\\*
&=\frac1{MN}\sum_{m=1}^M N\,\mathbb E R_m(\mathcal A(S))
=\mathbb E R(\mathcal A(S)).
\end{aligned}
\end{equation}
(Here \(1/(MN)\) averages replacement positions and is distinct from the conditional local draw probability \(1/N\).)

For \(\boldsymbol\omega,\boldsymbol\omega'\in\Omega_{L_c}\), smoothness, Cauchy--Schwarz, the self-bound, and \(ab\le a^2/(2\gamma)+\gamma b^2/2\) give
\begin{equation}
\label{eq:smooth-generalization-pointwise}
f(\boldsymbol\omega';z)-f(\boldsymbol\omega;z)
\le\sqrt{2\beta f(\boldsymbol\omega;z)}\|\boldsymbol\omega'-\boldsymbol\omega\|_2+\frac\beta2\|\boldsymbol\omega'-\boldsymbol\omega\|_2^2
\le\frac\beta\gamma f(\boldsymbol\omega;z)+\frac{\beta+\gamma}{2}\|\boldsymbol\omega'-\boldsymbol\omega\|_2^2.
\end{equation}
Applying \eqref{eq:smooth-generalization-pointwise} at \(\boldsymbol\omega=\mathcal A(S)\), \(\boldsymbol\omega'=\mathcal A(S^{(im)})\), \(z=Z_{im}\), adding \(f(\mathcal A(S);Z_{im})\), and averaging over \((i,m)\) yields
\[
0\le\mathbb E R(\mathcal A(S))
=\frac1{MN}\sum_{m,i}\mathbb E f(\mathcal A(S^{(im)});Z_{im})
\le\left(1+\frac\beta\gamma\right)\mathbb E R_S(\mathcal A(S))+\frac{\beta+\gamma}{2}\Delta_{\mathcal A}^2<\infty.
\]
Hence both risks are integrable, and subtracting \(\mathbb E R_S(\mathcal A(S))\) proves main-text Lemma~\ref{lem:smooth-stability-to-generalization}.
\end{proof}

\section{Optimization}
\label{sec:optimization-analysis}

\subsection{Optimization bounds}
\label{sec:optimization-bounds}
\label{sec:fullmodel-optimization-setting}
\label{sec:convex-v2-optimization-setting}
\label{sec:nonconvex-v2-optimization-setting}

Condition on a fixed dataset \(S\) with integers \(M,N,K,T\ge1\), constant stepsize \(\eta>0\), and the indices of Section~\ref{sec:common-tools}; expectations are over initialization and training randomness conditional on \(S\). Write \(\Omega=\Omega_{L_c}\); all states and comparison segments lie in \(\Omega\).

\smallskip\noindent Under the \emph{common convex setting}, assume Assumptions~\ref{ass:smooth}--\ref{ass:cut-layer-regularity}, joint sample convexity on \(\Omega\), \(\boldsymbol\omega_S^\ast\in\Omega\) with finite \(R_{S_m}(\boldsymbol\omega_S^\ast)\), \(\mathbb E\|\boldsymbol\omega^{(0)}-\boldsymbol\omega_S^\ast\|^2<\infty\) (and \(\mathbb E R_S(\boldsymbol\omega^{(0)})<\infty\)), and the round-anchor empirical-gap self-bound of main-text Remark~\ref{rmk:main-constant-roles}.

\smallskip
\begingroup
\setlength{\parfillskip}{0pt plus .72\linewidth}
\noindent Under the \emph{common nonconvex setting}, assume Assumptions~\ref{ass:smooth}--\ref{ass:cut-layer-regularity}, the loss self-bound of Section~\ref{sec:supp-proof-setting}, and \(\mathbb E R_S(\boldsymbol\omega^{(0)})<\infty\). We need neither attainment of the infimum over \(\Omega\) nor a gap self-bound.\par
\endgroup

\begin{theorem}[Convex optimization for SSL and SFL-V1]
\label{thm:fullmodel-convex}
In the common convex setting, suppose \(\eta K\beta\le1/256\) for SFL-V1 or \(\eta MK\beta\le1/256\) for SSL. Then
\begin{align}
&\frac1T\sum_{t<T}\mathbb E[R_S(\boldsymbol\omega^{(t)})-R_S^\ast]\le\frac{\mathbb E\|\boldsymbol\omega^{(0)}-\boldsymbol\omega_S^\ast\|^2}{\eta KT}\notag\\*
&\qquad +160\min\{\beta,B_c+B_s\}\left[\frac\eta M+\eta^2K(K-1)\beta\right]R_S^\ast
\qquad\text{(SFL-V1)},\label{eq:fullmodel-convex-vone}\\[4pt]
&\frac1T\sum_{t<T}\mathbb E[R_S(\boldsymbol\omega^{(t)})-R_S^\ast]\le\frac{\mathbb E\|\boldsymbol\omega^{(0)}-\boldsymbol\omega_S^\ast\|^2}{\eta MKT}\notag\\*
&\qquad +160\min\{\beta,B_c+B_s\}[\eta+\eta^2MK^2\beta]R_S^\ast
\qquad\text{(SSL)}.\label{eq:fullmodel-convex-ssl}
\end{align}
\end{theorem}
\noindent\hyperref[proof:fullmodel-convex]{Proof in Section~\ref*{sec:fullmodel-proofs}.}

\Needspace{10\baselineskip}
\begin{theorem}[Nonconvex optimization for SSL and SFL-V1]
\label{thm:fullmodel-nonconvex}
In the common nonconvex setting with the same stepsize restrictions, the randomized output \(\widehat{\boldsymbol\omega}\) satisfies
\begin{align}
&\mathbb E\|\nabla R_S(\widehat{\boldsymbol\omega})\|^2\le\frac{2\mathbb E[R_S(\boldsymbol\omega^{(0)})-\inf_{\boldsymbol\omega\in\Omega}R_S(\boldsymbol\omega)]}{\eta KT}\notag\\*
&\qquad +16\min\{\beta,B_c+B_s\}\left[\frac{\eta\beta}M+\eta^2K(K-1)\beta^2\right]
\frac1T\sum_{t<T}\mathbb E R_S(\boldsymbol\omega^{(t)})
\quad\text{(SFL-V1)},\label{eq:fullmodel-nonconvex-vone}\\[4pt]
&\mathbb E\|\nabla R_S(\widehat{\boldsymbol\omega})\|^2\le\frac{2\mathbb E[R_S(\boldsymbol\omega^{(0)})-\inf_{\boldsymbol\omega\in\Omega}R_S(\boldsymbol\omega)]}{\eta MKT}\notag\\*
&\qquad +320\min\{\beta,B_c+B_s\}[\eta\beta+\eta^2MK^2\beta^2]
\frac1T\sum_{t<T}\mathbb E R_S(\boldsymbol\omega^{(t)})
\quad\text{(SSL)}.\label{eq:fullmodel-nonconvex-ssl}
\end{align}
Both inequalities remain valid with \(\min\{\beta,B_c+B_s\}\) replaced by \(\beta\).
\end{theorem}
\noindent\hyperref[proof:fullmodel-nonconvex]{Proof in Section~\ref*{sec:fullmodel-proofs}.}

Independent uniform selection connects anchor sums to the randomized output for every \(T\ge1\) (conditioning on \(\widehat t\) gives \(\mathbb E\psi(\boldsymbol\omega^{(\widehat t)})=\sum_{t<T}\mathbb P(\widehat t=t)\mathbb E\psi(\boldsymbol\omega^{(t)})=T^{-1}\sum_{t<T}\mathbb E\psi(\boldsymbol\omega^{(t)})\) for \(\psi\in\{R_S,\|\nabla R_S\|^2\}\)):
\begin{equation}
\mathbb E\|\nabla R_S(\widehat{\boldsymbol\omega})\|^2
=\frac1T\sum_{t<T}\mathbb E\|\nabla R_S(\boldsymbol\omega^{(t)})\|^2,
\qquad
\mathbb E R_S(\widehat{\boldsymbol\omega})
=\frac1T\sum_{t<T}\mathbb E R_S(\boldsymbol\omega^{(t)}).
\label{eq:fullmodel-uniform-output}
\end{equation}

\begin{theorem}[Convex optimization for SFL-V2]
\label{thm:native-v2-convex-optimization}
In the common convex setting with \(\eta MK\beta_{L_c}\le1/128\), the SFL-V2 round anchors satisfy
\begin{equation}
\label{eq:native-v2-convex-loss}
\begin{aligned}
&\frac1T\sum_{t=0}^{T-1}\mathbb E\bigl[R_S(\boldsymbol\omega^{(t)})-R_S^\ast\bigr]
\le\frac{\mathbb E\|\boldsymbol\omega_c^{(0)}-\boldsymbol\omega_{c,S}^\ast\|^2}{\eta KT}
 +\frac{\mathbb E\|\boldsymbol\omega_s^{(0)}-\boldsymbol\omega_{s,S}^\ast\|^2}{\eta MKT}\\
&\quad +32\eta\left(\frac{\min\{B_c,\beta\}}M+\min\{B_s,\beta\}\right)R_S^\ast\\
&\quad +16\eta^2\beta_{L_c}\bigl(K(K-1)\min\{B_c,\beta\}+\mathbf1_{\{M\ge2\}}MK^2\min\{B_s,\beta\}\bigr)R_S^\ast.
\end{aligned}
\end{equation}
The bound also holds for \(\mathbb E R_S(T^{-1}\sum_{t=0}^{T-1}\boldsymbol\omega^{(t)})-R_S^\ast\).
\end{theorem}
\noindent\hyperref[proof:native-v2-convex]{Proof in Section~\ref*{sec:convex-v2-optimization-proof}.}

\begin{theorem}[Nonconvex optimization for SFL-V2]
\label{thm:native-v2-nonconvex-stationarity}
In the common nonconvex setting, if \(\eta MK\beta_{L_c}\le1/12\), then for SFL-V2 (see Section~\ref{sec:nonconvex-v2-optimization-proof})
\begin{equation}
\label{eq:native-v2-nonconvex-loss}
\begin{aligned}
&\frac1T\sum_{t=0}^{T-1}\mathbb E\bigl[\|\nabla_cR_S(\boldsymbol\omega^{(t)})\|^2+M\|\nabla_sR_S(\boldsymbol\omega^{(t)})\|^2\bigr]
\le\frac{2\mathbb E[R_S(\boldsymbol\omega^{(0)})-\inf_{\boldsymbol\omega\in\Omega}R_S(\boldsymbol\omega)]}{\eta KT}\\
&\quad +\Bigg[\eta\beta_{L_c}\left(\frac{6\min\{B_c,\beta\}}M+9M\min\{B_s,\beta\}\right)\\
&\qquad +36\eta^2K(K-1)\bigl(\beta_c(L_c)^2+M\lambda_{L_c}^2\bigr)\min\{B_c,\beta\}\\
&\qquad +12\eta^2\mathbf1_{\{M>1\}}(M^2K^2+M)\left(L_s(L_c)^2+\frac{\lambda_{L_c}^2}{M}\right)\min\{B_s,\beta\}\Bigg]
\frac1T\sum_{t=0}^{T-1}\mathbb E R_S(\boldsymbol\omega^{(t)}).
\end{aligned}
\end{equation}
\end{theorem}

\Needspace{7\baselineskip}
\subsection{Proofs of the optimization bounds}
\label{sec:optimization-proofs}
All three subsections below use the setting and notation of Section~\ref{sec:optimization-bounds}.

\subsubsection[SSL and SFL-V1 (Theorems~\ref*{thm:fullmodel-convex} and~\ref*{thm:fullmodel-nonconvex})]{SSL and SFL-V1}
\label{sec:fullmodel-proofs}
We first establish the shared round-level recursions and protocol drift bounds in three steps, then complete Theorems~\ref{thm:fullmodel-convex} and~\ref{thm:fullmodel-nonconvex} by telescoping.

\smallskip\noindent\textbf{Step 1: Integrability, martingale orthogonality, and round second moment.}
Conditioning first on \(\boldsymbol\omega^{(0)}\), finitely many index and permutation histories occur through round \(T\), so conditional sums are finite before absorption.
By smoothness, Cauchy--Schwarz, the self-bound and \(2ab\le a^2+b^2\), for \(x,y\in\Omega\),
\begin{align}
f(y;z)&\le f(x;z)+\langle\nabla f(x;z),y-x\rangle+\frac\beta2\|y-x\|^2\le2f(x;z)+\beta\|y-x\|^2,
\label{eq:fullmodel-loss-comparison}\\
f(x;Z_{im})&\le MN R_S(x),\qquad \|\nabla f(x;Z_{im})\|^2\le2\beta MN R_S(x).
\label{eq:fullmodel-finite-sample-energy}
\end{align}
(For globally \(\beta\)-smooth \(R_S\) with \(\beta>0\), \(R_S^\ast\le R_S(x-\beta^{-1}\nabla R_S(x))\le R_S(x)-\frac1{2\beta}\|\nabla R_S(x)\|^2\) implies the empirical-gap self-bound; if \(\beta=0\), the loss self-bound forces \(\nabla f\equiv0\) on \(\Omega\), so iterates are constant, nonconvex stationarity vanishes, and convexity gives \(R_S(w)-R_S^\ast=0\).) Hence one step satisfies \(R_S(x-\eta\nabla f(x;Z_{im}))\le(2+2\eta^2\beta^2MN)R_S(x)\), and SFL-V1 averaging satisfies \(R_S(M^{-1}\sum_m y_m)\le2R_S(x)+\frac\beta M\sum_m\|y_m-x\|^2\) by Jensen's inequality and \eqref{eq:fullmodel-loss-comparison}.

Because each round applies finitely many such steps, \(\mathbb E R_S(\boldsymbol\omega^{(0)})<\infty\) propagates finite loss and displacement moments through round \(T\). In the convex case, smoothness and \(\mathbb E\|\boldsymbol\omega^{(0)}-\boldsymbol\omega_S^\ast\|^2<\infty\) (with \(\boldsymbol\omega_S^\ast\in\Omega\)) already imply \(\mathbb E R_S(\boldsymbol\omega^{(0)})<\infty\), so every unconditional expectation below is finite.

By Lemma~\ref{lem:cutlayer-gradient} and the loss self-bound,
\begin{equation}
\label{eq:fullmodel-minimum-energy}
\|\nabla f(x;z)\|^2\le2\min\{\beta,B_c+B_s\} f(x;z).
\end{equation}

Fix a round $t$, write $w=\boldsymbol\omega^{(t)}$, and enumerate its
$MK$ actual pre-update states as $x_r$, $0\le r<MK$. In SSL this is the
chronological order; in SFL-V1 it orders states by client and then by local step. Set
$g_r=\nabla f(x_r;Z_r)$ and
$\xi_r=g_r-\nabla R_{S_{m_r}}(x_r)$. The history $\mathcal H_r$ contains
$S$, initialization, earlier rounds, the current SSL permutation, and all
earlier revealed indices in this enumeration. Both $x_r$ and $m_r$ are
$\mathcal H_r$-measurable. Fresh sampling gives
\begin{equation}
\label{eq:fullmodel-conditional-means}
\mathbb E[g_r\mid\mathcal H_r]=\nabla R_{S_{m_r}}(x_r),\quad
\mathbb E[f(x_r;Z_r)\mid\mathcal H_r]=R_{S_{m_r}}(x_r),\quad
\mathbb E[\xi_r\mid\mathcal H_r]=0.
\end{equation}
For $r<q$, $\xi_r$ is $\mathcal H_q$-measurable, so
$\mathbb E\langle\xi_r,\xi_q\rangle
=\mathbb E\langle\xi_r,\mathbb E[\xi_q\mid\mathcal H_q]\rangle=0$.

Write \(R_t=\mathbb E R_S(\boldsymbol\omega^{(t)})\), \({\mathcal L}=\sum_{r<MK}\mathbb E R_{S_{m_r}}(x_r)\), \({\mathcal E}=\sum_{r<MK}\mathbb E\|x_r-w\|^2\), and \({\mathcal V}=\sum_{r<MK}\mathbb E\|\xi_r\|^2\). Both protocols have round update
\begin{equation}
\label{eq:fullmodel-round-clock}
\begin{aligned}
w^+&=w-a\sum_{r<MK}g_r,\\
(a,h)&=(\eta/M,\eta K)\ \text{(V1)},\quad
(a,h)=(\eta,\eta MK)\ \text{(SSL)},\quad h=aMK.
\end{aligned}
\end{equation}
The stepsize conditions imply those of Lemma~\ref{lem:path-loss-pullback} (which holds conditionally on round entry and unconditionally). Combining Lemma~\ref{lem:path-loss-pullback} with \eqref{eq:fullmodel-conditional-means} and \eqref{eq:fullmodel-minimum-energy} gives
\begin{equation}
\label{eq:fullmodel-path-energy}
\begin{aligned}
{\mathcal L}\le4MKR_t,\qquad
{\mathcal V}&\le\sum_{r<MK}\mathbb E\|g_r\|^2\le2\min\{\beta,B_c+B_s\}{\mathcal L}\\ &\le8\min\{\beta,B_c+B_s\}MKR_t.
\end{aligned}
\end{equation}

For the gradient moment, write
$G_t=\mathbb E\|\nabla R_S(\boldsymbol\omega^{(t)})\|^2$.
Every client occurs exactly $K$ times. Two squared triangle inequalities,
the orthogonality above, and Cauchy--Schwarz give
\begin{align}
\mathbb E\left\|\sum\nolimits_{r<MK}g_r\right\|^2
&\le2{\mathcal V}+2\mathbb E\left\|\sum\nolimits_{r<MK}\nabla R_{S_{m_r}}(x_r)\right\|^2
\notag\\*
&\le2{\mathcal V}+4M^2K^2G_t+
4\mathbb E\left\|\sum\nolimits_{r<MK}
[\nabla R_{S_{m_r}}(x_r)-\nabla R_{S_{m_r}}(w)]\right\|^2
\notag\\*
&\le2{\mathcal V}+4M^2K^2G_t+4MK\beta^2{\mathcal E}.
\label{eq:fullmodel-round-second-moment}
\end{align}
Here $\sum_r\nabla R_{S_{m_r}}(w)=MK\nabla R_S(w)$ holds pathwise.

\smallskip\noindent\textbf{Step 2: One-round convex and nonconvex recursions.}
For convex losses, the segment from the anchor to each iterate lies in $\Omega$.
For each $r$, smoothness followed by convexity gives
\begin{align}
R_{S_{m_r}}(w)-R_{S_{m_r}}(\boldsymbol\omega_S^\ast)
&\le R_{S_{m_r}}(x_r)-R_{S_{m_r}}(\boldsymbol\omega_S^\ast)
+\langle\nabla R_{S_{m_r}}(x_r),w-x_r\rangle
+\frac\beta2\|x_r-w\|^2\notag\\*
&\le\langle\nabla R_{S_{m_r}}(x_r),w-\boldsymbol\omega_S^\ast\rangle
+\frac\beta2\|x_r-w\|^2.
\label{eq:fullmodel-path-comparison}
\end{align}
For the convex distance recursion, write
$U_t=\mathbb E\|\boldsymbol\omega^{(t)}-\boldsymbol\omega_S^\ast\|^2$.
Expand this distance, use conditional means in its linear term,
sum the comparison, and apply the stated anchor-gap inequality:
\begin{align}
U_{t+1}
&=U_t-2a\sum\nolimits_{r<MK}\mathbb E\langle w-\boldsymbol\omega_S^\ast,
\nabla R_{S_{m_r}}(x_r)\rangle
+a^2\mathbb E\left\|\sum\nolimits_{r<MK}g_r\right\|^2\notag\\*
&\le U_t-2h\bigl(R_t-R_S^\ast\bigr)+a\beta {\mathcal E}+2a^2{\mathcal V}+4h^2G_t+4a h\beta^2{\mathcal E}\notag\\*
&\le U_t-h(2-8h\beta)\bigl(R_t-R_S^\ast\bigr)
+a\beta(1+4h\beta){\mathcal E}+2a^2{\mathcal V}.
\label{eq:fullmodel-convex-round}
\end{align}
Here $G_t\le2\beta \bigl(R_t-R_S^\ast\bigr)$ uses the assumed empirical-gap
self-bound.

For nonconvex descent, Young's inequality with parameter $h/4$ gives
\begin{align}
&-a\left\langle\nabla R_S(w),\sum\nolimits_{r<MK}\nabla R_{S_{m_r}}(x_r)\right\rangle
\notag\\*
&\quad=-h\|\nabla R_S(w)\|^2-a\left\langle\nabla R_S(w),
\sum\nolimits_{r<MK}[\nabla R_{S_{m_r}}(x_r)-\nabla R_{S_{m_r}}(w)]\right\rangle
\notag\\*
&\quad\le-\frac{3h}4\|\nabla R_S(w)\|^2+
\frac a{MK}\left\|\sum\nolimits_{r<MK}[\nabla R_{S_{m_r}}(x_r)
-\nabla R_{S_{m_r}}(w)]\right\|^2\notag\\*
&\quad\le-\frac{3h}4\|\nabla R_S(w)\|^2+
a\beta^2\sum\nolimits_{r<MK}\|x_r-w\|^2.
\label{eq:fullmodel-nonconvex-progress}
\end{align}
Smoothness on $[w,w^+]\subseteq\Omega$, the conditional means and
\eqref{eq:fullmodel-round-second-moment} give
\begin{align}
R_{t+1}
&\le R_t-a\sum_{r<MK}\mathbb E\langle\nabla R_S(w),
\nabla R_{S_{m_r}}(x_r)\rangle+
\frac{\beta a^2}2\mathbb E\left\|\sum_{r<MK}g_r\right\|^2\notag\\*
&\le R_t-h(3/4-2h\beta)G_t
+a\beta^2(1+2h\beta){\mathcal E}+\beta a^2{\mathcal V}.
\label{eq:fullmodel-nonconvex-round}
\end{align}

\smallskip\noindent\textbf{Step 3: Protocol drift bounds (SFL-V1 local drift and SSL prefix feedback).}
Lemma~\ref{lem:local-drift-cut} on each SFL-V1 replica, followed by
\eqref{eq:fullmodel-path-energy}, preserves the exact triangular factor:
\begin{equation}
\label{eq:fullmodel-vone-loss-drift}
{\mathcal E}\le\eta^2K(K-1)\min\{\beta,B_c+B_s\}{\mathcal L}\le4\eta^2MK^2(K-1)\min\{\beta,B_c+B_s\}R_t.
\end{equation}

For SSL, put $u_m=\nabla R_{S_m}(w)-\nabla R_S(w)$. Conditional on the
history before the round, these are fixed vectors with zero sum, independent of
the new permutation, and
\begin{align}
\frac1M\sum\nolimits_m\|u_m\|^2
&=\frac1M\sum\nolimits_m\|\nabla R_{S_m}(w)\|^2-\|\nabla R_S(w)\|^2\notag\\*
&\le\frac1{MN}\sum\nolimits_{m,i}\|\nabla f(w;Z_{im})\|^2
\le2\min\{\beta,B_c+B_s\}R_S(w).
\label{eq:fullmodel-client-energy}
\end{align}
For every $0\le\tau<MK$, adding and subtracting the local means and anchor
gradients gives the following decomposition
\begin{equation}
\label{eq:fullmodel-ssl-prefix}
\sum\nolimits_{r<\tau}g_r
=\sum\nolimits_{r<\tau}\xi_r+
\sum\nolimits_{r<\tau}[\nabla R_{S_{m_r}}(x_r)-\nabla R_{S_{m_r}}(w)]
+\tau\nabla R_S(w)+\sum\nolimits_{r<\tau}u_{m_r}.
\end{equation}
We bound the summed expected squares of these four terms in order (sampling noise, smoothness drift, anchor gradient, and client order), writing \(B_{\min}=\min\{\beta,B_c+B_s\}\):
\begin{align}
&\sum\nolimits_{\tau<MK}\mathbb E\Bigl\|\sum\nolimits_{r<\tau}\xi_r\Bigr\|^2
=\sum\nolimits_{r<MK}(MK-1-r)\mathbb E\|\xi_r\|^2\notag\\*
&\qquad\le MK{\mathcal V}\le 8B_{\min}M^2K^2R_t,\label{eq:fullmodel-ssl-noise-prefix}\\
&\sum\nolimits_{\tau<MK}\mathbb E\Bigl\|\sum\nolimits_{r<\tau}[\nabla R_{S_{m_r}}(x_r)-\nabla R_{S_{m_r}}(w)]\Bigr\|^2\notag\\*
&\qquad\le\beta^2\sum\nolimits_{\tau<MK}\tau\sum\nolimits_{r<\tau}\mathbb E\|x_r-w\|^2\le M^2K^2\beta^2{\mathcal E},\label{eq:fullmodel-ssl-smooth-prefix}\\
&\sum\nolimits_{\tau<MK}\tau^2G_t=\frac{MK(MK-1)(2MK-1)}6G_t\le M^3K^3G_t,\label{eq:fullmodel-ssl-gradient-prefix}\\
&\sum\nolimits_{\tau<MK}\mathbb E\Bigl\|\sum\nolimits_{r<\tau}u_{m_r}\Bigr\|^2
=\frac{K(MK^2+1)}6\mathbb E\sum\nolimits_m\|u_m\|^2\le\frac12B_{\min}M^2K^3R_t.\label{eq:fullmodel-ssl-order-prefix}
\end{align}
The last line applies Lemma~\ref{lem:client-prefix-contiguous-final} conditionally before drawing \(\pi_t\) (and vanishes for \(M=1\)). Since \(x_\tau-w=-\eta\sum_{r<\tau}g_r\), the four-term squared-norm bound and \(M^2K^2\le M^2K^3\) give
\begin{equation}
\label{eq:fullmodel-ssl-feedback}
{\mathcal E}\le 4\eta^2M^2K^2\beta^2{\mathcal E}+4\eta^2M^3K^3G_t+34\eta^2M^2K^3B_{\min}R_t.
\end{equation}
Under \(\eta MK\beta\le1/256\), \(1-4\eta^2M^2K^2\beta^2\ge1/2\); moving the finite \(\mathcal E\) term to the left yields
\begin{equation}
\label{eq:fullmodel-ssl-loss-drift}
{\mathcal E}\le 8\eta^2M^3K^3G_t+68\eta^2M^2K^3B_{\min}R_t
\le 8\eta^2M^3K^3G_t+80\eta^2M^2K^3B_{\min}R_t.
\end{equation}

\proofmark{4}{Convex distance recursion}{full-convex}
\phantomsection\label{proof:fullmodel-convex}
\begin{proof}[Proof of Theorem~\ref{thm:fullmodel-convex}]
Since \(h\beta\le1/256\), we have \(1+4h\beta\le2\). Inserting \eqref{eq:fullmodel-path-energy} and the drift bounds \eqref{eq:fullmodel-vone-loss-drift} (SFL-V1) or \eqref{eq:fullmodel-ssl-loss-drift} (SSL, with \(G_t\le2\beta(R_t-R_S^\ast)\)) into \eqref{eq:fullmodel-convex-round} yields
\begin{align}
U_{t+1}&\le U_t-h(2-8h\beta)(R_t-R_S^\ast)+16h B_{\min}[\eta/M+\eta^2K(K-1)\beta]R_t\enspace\text{(SFL-V1)},\label{eq:fullmodel-vone-convex-substitution}\\
U_{t+1}&\le U_t-h(2-8h\beta-32h^2\beta^2)(R_t-R_S^\ast)+160h B_{\min}[\eta+\eta^2MK^2\beta]R_t\enspace\text{(SSL)}.\label{eq:fullmodel-ssl-convex-substitution}
\end{align}
In both bounds, the bracket multiplied by \(B_{\min}\) is at most \(h\beta+h^2\beta^2\), since \(B_{\min}\le\beta\), \(K(K-1)\le K^2\) and, for SSL, \(\eta^2MK^2\beta B_{\min}\le h^2\beta^2\).
\par\Needspace{5\baselineskip}
Enlarging \(16\) to \(160\) for SFL-V1 and splitting \(R_t=(R_t-R_S^\ast)+R_S^\ast\) leaves the margin
\begin{equation}
\label{eq:fullmodel-convex-absorption}
2-8h\beta-32h^2\beta^2-160(h\beta+h^2\beta^2)
=2-168h\beta-192h^2\beta^2\ge 2-\frac{168}{256}-\frac{192}{256^2}>1.
\end{equation}
Thus both protocols satisfy
\begin{equation}
\label{eq:fullmodel-convex-final-round}
U_{t+1}+h(R_t-R_S^\ast)\le U_t+160h B_{\min}R_S^\ast\times
\begin{cases}
\eta/M+\eta^2K(K-1)\beta,&\mathrm{V1},\\
\eta+\eta^2MK^2\beta,&\mathrm{SSL}.
\end{cases}
\end{equation}
Summing \(0\le t<T\), discarding \(U_T\ge0\), and dividing by \(hT>0\) proves both inequalities; joint convexity gives \(\mathbb E R_S(T^{-1}\sum_{t<T}\boldsymbol\omega^{(t)})-R_S^\ast\le T^{-1}\sum_{t<T}\mathbb E[R_S(\boldsymbol\omega^{(t)})-R_S^\ast]\).
\end{proof}

\proofmark{4}{Nonconvex descent}{full-nonconvex}
\phantomsection\label{proof:fullmodel-nonconvex}
\begin{proof}[Proof of Theorem~\ref{thm:fullmodel-nonconvex}]
Since \(h\beta\le1/256\), \(1+2h\beta\le2\). Substituting \eqref{eq:fullmodel-path-energy} and \eqref{eq:fullmodel-vone-loss-drift} (SFL-V1) or \eqref{eq:fullmodel-ssl-loss-drift} (SSL) into \eqref{eq:fullmodel-nonconvex-round} gives
\begin{align}
R_{t+1}&\le R_t-h(3/4-2h\beta)G_t+8h B_{\min}[\eta\beta/M+\eta^2K(K-1)\beta^2]R_t && \text{(SFL-V1)},\label{eq:fullmodel-vone-nonconvex-substitution}\\
R_{t+1}&\le R_t-h(3/4-2h\beta-16h^2\beta^2)G_t+160h B_{\min}[\eta\beta+\eta^2MK^2\beta^2]R_t && \text{(SSL)}.\label{eq:fullmodel-ssl-nonconvex-substitution}
\end{align}
Since \(3/4-2/256-16/256^2>1/2\), telescoping over \(0\le t<T\) yields
\begin{equation}
\label{eq:fullmodel-nonconvex-telescoping}
R_T+\frac h2\sum_{t<T}G_t\le R_0+h B_{\min}\sum_{t<T}R_t\times
\begin{cases}
8[\eta\beta/M+\eta^2K(K-1)\beta^2],&\mathrm{V1},\\
160[\eta\beta+\eta^2MK^2\beta^2],&\mathrm{SSL}.
\end{cases}
\end{equation}
Using \(R_T\ge\inf_{\boldsymbol\omega\in\Omega} R_S(\boldsymbol\omega)\), dividing by \(hT/2>0\), and applying \eqref{eq:fullmodel-uniform-output} gives both bounds (replacing \(B_{\min}\) by \(\beta\) only enlarges the nonnegative residual).
\end{proof}

\subsubsection[Convex SFL-V2 (Theorem~\ref*{thm:native-v2-convex-optimization})]{Convex SFL-V2}
\label{sec:convex-v2-optimization-proof}

\phantomsection\label{proof:native-v2-convex}
\begin{proof}[Proof of Theorem~\ref{thm:native-v2-convex-optimization}]
Fix a round \(t\), let \(\mathcal F_t\) be the dataset and pre-round history, and write \(\mathbb E_t[\cdot]=\mathbb E[\cdot\mid\mathcal F_t]\).
Use the chronological index \(\tau=(j-1)K+k\), active client \(m_\tau=\pi_t(j)\), pre-update pair \(\boldsymbol\omega^{(t,\tau)}\), sampled draw \(Z_\tau\), and \(g_\tau=(g_{c,\tau},g_{s,\tau}):=\nabla f(\boldsymbol\omega^{(t,\tau)};Z_\tau)\). The block updates satisfy
\begin{equation}
\label{eq:native-v2-convex-updates}
\begin{aligned}
\boldsymbol\omega_c^{(t,(j-1)K+k)}-\boldsymbol\omega_c^{(t)}
&=-\eta\sum\nolimits_{h=0}^{k-1}g_{c,(j-1)K+h},
&\quad
\boldsymbol\omega_s^{(t,\tau)}-\boldsymbol\omega_s^{(t)}
&=-\eta\sum\nolimits_{r=0}^{\tau-1}g_{s,r},\\
\boldsymbol\omega_c^{(t+1)}-\boldsymbol\omega_c^{(t)}
&=-\frac{\eta}{M}\sum\nolimits_{\tau=0}^{MK-1}g_{c,\tau},
&\quad
\boldsymbol\omega_s^{(t+1)}-\boldsymbol\omega_s^{(t)}
&=-\eta\sum\nolimits_{\tau=0}^{MK-1}g_{s,\tau},
\end{aligned}
\end{equation}
motivating the weighted squared distance \(\Phi_t:=\frac{\|\boldsymbol\omega_c^{(t)}-\boldsymbol\omega_{c,S}^\ast\|^2}{\eta K}+\frac{\|\boldsymbol\omega_s^{(t)}-\boldsymbol\omega_{s,S}^\ast\|^2}{\eta MK}\).

\proofmark{4}{Client and server drift}{cv-drift}
\smallskip\noindent\textbf{Step 1: Bounding block drift and loss within a round.}
For each block \(\ell\in\{c,s\}\), set \(\mathcal E_\ell:=\sum_{\tau=0}^{MK-1}\mathbb E_t\|\boldsymbol\omega_\ell^{(t,\tau)}-\boldsymbol\omega_\ell^{(t)}\|^2\).
Lemma~\ref{lem:cutlayer-gradient} and the loss self-bound give
\begin{equation}
\label{eq:native-v2-convex-capped-energy}
\begin{gathered}
\|\nabla_\ell f(\boldsymbol\omega;z)\|^2\le2\min\{B_\ell,\beta\}f(\boldsymbol\omega;z),\\*
\|\nabla R_{S_m}(\boldsymbol\omega)\|^2\le\frac1N\sum\nolimits_i\|\nabla f(\boldsymbol\omega;Z_{im})\|^2\le2\beta R_{S_m}(\boldsymbol\omega).
\end{gathered}
\end{equation}
Applying the triangular drift bound \eqref{eq:triangular-drift-sum} to each client replica (length \(K\)) and to the shared server (length \(MK\)) with \eqref{eq:native-v2-convex-capped-energy} and conditional unbiasedness \(\mathbb E[f(\boldsymbol\omega^{(t,\tau)};Z_\tau)\mid\mathcal F_{t,\tau^-}]=R_{S_{m_\tau}}(\boldsymbol\omega^{(t,\tau)})\) yields
\begin{equation}
\label{eq:native-v2-convex-client-energy-drift}
\mathcal E_c\le\eta^2K(K-1)\min\{B_c,\beta\}\mathcal L_t,\qquad
\mathcal E_s\le\eta^2MK(MK-1)\min\{B_s,\beta\}\mathcal L_t,
\end{equation}
where \(\mathcal L_t:=\sum_{\tau=0}^{MK-1}\mathbb E_t R_{S_{m_\tau}}(\boldsymbol\omega^{(t,\tau)})\).
Averaging \eqref{eq:fullmodel-loss-comparison} over \(S_{m_\tau}\) and summing over \(\tau\) (each client appears \(K\) times) gives
\[
\mathcal L_t\le 2MK R_S(\boldsymbol\omega^{(t)})+\beta(\mathcal E_c+\mathcal E_s)
\le 2MK R_S(\boldsymbol\omega^{(t)})+2(\eta MK\beta_{L_c})^2\mathcal L_t,
\]
since \(\eta^2\beta[K(K-1)\min\{B_c,\beta\}+MK(MK-1)\min\{B_s,\beta\}]\le2(\eta MK\beta_{L_c})^2\le1/8192<1/2\).
Because only finitely many round sequences occur given \(\mathcal F_t\), subtracting the finite right-hand sum gives
\begin{equation}
\label{eq:native-v2-convex-path-loss}
\mathcal L_t\le4MK R_S(\boldsymbol\omega^{(t)}),\qquad
\mathcal E_c\le4\eta^2MK\,K(K-1)\min\{B_c,\beta\}R_S(\boldsymbol\omega^{(t)}).
\end{equation}
Moreover, \(\mathbb E_t\|\boldsymbol\omega^{(t+1)}-\boldsymbol\omega^{(t)}\|^2\le\eta^2MK\sum_\tau\mathbb E_t\|g_\tau\|^2\le8\eta^2(MK)^2\beta R_S(\boldsymbol\omega^{(t)})\), which yields \(\mathbb E_t R_S(\boldsymbol\omega^{(t+1)})\le[2+8\eta^2(MK)^2\beta^2]R_S(\boldsymbol\omega^{(t)})\), propagating the assumed integrability of risks and distances to \(\boldsymbol\omega_S^\ast\).

\proofmark{4}{Sampling noise and client order}{cv-noise}
\smallskip\noindent\textbf{Step 2: Sampling noise orthogonality and client-order prefix sum.}
Set \(\zeta_\tau=g_\tau-\nabla R_{S_{m_\tau}}(\boldsymbol\omega^{(t,\tau)})\), \(\delta_\tau=\nabla R_{S_{m_\tau}}(\boldsymbol\omega^{(t,\tau)})-\nabla R_{S_{m_\tau}}(\boldsymbol\omega^{(t)})\), and \(u_m=\nabla R_{S_m}(\boldsymbol\omega^{(t)})-\nabla R_S(\boldsymbol\omega^{(t)})\).
Conditioning on the pre-draw history \(\mathcal F_{t,\tau^-}\) (including \(\pi_t\)), martingale orthogonality as in \eqref{eq:fullmodel-conditional-means} gives for \(\ell\in\{c,s\}\) and \(0\le a\le b\le MK\):
\[
\mathbb E_t\Bigl\|\sum\nolimits_{r=a}^{b-1}\zeta_{\ell,r}\Bigr\|^2=\sum\nolimits_{r=a}^{b-1}\mathbb E_t\|\zeta_{\ell,r}\|^2,\qquad
\mathbb E[\|\zeta_{\ell,\tau}\|^2\mid\mathcal F_{t,\tau^-}]\le2\min\{B_\ell,\beta\}R_{S_{m_\tau}}(\boldsymbol\omega^{(t,\tau)}).
\]
Given \(\mathcal F_t\), the \(u_m\) are fixed with \(\sum_m u_m=0\) and independent of \(\pi_t\); applying Lemma~\ref{lem:client-prefix-contiguous-final} conditionally (and noting \(u_1=0\) for \(M=1\)) gives
\begin{equation}
\label{eq:native-v2-convex-prefix}
\sum\nolimits_{\tau=0}^{MK-1}\mathbb E_t\Bigl\|\sum\nolimits_{r=0}^{\tau-1}u_{\ell,m_r}\Bigr\|^2
=\mathbf1_{\{M\ge2\}}\frac{K(MK^2+1)}6\sum\nolimits_{m=1}^M\|u_{\ell,m}\|^2.
\end{equation}

\proofmark{4}{Distance to the empirical minimizer}{cv-distance}
\smallskip\noindent\textbf{Step 3: One-round recursion for the weighted distance \(\Phi_t\).}
Applying \eqref{eq:fullmodel-path-comparison} at \(w=\boldsymbol\omega^{(t)}\), \(x=\boldsymbol\omega^{(t,\tau)}\), \(m=m_\tau\) gives \(\langle\boldsymbol\omega^{(t)}-\boldsymbol\omega_S^\ast,\nabla R_{S_{m_\tau}}(\boldsymbol\omega^{(t,\tau)})\rangle\ge R_{S_{m_\tau}}(\boldsymbol\omega^{(t)})-R_{S_{m_\tau}}(\boldsymbol\omega_S^\ast)-\frac\beta2\|\boldsymbol\omega^{(t,\tau)}-\boldsymbol\omega^{(t)}\|^2\).
Using \(\sum_\tau R_{S_{m_\tau}}(\boldsymbol v)=MK R_S(\boldsymbol v)\), expanding \(\mathbb E_t\Phi_{t+1}-\Phi_t\) via \eqref{eq:native-v2-convex-updates}, and conditioning each linear term on \(\mathcal F_{t,\tau^-}\) yields
\begin{equation}
\label{eq:native-v2-convex-distance}
\begin{aligned}
\mathbb E_t\Phi_{t+1}-\Phi_t
&\le-2\bigl[R_S(\boldsymbol\omega^{(t)})-R_S^\ast\bigr]+\frac{\beta}{MK}(\mathcal E_c+\mathcal E_s)\\
&\quad+\frac{\eta}{M^2K}\mathbb E_t\Bigl\|\sum_{\tau}g_{c,\tau}\Bigr\|^2
+\frac{\eta}{MK}\mathbb E_t\Bigl\|\sum_{\tau}g_{s,\tau}\Bigr\|^2.
\end{aligned}
\end{equation}
Because \(\sum_{\tau}u_{m_\tau}=K\sum_m u_m=0\), we have \(\sum_\tau g_\tau=\sum_\tau\zeta_\tau+MK\nabla R_S(\boldsymbol\omega^{(t)})+\sum_\tau\delta_\tau\).
Averaging Lemma~\ref{lem:cut-resolved-block-perturbation} over each local dataset gives
\(\sum_\tau\mathbb E_t\|\delta_{c,\tau}\|^2\le2[\beta_c(L_c)^2\mathcal E_c+\lambda_{L_c}^2\mathcal E_s]\) and \(\sum_\tau\mathbb E_t\|\delta_{s,\tau}\|^2\le2[\lambda_{L_c}^2\mathcal E_c+B_s^2\mathcal E_s]\).
By the three-term norm bound, noise orthogonality and Cauchy--Schwarz, for \(\ell\in\{c,s\}\),
\[
\mathbb E_t\Bigl\|\sum_{\tau}g_{\ell,\tau}\Bigr\|^2
\le 3\sum_{\tau}\mathbb E_t\|\zeta_{\ell,\tau}\|^2+3(MK)^2\|\nabla_\ell R_S(\boldsymbol\omega^{(t)})\|^2+3MK\sum_{\tau}\mathbb E_t\|\delta_{\ell,\tau}\|^2.
\]
By the anchor empirical-gap self-bound and \(\beta,\beta_c(L_c),\lambda_{L_c},B_s\le\beta_{L_c}\),
\begin{gather*}
3\eta MK\bigl(\|\nabla_c R_S(\boldsymbol\omega^{(t)})\|^2/M+\|\nabla_s R_S(\boldsymbol\omega^{(t)})\|^2\bigr)
\le 6\eta MK\beta\bigl[R_S(\boldsymbol\omega^{(t)})-R_S^\ast\bigr],\\
\frac{\beta}{MK}+6\eta\left(\frac{\beta_c(L_c)^2}{M}+\lambda_{L_c}^2\right),\;
\frac{\beta}{MK}+6\eta\left(\frac{\lambda_{L_c}^2}{M}+B_s^2\right)
\le\frac{\beta_{L_c}}{MK}(1+12\eta MK\beta_{L_c})\le\frac{2\beta_{L_c}}{MK}.
\end{gather*}
Substituting into \eqref{eq:native-v2-convex-distance} yields
\begin{equation}
\label{eq:native-v2-convex-common}
\begin{aligned}
\mathbb E_t\Phi_{t+1}-\Phi_t
&\le-(2-6\eta MK\beta)\bigl[R_S(\boldsymbol\omega^{(t)})-R_S^\ast\bigr]
+\frac{2\beta_{L_c}}{MK}(\mathcal E_c+\mathcal E_s)\\*
&\quad+\frac{3\eta}{MK}\sum_{\tau=0}^{MK-1}\mathbb E_t\left[\frac{\|\zeta_{c,\tau}\|^2}{M}+\|\zeta_{s,\tau}\|^2\right].
\end{aligned}
\end{equation}

\proofmark{4}{Bounding drift by anchor risk}{cv-risk}
\smallskip\noindent\textbf{Step 4: Absorbing server drift into the anchor risk and telescoping.}
By \eqref{eq:native-v2-convex-path-loss}, the direct noise term is at most \(24\eta(\min\{B_c,\beta\}/M+\min\{B_s,\beta\})R_S(\boldsymbol\omega^{(t)})\).
For the server partial sums, martingale orthogonality with \eqref{eq:native-v2-convex-path-loss}, anchor variance, and Cauchy--Schwarz (using \(\sum_{\tau=r+1}^{MK-1}\tau\le MK(MK-1)/2\)) give
\begin{align*}
\sum\nolimits_{\tau}\mathbb E_t\bigl\|\sum\nolimits_{r<\tau}\zeta_{s,r}\bigr\|^2
&=\sum\nolimits_{r}(MK-1-r)\mathbb E_t\|\zeta_{s,r}\|^2\\*
&\le 8MK(MK-1)\min\{B_s,\beta\}R_S(\boldsymbol\omega^{(t)}),\\
\frac1M\sum\nolimits_{m=1}^M\|u_{s,m}\|^2&\le 2\min\{B_s,\beta\}R_S(\boldsymbol\omega^{(t)}),\\
\sum\nolimits_{\tau}\mathbb E_t\bigl\|\sum\nolimits_{r<\tau}\delta_{s,r}\bigr\|^2
&\le\tfrac12 MK(MK-1)\sum\nolimits_{r}\mathbb E_t\|\delta_{s,r}\|^2
\le MK(MK-1)(\lambda_{L_c}^2\mathcal E_c+B_s^2\mathcal E_s).
\end{align*}
Decomposing \(\boldsymbol\omega_s^{(t,\tau)}-\boldsymbol\omega_s^{(t)}=-\eta\sum_{r<\tau}(\zeta_{s,r}+\delta_{s,r}+\nabla_s R_S(\boldsymbol\omega^{(t)})+u_{s,m_r})\), applying the four-term squared-norm bound, \eqref{eq:native-v2-convex-prefix}, and \(\|\nabla_s R_S(\boldsymbol\omega^{(t)})\|^2\le2\beta[R_S(\boldsymbol\omega^{(t)})-R_S^\ast]\) gives
\begin{align}
\mathcal E_s
&\le\eta^2\left[32MK(MK-1)+8\mathbf1_{\{M\ge2\}}\frac{M^2K^3+MK}{6}\right]\min\{B_s,\beta\}R_S(\boldsymbol\omega^{(t)})\notag\\*
&\quad+8\eta^2\beta\frac{MK(MK-1)(2MK-1)}{6}\bigl[R_S(\boldsymbol\omega^{(t)})-R_S^\ast\bigr]\notag\\*
&\quad+4\eta^2MK(MK-1)\bigl[\lambda_{L_c}^2\mathcal E_c+B_s^2\mathcal E_s\bigr].
\label{eq:native-v2-convex-loss-server-drift}
\end{align}

Since \(4\eta^2MK(MK-1)B_s^2\le4(\eta MK\beta_{L_c})^2<1/2\), moving the \(\mathcal E_s\) term in \eqref{eq:native-v2-convex-loss-server-drift} to the left doubles the remaining terms. Multiplying \(\mathcal E_c+\mathcal E_s\) by \(2\beta_{L_c}/(MK)\), applying the four bounds (using \(\eta MK\beta_{L_c}\le1/128\))
\begin{align*}
\frac{2\beta_{L_c}}{MK}\bigl[1+8\eta^2MK(MK-1)\lambda_{L_c}^2\bigr]&\le\frac{3\beta_{L_c}}{MK},&
128\eta^2\beta_{L_c}(MK-1)&\le\eta,\\*
\mathbf1_{\{M\ge2\}}\frac{MK^2+1}{6}&\le\mathbf1_{\{M\ge2\}}\frac{MK^2}{4},&
\frac{MK(MK-1)(2MK-1)}{6}&\le\frac{(MK)^3}{3},
\end{align*}
and substituting \eqref{eq:native-v2-convex-path-loss} for \(\mathcal E_c\) yields
\begin{align*}
\frac{2\beta_{L_c}}{MK}(\mathcal E_c+\mathcal E_s)
&\le 12\eta^2\beta_{L_c}K(K-1)\min\{B_c,\beta\}R_S(\boldsymbol\omega^{(t)})
 +\frac{32}{3}(\eta MK\beta_{L_c})^2\bigl[R_S(\boldsymbol\omega^{(t)})-R_S^\ast\bigr]\\*
&\quad +\bigl(\eta+8\eta^2\beta_{L_c}\mathbf1_{\{M\ge2\}}MK^2\bigr)\min\{B_s,\beta\}R_S(\boldsymbol\omega^{(t)}).
\end{align*}
Adding the direct-noise bound (\(24+1\le32\) and \(12,8\le16\)) bounds the total \(R_S(\boldsymbol\omega^{(t)})\) multiplier in \eqref{eq:native-v2-convex-common} by
\begin{align*}
A_0&:=32\eta\left(\frac{\min\{B_c,\beta\}}M+\min\{B_s,\beta\}\right)\\*
&\quad+16\eta^2\beta_{L_c}\bigl[K(K-1)\min\{B_c,\beta\}+\mathbf1_{\{M\ge2\}}MK^2\min\{B_s,\beta\}\bigr].
\end{align*}
Writing \(R_S(\boldsymbol\omega^{(t)})=R_S^\ast+[R_S(\boldsymbol\omega^{(t)})-R_S^\ast]\) and noting \(A_0\le64\eta MK\beta_{L_c}+32(\eta MK\beta_{L_c})^2\), the positive terms multiplying \([R_S(\boldsymbol\omega^{(t)})-R_S^\ast]\) total
\[
6\eta MK\beta+\frac{32}{3}(\eta MK\beta_{L_c})^2+A_0
\le 70\eta MK\beta_{L_c}+\frac{128}{3}(\eta MK\beta_{L_c})^2\le\frac{211}{384}<1.
\]
Hence \eqref{eq:native-v2-convex-common} simplifies directly to
\begin{equation}
\label{eq:native-v2-convex-loss-round}
\mathbb E_t\Phi_{t+1}-\Phi_t\le-\bigl[R_S(\boldsymbol\omega^{(t)})-R_S^\ast\bigr]+A_0 R_S^\ast.
\end{equation}

\proofmark{4}{Summation over rounds}{cv-final}
Taking total expectations, summing \eqref{eq:native-v2-convex-loss-round} over \(t=0,\ldots,T-1\) (where \(\Phi_t\) telescopes and \(\Phi_T\ge0\) is dropped), and dividing by \(T\) proves \eqref{eq:native-v2-convex-loss}. Jensen's inequality gives the averaged-output bound as after \eqref{eq:fullmodel-convex-final-round}.
\end{proof}

\subsubsection[Nonconvex SFL-V2 (Theorem~\ref*{thm:native-v2-nonconvex-stationarity})]{Nonconvex SFL-V2}
\label{sec:nonconvex-v2-optimization-proof}

\phantomsection\label{proof:native-v2-nonconvex}
\begin{proof}[Proof of Theorem~\ref{thm:native-v2-nonconvex-stationarity}]
Use the round-\(t\) history \(\mathcal F_t\), \(\mathbb E_t=\mathbb E[\cdot\mid\mathcal F_t]\), chronological index \(\tau=(j-1)K+k\), client \(m_\tau=\pi_t(j)\), draw \(Z_\tau\), and pre-draw history \(\mathcal H_\tau\) (including \(\pi_t\)) as in Section~\ref{sec:convex-v2-optimization-proof}; abbreviate \(\beta_c=\beta_c(L_c)\), \(L_s=L_s(L_c)\), and \(\lambda=\lambda_{L_c}\).
Conditioned on \(\mathcal F_t\), finitely many round sequences occur in \(\Omega_{L_c}\), so conditional moments are finite before absorption; unconditional integrability is established before taking total expectations.

\proofmark{4}{Decomposing the sample gradient}{nc-noise}
\smallskip\noindent\textbf{Step 1: Sample-gradient decomposition around the round anchor.}
Decompose each sample gradient around the round anchor as
\begin{equation}
\label{eq:native-v2-nonconvex-anchor-decomposition}
\begin{aligned}
g&=\nabla R_S(\boldsymbol\omega^{(t)}),\quad u_m=\nabla R_{S_m}(\boldsymbol\omega^{(t)})-g,\quad
\xi_\tau=\nabla f(\boldsymbol\omega^{(t)};Z_\tau)-\nabla R_{S_{m_\tau}}(\boldsymbol\omega^{(t)}),\\
e_\tau&=\nabla f(\boldsymbol\omega^{(t,\tau)};Z_\tau)-\nabla f(\boldsymbol\omega^{(t)};Z_\tau),\qquad
g_\tau=\nabla f(\boldsymbol\omega^{(t,\tau)};Z_\tau)=g+u_{m_\tau}+\xi_\tau+e_\tau.
\end{aligned}
\end{equation}
For each block \(b\in\{c,s\}\), define the local sampling variance and client heterogeneity by
\[\begin{gathered}
\nu_{b,m}=\frac1N\sum_{i=1}^N\|\nabla_bf(\boldsymbol\omega^{(t)};Z_{im})-\nabla_bR_{S_m}(\boldsymbol\omega^{(t)})\|^2,\\
\nu_b=\frac1M\sum_{m=1}^M\nu_{b,m},\qquad
v_b^2=\frac1M\sum_{m=1}^M\|u_{b,m}\|^2.
\end{gathered}\]
By orthogonal variance decomposition and \eqref{eq:native-v2-convex-capped-energy},
\begin{equation}
\label{eq:native-v2-nonconvex-anchor-energy}
\nu_b+v_b^2+\|g_b\|^2
=\frac1{MN}\sum\nolimits_{m=1}^M\sum\nolimits_{i=1}^N\|\nabla_bf(\boldsymbol\omega^{(t)};Z_{im})\|^2
\le2\min\{B_b,\beta\}R_S(\boldsymbol\omega^{(t)}).
\end{equation}
By conditional uniform local sampling and full participation, martingale orthogonality as in \eqref{eq:fullmodel-conditional-means} yields
\begin{equation}
\label{eq:native-v2-nonconvex-anchor-martingale}
\begin{gathered}
\mathbb E[\xi_\tau\mid\mathcal H_\tau]=0,\qquad
\mathbb E[\|\xi_{b,\tau}\|^2\mid\mathcal H_\tau]=\nu_{b,m_\tau},\qquad
\mathbb E_t\langle\xi_{b,r},\xi_{b,\tau}\rangle=0\;(r<\tau),\\
\sum\nolimits_\tau u_{m_\tau}=0,\qquad
\sum\nolimits_\tau\mathbb E_t\|\xi_{b,\tau}\|^2=MK\nu_b.
\end{gathered}
\end{equation}

\proofmark{4}{Drift at the two blocks}{nc-drift}
\smallskip\noindent\textbf{Step 2: Block drift recursion and absorption into \(Q\).}
The displacement identities \eqref{eq:native-v2-convex-updates} apply
with \(g_{b,\tau}=\nabla_bf(\boldsymbol\omega^{(t,\tau)};Z_\tau)\).
The descent bound weights squared client gradient errors by \(1/M\) and
squared server gradient errors by one. Combining these weights with the
block gradient Lipschitz bounds gives the drift quantity \(Q\):
\begin{equation}
\label{eq:native-v2-nonconvex-drift-definitions}
\mathcal E_b=\sum_\tau\mathbb E_t
\|\boldsymbol\omega_b^{(t,\tau)}-\boldsymbol\omega_b^{(t)}\|^2,
\qquad
Q=\left(\frac{\beta_c^2}{M}+\lambda^2\right)\mathcal E_c
+\left(\frac{\lambda^2}{M}+L_s^2\right)\mathcal E_s.
\end{equation}
Lemma~\ref{lem:cut-resolved-block-perturbation}, applied samplewise,
and \((a+b)^2\le2a^2+2b^2\) give
\begin{equation}
\label{eq:native-v2-nonconvex-sample-perturbation-energy}
\sum_\tau\mathbb E_t\|e_{c,\tau}\|^2
\le2\beta_c^2\mathcal E_c+2\lambda^2\mathcal E_s,
\qquad
\sum_\tau\mathbb E_t\|e_{s,\tau}\|^2
\le2\lambda^2\mathcal E_c+2L_s^2\mathcal E_s.
\end{equation}
To absorb the perturbation feedback into \(Q\) below, note that the definition of \(\beta_{L_c}\) on the two coordinate vectors gives \(\beta_c^2+\lambda^2\le\beta_{L_c}^2\) and \(L_s^2+\lambda^2\le\beta_{L_c}^2\). Since \(M\ge1\), these imply
\begin{equation}
\label{eq:native-v2-nonconvex-certificate-products}
\begin{aligned}
\frac{\beta_c^2}{M}+\lambda^2&\le\beta_{L_c}^2,
&\frac{\lambda^2}{M}+L_s^2&\le\beta_{L_c}^2,\\
\left(\frac{\lambda^2}{M}+L_s^2\right)\lambda^2
&\le\beta_{L_c}^2\left(\frac{\beta_c^2}{M}+\lambda^2\right),
&\left(\frac{\beta_c^2}{M}+\lambda^2\right)\lambda^2
&\le M\beta_{L_c}^2\left(\frac{\lambda^2}{M}+L_s^2\right).
\end{aligned}
\end{equation}

Both \(u_m\) and \(\nu_{b,m}\) are fixed before \(\pi_t\). By martingale orthogonality, uniformity at each position, and Lemma~\ref{lem:client-prefix-contiguous-final} (using \(\sum_{r<\tau}u_{s,m_r}=K\sum_{\ell<j}u_{s,\pi_t(\ell)}+ku_{s,\pi_t(j)}\), and \(u_1=0\) when \(M=1\)),
\begin{equation}
\label{eq:native-v2-nonconvex-anchor-noise-prefix}
\begin{aligned}
\sum\nolimits_{j,k}\mathbb E_t\Bigl\|\sum\nolimits_{h<k}\xi_{c,(j-1)K+h}\Bigr\|^2&=\frac{MK(K-1)}2\nu_c,\\
\sum\nolimits_\tau\mathbb E_t\Bigl\|\sum\nolimits_{r<\tau}\xi_{s,r}\Bigr\|^2&=\frac{MK(MK-1)}2\nu_s,\\
\sum\nolimits_{j,k}\mathbb E_t\|ku_{c,\pi_t(j)}\|^2&=\frac{MK(K-1)(2K-1)}6v_c^2,\\
\sum\nolimits_\tau\mathbb E_t\Bigl\|\sum\nolimits_{r<\tau}u_{s,m_r}\Bigr\|^2&=\frac{M^2K^3+MK}{6}v_s^2.
\end{aligned}
\end{equation}
By \eqref{eq:triangular-drift-sum} (with \(\ell(\ell-1)/2\le\ell^2/2\)), \(\sum_{i=0}^{\ell-1}\|\sum_{r<i}a_r\|^2\le\frac{\ell^2}{2}\sum_{r=0}^{\ell-1}\|a_r\|^2\).
Inserting \eqref{eq:native-v2-nonconvex-anchor-decomposition} into \eqref{eq:native-v2-convex-updates} and applying the four-term squared-norm bound yields
\begin{equation}
\label{eq:native-v2-nonconvex-anchor-prefix-recursions}
\begin{aligned}
\mathcal E_c&\le 4\eta^2\Biggl[\frac{MK(K-1)(2K-1)}6(\|g_c\|^2+v_c^2)\\*
&\qquad\qquad +\frac{MK(K-1)}2\nu_c\Biggr]+2\eta^2K^2\sum_\tau\mathbb E_t\|e_{c,\tau}\|^2,\\[4pt]
\mathcal E_s&\le 4\eta^2\Biggl[\frac{MK(MK-1)(2MK-1)}6\|g_s\|^2+\frac{M^2K^3+MK}{6}v_s^2\\*
&\qquad\qquad +\frac{MK(MK-1)}2\nu_s\Biggr]+2\eta^2(MK)^2\sum_\tau\mathbb E_t\|e_{s,\tau}\|^2.
\end{aligned}
\end{equation}

Multiplying \eqref{eq:native-v2-nonconvex-anchor-prefix-recursions} by the two weights in \(Q\) and applying \eqref{eq:native-v2-nonconvex-sample-perturbation-energy} together with \eqref{eq:native-v2-nonconvex-certificate-products}, \(\beta_c^2,L_s^2\le\beta_{L_c}^2\), \(K^2,MK^2\le(MK)^2\), and \(\eta MK\beta_{L_c}\le1/12\) bounds the error-feedback sum in \(Q\) by
\begin{equation}
\label{eq:native-v2-nonconvex-anchor-feedback}
\begin{aligned}
&2\eta^2\left[K^2\left(\frac{\beta_c^2}{M}+\lambda^2\right)\sum_\tau\mathbb E_t\|e_{c,\tau}\|^2
 +(MK)^2\left(\frac{\lambda^2}{M}+L_s^2\right)\sum_\tau\mathbb E_t\|e_{s,\tau}\|^2\right]\\
&\quad\le 4\eta^2\beta_{L_c}^2\left[\bigl(K^2+(MK)^2\bigr)\left(\frac{\beta_c^2}{M}+\lambda^2\right)\mathcal E_c
 +\bigl(MK^2+(MK)^2\bigr)\left(\frac{\lambda^2}{M}+L_s^2\right)\mathcal E_s\right]\\
&\quad\le 8(\eta MK\beta_{L_c})^2Q\le\frac{Q}{18}\le\frac Q2.
\end{aligned}
\end{equation}
Absorbing \(Q/2\) doubles the remaining terms. After dividing by \(K\), the anchor-gradient contribution satisfies
\begin{align*}
&\frac43\eta^2\left[(K-1)(2K-1)(\beta_c^2+M\lambda^2)\|g_c\|^2+M(MK-1)(2MK-1)\left(\frac{\lambda^2}{M}+L_s^2\right)\|g_s\|^2\right]\\*
&\quad\le\frac83(\eta MK\beta_{L_c})^2(\|g_c\|^2+M\|g_s\|^2)\le\frac1{54}(\|g_c\|^2+M\|g_s\|^2).
\end{align*}
Consequently,
\begin{equation}
\label{eq:native-v2-nonconvex-anchor-drift}
\begin{aligned}
\frac QK&\le\frac1{54}(\|g_c\|^2+M\|g_s\|^2)\\*
&\quad +4\eta^2\left[(K-1)(\beta_c^2+M\lambda^2)\nu_c+(MK-1)(\lambda^2+ML_s^2)\nu_s\right]\\*
&\quad +\frac43\eta^2\left[(K-1)(2K-1)(\beta_c^2+M\lambda^2)v_c^2+(M^2K^2+M)\left(\frac{\lambda^2}{M}+L_s^2\right)v_s^2\right].
\end{aligned}
\end{equation}

\proofmark{4}{Endpoint moments and descent}{nc-descent}
\smallskip\noindent\textbf{Step 3: Endpoint moments and one-round descent.}
Since \(\sum_\tau u_{m_\tau}=0\), we have \(\sum_\tau g_{b,\tau}=MKg_b+\sum_\tau e_{b,\tau}+\sum_\tau\xi_{b,\tau}\). By the three-term squared-norm bound, Cauchy--Schwarz, and \eqref{eq:native-v2-nonconvex-anchor-martingale},
\begin{equation}
\label{eq:native-v2-nonconvex-anchor-second-moment}
\mathbb E_t\Bigl\|\sum\nolimits_\tau g_{b,\tau}\Bigr\|^2
\le 3(MK)^2\|g_b\|^2+3MK\sum\nolimits_\tau\mathbb E_t\|e_{b,\tau}\|^2+3MK\nu_b.
\end{equation}
The conditional mean of the round increment is
\[
\mathbb E_t[\boldsymbol\omega^{(t+1)}-\boldsymbol\omega^{(t)}]
=-\eta K(g_c,Mg_s)-\eta\Bigl(\frac1M\mathbb E_t\sum_\tau e_{c,\tau},\mathbb E_t\sum_\tau e_{s,\tau}\Bigr).
\]
By Young's inequality, Cauchy--Schwarz, and \eqref{eq:native-v2-nonconvex-sample-perturbation-energy},
\begin{align*}
&-\frac1M\Bigl\langle g_c,\mathbb E_t\sum_\tau e_{c,\tau}\Bigr\rangle-\Bigl\langle g_s,\mathbb E_t\sum_\tau e_{s,\tau}\Bigr\rangle\\*
&\quad\le\frac K4(\|g_c\|^2+M\|g_s\|^2)+\frac1M\sum_\tau\mathbb E_t\|e_{c,\tau}\|^2+\sum_\tau\mathbb E_t\|e_{s,\tau}\|^2\\*
&\quad\le\frac K4(\|g_c\|^2+M\|g_s\|^2)+2Q,\\[4pt]
&\mathbb E_t\|\boldsymbol\omega^{(t+1)}-\boldsymbol\omega^{(t)}\|^2
\le 3\eta^2MK^2(\|g_c\|^2+M\|g_s\|^2)+6\eta^2MKQ+3\eta^2K\left(\frac{\nu_c}M+M\nu_s\right).
\end{align*}
Applying smoothness along \([\boldsymbol\omega^{(t)},\boldsymbol\omega^{(t+1)}]\subseteq\Omega_{L_c}\) with \(\eta MK\beta_{L_c}\le1/12\) gives
\begin{equation}
\label{eq:native-v2-nonconvex-common-descent}
\begin{aligned}
\mathbb E_tR_S(\boldsymbol\omega^{(t+1)})
&\le R_S(\boldsymbol\omega^{(t)})-\eta K\left(\frac34-\frac32\eta MK\beta_{L_c}\right)(\|g_c\|^2+M\|g_s\|^2)\\*
&\quad +\eta(2+3\eta MK\beta_{L_c})Q+\frac32\eta^2K\beta_{L_c}\left(\frac{\nu_c}M+M\nu_s\right)\\
&\le R_S(\boldsymbol\omega^{(t)})-\frac58\eta K(\|g_c\|^2+M\|g_s\|^2)\\*
&\quad +\frac94\eta Q+\frac32\eta^2K\beta_{L_c}\left(\frac{\nu_c}M+M\nu_s\right).
\end{aligned}
\end{equation}
Inserting \eqref{eq:native-v2-nonconvex-anchor-drift} leaves gradient coefficient \(5/8-(9/4)(1/54)=7/12\ge1/2\). Dividing by \(\eta K/2\) gives
\begin{equation}
\label{eq:native-v2-nonconvex-master-bound}
\begin{aligned}
\|g_c\|^2+M\|g_s\|^2
&\le\frac{2[R_S(\boldsymbol\omega^{(t)})-\mathbb E_tR_S(\boldsymbol\omega^{(t+1)})]}{\eta K}
 +3\eta\beta_{L_c}\left(\frac{\nu_c}M+M\nu_s\right)\\
&\quad +18\eta^2\left[(K-1)(\beta_c^2+M\lambda^2)\nu_c+(MK-1)(\lambda^2+ML_s^2)\nu_s\right]\\
&\quad +6\eta^2\Biggl[(K-1)(2K-1)(\beta_c^2+M\lambda^2)v_c^2\\*
&\qquad\qquad +(M^2K^2+M)\left(\frac{\lambda^2}{M}+L_s^2\right)v_s^2\Biggr].
\end{aligned}
\end{equation}

\smallskip\noindent\textbf{Step 4: Bounding the noise terms and summing over rounds.}
Using \eqref{eq:native-v2-nonconvex-anchor-energy}, \(18\le18K\), \(6(2K-1)\le18K\), \(\lambda^2+ML_s^2\le M\beta_{L_c}^2\), \(\eta MK\beta_{L_c}\le1/12\), and \(u_1=0\) when \(M=1\), the variance and bias terms in \eqref{eq:native-v2-nonconvex-master-bound} satisfy
\begin{equation}
\label{eq:native-v2-nonconvex-anchor-noise-loss}
\begin{aligned}
&18\eta^2(K-1)(\beta_c^2+M\lambda^2)\nu_c+6\eta^2(K-1)(2K-1)(\beta_c^2+M\lambda^2)v_c^2\\*
&\quad\le 36\eta^2K(K-1)(\beta_c^2+M\lambda^2)\min\{B_c,\beta\}R_S(\boldsymbol\omega^{(t)}),\\[4pt]
&3\eta\beta_{L_c}\left(\frac{\nu_c}M+M\nu_s\right)+18\eta^2(MK-1)(\lambda^2+ML_s^2)\nu_s\\*
&\quad\le\eta\beta_{L_c}\left(\frac{3\nu_c}M+\frac92M\nu_s\right)
 \le\eta\beta_{L_c}\left(\frac{6\min\{B_c,\beta\}}M+9M\min\{B_s,\beta\}\right)R_S(\boldsymbol\omega^{(t)}),\\[4pt]
&6\eta^2(M^2K^2+M)\left(\frac{\lambda^2}{M}+L_s^2\right)v_s^2\\*
&\quad\le 12\eta^2\mathbf1_{\{M>1\}}(M^2K^2+M)\left(\frac{\lambda^2}{M}+L_s^2\right)\min\{B_s,\beta\}R_S(\boldsymbol\omega^{(t)}),
\end{aligned}
\end{equation}
where the second estimate uses \(18\eta^2(MK-1)(\lambda^2+ML_s^2)\nu_s\le 18(\eta MK\beta_{L_c})\eta M\beta_{L_c}\nu_s\le\frac32\eta M\beta_{L_c}\nu_s\).
These give the three loss-dependent terms in \eqref{eq:native-v2-nonconvex-loss}.

To verify integrability before taking total expectations, drop the nonnegative gradient term in \eqref{eq:native-v2-nonconvex-master-bound} after substituting \eqref{eq:native-v2-nonconvex-anchor-noise-loss}. This bounds \(\mathbb E_tR_S(\boldsymbol\omega^{(t+1)})\) by a deterministic finite multiple of \(R_S(\boldsymbol\omega^{(t)})\), propagating \(\mathbb E R_S(\boldsymbol\omega^{(t)})<\infty\) from initialization. Equations~\eqref{eq:native-v2-nonconvex-anchor-energy}, \eqref{eq:native-v2-nonconvex-anchor-drift}, and \eqref{eq:native-v2-nonconvex-sample-perturbation-energy} (with \(\sum_\tau\mathbb E_t\|e_\tau\|^2\le2MQ\)) then give \(\mathbb E Q<\infty\) and finite second moments for the sample gradients. Applying \eqref{eq:triangular-drift-sum} to these gradients gives finite second moments for the within-round displacements.

\proofmark{4}{Summation and output selection}{nc-final}
Taking total expectations gives the telescoping sum
\[
\sum_{t=0}^{T-1}\mathbb E[R_S(\boldsymbol\omega^{(t)})-\mathbb E_tR_S(\boldsymbol\omega^{(t+1)})]
=\mathbb E[R_S(\boldsymbol\omega^{(0)})-R_S(\boldsymbol\omega^{(T)})]
\le\mathbb E[R_S(\boldsymbol\omega^{(0)})-\inf_{\boldsymbol\omega\in\Omega}R_S(\boldsymbol\omega)].
\]
The infimum is finite and nonnegative and need not be attained. Dividing by \(T\) proves \eqref{eq:native-v2-nonconvex-loss}.
By \eqref{eq:fullmodel-uniform-output} and \(M\ge1\), \(\mathbb E\|\nabla R_S(\widehat{\boldsymbol\omega})\|^2=T^{-1}\sum_{t<T}\mathbb E\|\nabla R_S(\boldsymbol\omega^{(t)})\|^2\) is bounded by the left-hand side of \eqref{eq:native-v2-nonconvex-loss}, with \(T^{-1}\sum_{t<T}\mathbb E R_S(\boldsymbol\omega^{(t)})=\mathbb E R_S(\widehat{\boldsymbol\omega})\) and \(\min\{B_c,\beta\}\le B_c\), \(\min\{B_s,\beta\}\le B_s\), \(\beta_c\le\beta_{L_c}\), \(L_s=B_s\).
\end{proof}

\section{Stability}
\label{sec:stability}

We prove main-text Theorems~\ref{thm:main-convex-stability}, \ref{thm:main-v2-feedback-stability} and~\ref{thm:main-nonconvex-stability} using Definition~\ref{def:on-average-l2-stability} and the marginal-data and shared-randomness conventions of Section~\ref{sec:common-tools}.
Write \(R_q=\mathbb E[R_S(\boldsymbol\omega^{(q)}(S))+R(\boldsymbol\omega^{(q)}(S))]\), \(\bar R=T^{-1}\sum_{q=0}^{T-1}R_q\), and \(\mathbb E_*X=(MN)^{-1}\sum_{m=1}^M\sum_{i=1}^N\mathbb E X\).
Along the single original trajectory on \(S\), let \(\boldsymbol\omega_m^{(q,k)}(S)\) be the active pair before client \(m\)'s \(k\)-th draw of round \(q\), define the predictable weight
\[
b_{im}^{(q,k)}=\sqrt{f(\boldsymbol\omega_m^{(q,k)}(S);Z_{im})+f(\boldsymbol\omega_m^{(q,k)}(S);Z'_{im})},
\]
and let \(I_{im}^{(q,k)}\) indicate that this draw selects local index \(i\).
For each protocol we bound the distance between the two runs for fixed draws, using \(b_{im}^{(q,k)}\) and either the relative secants of Lemma~\ref{lem:convex-relative-secant} or a linear upper bound. We average over draws using Lemma~\ref{lem:stability-sampling-bridge}.

\begin{lemma}[From pathwise replacement bounds to stability]
\label{lem:stability-sampling-bridge}
Suppose Lemma~\ref{lem:path-loss-pullback} holds for the original run on \(S\), and a deterministic \(C_0\ge0\) satisfies, for every \((i,m)\) and \(0\le t\le T\),
\begin{equation}
\label{eq:stability-bridge-premise}
\|\boldsymbol\omega^{(t)}(S)-\boldsymbol\omega^{(t)}(S^{(im)})\|\le C_0\sum\nolimits_{q<t}\sum\nolimits_{k<K}I_{im}^{(q,k)}b_{im}^{(q,k)}.
\end{equation}
Then every anchor \(0\le t\le T\) and the outputs \(\bar{\boldsymbol\omega},\widehat{\boldsymbol\omega}\) (with shared uniform \(\widehat t\)) satisfy
\begin{align}
\Delta_{\boldsymbol\omega^{(t)}}^2
&\le 12C_0^2\left[\frac KN\left(1-\frac1N\right)\sum_{q<t}R_q+\frac{K^2}{N^2}\left(\sum_{q<t}\sqrt{R_q}\right)^2\right],
\label{eq:stability-bridge-anchor}\\
\Delta_{\bar{\boldsymbol\omega}}^2
&\le\frac1T\sum_{t<T}\Delta_{\boldsymbol\omega^{(t)}}^2=\Delta_{\widehat{\boldsymbol\omega}}^2
\le 12C_0^2V\bar R.
\label{eq:stability-bridge-output}
\end{align}
\end{lemma}

\begin{proof}
If \(C_0=0\), \eqref{eq:stability-bridge-premise} gives identical anchors and outputs pathwise. We take the bounds in \eqref{eq:stability-bridge-anchor} and \eqref{eq:stability-bridge-output} to be zero in this case, even if a risk is infinite. Suppose \(C_0>0\). For \(N=1\), omit the identically zero centered term even for infinite risk.

First fix \(t\in\{0,\ldots,T\}\) to prove \eqref{eq:stability-bridge-anchor}. At \(t=0\), common initialization gives \(\Delta_{\boldsymbol\omega^{(0)}}^2=0\), matching the empty sums on the right. For \(1\le t\le T\), if \(\sum_{q<t}R_q=\infty\), the positive mean coefficient \(12C_0^2K^2/N^2\) makes the right-hand side of \eqref{eq:stability-bridge-anchor} infinite, so the bound holds without taking nonintegrable expectations. Assume therefore that \(\sum_{q<t}R_q<\infty\).

Because the run on \(S\) does not depend on \((i,m)\) and is independent of \(S'\), where \(Z'_{im}\sim\mathcal D_m\), averaging over \((i,m)\) and applying Lemma~\ref{lem:path-loss-pullback} gives for every \(q<t\),
\begin{equation}
\label{eq:convex-v1-ssl-original-path}
\begin{aligned}
\mathbb E_*\sum\nolimits_{k<K}\bigl(b_{im}^{(q,k)}\bigr)^2
&=\frac1M\sum\nolimits_{m=1}^M\sum\nolimits_{k<K}\mathbb E\bigl[R_{S_m}(\boldsymbol\omega_m^{(q,k)}(S))+R_m(\boldsymbol\omega_m^{(q,k)}(S))\bigr]\\
&\le 6KR_q<\infty.
\end{aligned}
\end{equation}
For fixed \((i,m)\), let \(\mathcal F_{q,k}\) contain \((S,S')\), initialization, available permutations, and all draws prior to client \(m\)'s \(k\)-th draw in round \(q\). Then \(b_{im}^{(q,k)}\) is \(\mathcal F_{q,k}\)-measurable, sampling with replacement gives \(\mathbb E[I_{im}^{(q,k)}\mid\mathcal F_{q,k}]=1/N\) regardless of earlier selections, and \(\mathbb E[(I_{im}^{(q,k)}-1/N)^2\mid\mathcal F_{q,k}]=\frac1N(1-\frac1N)\).
Conditioning on the history just before the later of any two draws gives martingale orthogonality:
\begin{equation}
\label{eq:convex-v1-ssl-centered-moment}
\mathbb E\left[\left(\sum\nolimits_{q<t,k<K}(I_{im}^{(q,k)}-1/N)b_{im}^{(q,k)}\right)^2\right]
=\frac1N\left(1-\frac1N\right)\sum\nolimits_{q<t,k<K}\mathbb E\bigl[(b_{im}^{(q,k)})^2\bigr],
\end{equation}
where the centered indicators vanish identically if \(N=1\).

For the mean part, Minkowski's inequality over \(q<t\) under \(\mathbb E_*\) followed by Cauchy--Schwarz over \(k<K\) and \eqref{eq:convex-v1-ssl-original-path} gives
\begin{equation}
\label{eq:convex-v1-ssl-mean-moment}
\left[\mathbb E_*\!\left(\sum_{q<t,k<K}b_{im}^{(q,k)}\right)^2\right]^{1/2}
\le\sum_{q<t}\left[K\mathbb E_*\sum_{k<K}\bigl(b_{im}^{(q,k)}\bigr)^2\right]^{1/2}
\le\sqrt6K\sum_{q<t}\sqrt{R_q}.
\end{equation}
Splitting \(I_{im}^{(q,k)}=(I_{im}^{(q,k)}-1/N)+1/N\) in \eqref{eq:stability-bridge-premise}, using \((u+v)^2\le2u^2+2v^2\), and substituting \eqref{eq:convex-v1-ssl-original-path}--\eqref{eq:convex-v1-ssl-mean-moment} proves \eqref{eq:stability-bridge-anchor} for every \(0\le t\le T\).

For \(T=1\), \(\bar{\boldsymbol\omega}=\widehat{\boldsymbol\omega}=\boldsymbol\omega^{(0)}\) in both runs. Thus both output discrepancies in \eqref{eq:stability-bridge-output} vanish, even though the post-round anchors \(\boldsymbol\omega^{(1)}\) may differ.
\par\Needspace{5\baselineskip}
For \(T\ge2\), if \(\sum_{q=0}^{T-2}R_q=\infty\), then \(\bar R=\infty\) and the right-hand side of \eqref{eq:stability-bridge-output} is infinite. Otherwise \eqref{eq:stability-bridge-anchor} applies with finite sums for every \(0\le t\le T-1\), and for any nonnegative sequence \((a_q)\),
\begin{equation}
\label{eq:convex-v1-ssl-window-counts}
\begin{aligned}
\sum\nolimits_{t<T}\sum\nolimits_{q<t}a_q&=\sum\nolimits_{q=0}^{T-2}(T-1-q)a_q\le T\sum\nolimits_{q<T}a_q,\\
\sum\nolimits_{t<T}\left(\sum\nolimits_{q<t}\sqrt{a_q}\right)^2&\le\sum\nolimits_{t=1}^{T-1}t\sum\nolimits_{q<t}a_q\le T^2\sum\nolimits_{q<T}a_q.
\end{aligned}
\end{equation}
Applying \eqref{eq:convex-v1-ssl-window-counts} to \(a_q=R_q\) and dividing by \(T\) gives \(T^{-1}\sum_{t<T}\Delta_{\boldsymbol\omega^{(t)}}^2\le 12C_0^2 V\bar R\).
Jensen's inequality yields \(\Delta_{\bar{\boldsymbol\omega}}^2\le T^{-1}\sum_{t<T}\Delta_{\boldsymbol\omega^{(t)}}^2\), and independent uniform \(\widehat t\) equates that average to \(\Delta_{\widehat{\boldsymbol\omega}}^2\), proving \eqref{eq:stability-bridge-output}.
\end{proof}

\begin{lemma}[Relative secant operator and co-coercivity]
\label{lem:convex-relative-secant}
Under Assumptions~\ref{ass:smooth}--\ref{ass:cut-layer-regularity} and joint convexity of \(f(\cdot;z)\) on \(\Omega=\Omega_{c,L_c}\times\Omega_{s,L_c}\), let \({\mathcal T}_\ell=\operatorname{span}(\Omega_{\ell,L_c}-\Omega_{\ell,L_c})\) with orthogonal projection \(P_\ell\) (\(\ell\in\{c,s\}\)), \({\mathcal T}={\mathcal T}_c\oplus{\mathcal T}_s\), and \(P=P_c\oplus P_s\).
For every \(x,y\in\Omega\) and \(z\in\mathcal Z\), there exists a self-adjoint operator \(\mathbf{H}_z(x,y):{\mathcal T}\to{\mathcal T}\) such that
\begin{align}
&P\bigl[\nabla f(x;z)-\nabla f(y;z)\bigr]=\mathbf{H}_z(x,y)(x-y),\qquad &
0\preceq\mathbf{H}_z(x,y)\preceq\beta I,\notag\\*
&\|(\mathbf{H}_z)_{cc}\|\le\beta_c(L_c),\quad\|(\mathbf{H}_z)_{ss}\|\le L_s(L_c),\qquad &
\|(\mathbf{H}_z)_{cs}\|=\|(\mathbf{H}_z)_{sc}\|\le\lambda_{L_c}.
\label{eq:v2-relative-secant}
\end{align}
Consequently, relative co-coercivity holds:
\begin{equation}
\label{eq:convex-v1-ssl-relative-cocoercivity}
\|P\nabla f(x;z)-P\nabla f(y;z)\|^2\le\beta\langle P\nabla f(x;z)-P\nabla f(y;z),x-y\rangle,
\end{equation}
and whenever \(\eta\beta\le2\), the operator \(A=I-\eta\mathbf{H}_z(x,y)\) satisfies
\begin{equation}
\label{eq:v2-secant-contractions}
\|A\|\le1,\qquad \|A_{cc}\|,\|A_{ss}\|\le1,\qquad \|A_{cs}\|,\|A_{sc}\|\le\eta\lambda_{L_c}.
\end{equation}
\end{lemma}

\begin{proof}
If \(x=y\) (including a singleton \(\Omega\)), take \(\mathbf{H}_z=0\). Otherwise work in orthonormal coordinates on \(\operatorname{aff}(\Omega)\), where the restricted loss has relative gradient \(P\nabla f\), is convex, and inherits the joint and block Lipschitz bounds of Lemma~\ref{lem:cut-resolved-block-perturbation} (including zero-dimensional blocks, using only points in \(\Omega\)).

To smooth the restricted loss on the relative interior, fix \(w\in\operatorname{ri}\Omega\). For \(0<\varepsilon<1\), the segment joining \(x_\varepsilon=(1-\varepsilon)x+\varepsilon w\) and \(y_\varepsilon=(1-\varepsilon)y+\varepsilon w\) lies compactly in \(\operatorname{ri}\Omega\), so its relative \(\delta\)-neighborhood stays in \(\operatorname{ri}\Omega\) for all sufficiently small \(\delta>0\). Convolving the restricted loss with a smooth nonnegative unit-mass kernel supported in the open \(\delta\)-ball in \(\mathcal T\) yields a \(C^\infty\) convex function \(f_\delta\) that inherits the joint, diagonal, and cross Lipschitz bounds of Lemma~\ref{lem:cut-resolved-block-perturbation}. Hence \(0\preceq\nabla_{\mathcal T}^2 f_\delta\preceq\beta I\) with block-Hessian norms bounded by \(\beta_c,L_s,\lambda_{L_c}\), and the integrated Hessian
\[
\mathbf{H}_{\varepsilon,\delta}:=\int_0^1\nabla_{\mathcal T}^2 f_\delta\bigl(y_\varepsilon+r(x_\varepsilon-y_\varepsilon);z\bigr)\,dr
\]
satisfies \(\mathbf{H}_{\varepsilon,\delta}(x_\varepsilon-y_\varepsilon)=\nabla_{\mathcal T}f_\delta(x_\varepsilon;z)-\nabla_{\mathcal T}f_\delta(y_\varepsilon;z)\) together with every bound in \eqref{eq:v2-relative-secant}.

Passing to the limit completes the representation. Because the operators satisfying the bounds in \eqref{eq:v2-relative-secant} form a compact set in finite dimension, pass to convergent subsequences first as \(\delta\downarrow0\) and then as \(\varepsilon\downarrow0\). Uniform \(\beta\)-Lipschitz continuity of \(\nabla f(\cdot;z)\) on \(\Omega\) gives continuity up to the boundary \(\partial\Omega\), so \(\nabla_{\mathcal T}f_\delta(x_\varepsilon;z)\to P\nabla f(x_\varepsilon;z)\to P\nabla f(x;z)\) (and similarly at \(y\)), proving \eqref{eq:v2-relative-secant}. Finally, \(0\preceq\mathbf{H}_z\preceq\beta I\) implies \(\|\mathbf{H}_z u\|^2\le\beta\langle\mathbf{H}_z u,u\rangle\) (which is \eqref{eq:convex-v1-ssl-relative-cocoercivity}) and, for \(\eta\beta\le2\), \(-I\preceq I-\eta\mathbf{H}_z\preceq I\) together with its principal-block restrictions, proving \eqref{eq:v2-secant-contractions}.
\end{proof}

\subsection[Convex stability of SSL and SFL-V1 (Theorem~\ref*{thm:main-convex-stability})]{Convex stability of SSL and SFL-V1}
\label{sec:convex-stability}
\label{sec:convex-stability-proofs}

Under Theorem~\ref{thm:main-convex-stability}, take \(0<c\le1/2\) in its stepsize restrictions and set
\begin{equation}
\label{eq:convex-v1-ssl-coefficient}
\Gamma=\eta^2\min\{\beta,B_c+B_s\}
\begin{cases}1,&\mathrm{SSL},\\ M^{-2},&\mathrm{SFL\text{-}V1}.\end{cases}
\end{equation}

\begin{proof}[Proof of Theorem~\ref{thm:main-convex-stability}]
\setlength{\abovedisplayskip}{5pt plus 2pt minus 1pt}
\setlength{\belowdisplayskip}{5pt plus 2pt minus 1pt}
If \(\Gamma=0\), either \(\eta=0\) or every sample gradient vanishes by self-bounding, so coupled trajectories coincide. Assume \(\eta,\beta>0\).
By Assumption~\ref{ass:smooth} and Lemma~\ref{lem:cutlayer-gradient}, for every \(x\in\Omega\) and \(z,z'\),
\begin{equation}
\label{eq:convex-v1-ssl-energy}
\begin{aligned}
\|\nabla f(x;z)-\nabla f(x;z')\|^2
&\le2\|\nabla f(x;z)\|^2+2\|\nabla f(x;z')\|^2\\
&\le4\min\{\beta,B_c+B_s\}[f(x;z)+f(x;z')].
\end{aligned}
\end{equation}
Since actual iterates stay in \(\Omega\), \(x-x^+=\eta\nabla f(x;z)\in{\mathcal T}\). Using \eqref{eq:v2-secant-contractions} (with \(\|I-\eta\mathbf{H}_{z'}(x,y)\|\le1\) from \(\eta\beta\le2\)), any pair of actual updates \(x^+=x-\eta\nabla f(x;z)\) and \(y^+=y-\eta\nabla f(y;z')\) satisfies
\begin{equation}
\label{eq:convex-v1-ssl-actual-injection}
\begin{aligned}
\|x^+-y^+\|
&=\|x-y-\eta P[\nabla f(x;z')-\nabla f(y;z')]-\eta P[\nabla f(x;z)-\nabla f(x;z')]\|\\
&\le\|x-y\|+\eta\|\nabla f(x;z)-\nabla f(x;z')\|,
\end{aligned}
\end{equation}
where the second term vanishes when \(z=z'\).

\proofmark{3}{Replacing one example}{st-replace}
Fix \((i,m)\). Applying \eqref{eq:convex-v1-ssl-actual-injection} with \(x\) on the original run \(S\) and \eqref{eq:convex-v1-ssl-energy}:
in SSL, only client \(m\)'s \(K\) steps can introduce a new perturbation; in SFL-V1, unaffected replicas do not expand while client \(m\)'s replica adds at most \(2\eta\sqrt{\min\{\beta,B_c+B_s\}}\sum_{k<K}I_{im}^{(q,k)}b_{im}^{(q,k)}\), which endpoint averaging divides by \(M\).
Iterating from identical initialization gives, for both protocols,
\begin{equation}
\label{eq:convex-v1-ssl-accumulation}
\|\boldsymbol\omega^{(t)}(S)-\boldsymbol\omega^{(t)}(S^{(im)})\|
\le2\sqrt\Gamma\sum_{q=0}^{t-1}\sum_{k=0}^{K-1}I_{im}^{(q,k)}b_{im}^{(q,k)}.
\end{equation}
Lemma~\ref{lem:path-loss-pullback} applies since \(c\le1/2\). With \(C_0=2\sqrt\Gamma\) and \(12C_0^2=48\Gamma\), Lemma~\ref{lem:stability-sampling-bridge} gives the anchor bound \eqref{eq:stability-bridge-anchor} and the output bound
\begin{equation}
\label{eq:convex-stability-v1-ssl-final}
\Delta_{\bar{\boldsymbol\omega}}^2
\le\frac1T\sum_{t=0}^{T-1}\Delta_{\boldsymbol\omega^{(t)}}^2
=\Delta_{\widehat{\boldsymbol\omega}}^2
\le48\Gamma V\bar R.\qedhere
\end{equation}
\end{proof}

\subsection[Server feedback in SFL-V2 (Theorem~\ref*{thm:main-v2-feedback-stability})]{Server feedback in SFL-V2}
\label{sec:v2-native-setting}
\label{sec:v2-native-operators}

Under Assumptions~\ref{ass:smooth}--\ref{ass:cut-layer-regularity}, suppose each sample loss is jointly convex and both blocks use a common stepsize with \(\eta\beta\le2\). We specify the remaining stepsize restrictions for each bound. Write \(\beta_c=\beta_c(L_c)\), \(L_s=L_s(L_c)\) and \(\lambda=\lambda_{L_c}\), with \(\overline\Delta_c^+=M^{-1}\sum_m\Delta_{c,m}^{\rm end}\).

\begin{remark}[Weighted and Euclidean distances]
\label{rmk:v2-weighted-vs-euclidean}
Client averaging can contract a weighted norm while Euclidean distance grows. For \(f(c,s)=(c+s)^2/2\) with \(M=2\), \(K=1\) and \(\eta=1/10\), running client~1 (\(c_1^+=\frac9{10}c-\frac1{10}s\), \(s_1=-\frac1{10}c+\frac9{10}s\)), client~2 (\(c_2^+=\frac{91}{100}c-\frac9{100}s\), \(s^+=-\frac{19}{100}c+\frac{81}{100}s\)), and averaging \(c^+=\frac12(c_1^++c_2^+)\) gives the round map
\[
A=\frac1{200}\begin{pmatrix}181&-19\\-38&162\end{pmatrix},\qquad
Q-A^\top QA=\frac{6517}{20000}\begin{pmatrix}1&1\\1&1\end{pmatrix}\succeq0\;\bigl(Q=\operatorname{diag}(2,1)\bigr),
\]
yet \(\det(I-A^\top A)=-361/40000<0\), so \(\|A\|_2>1\). The proof therefore tracks the stacked norm and converts back to Euclidean distance at round anchors.
\end{remark}

Fix a realized pair of runs on \(S\) and \(S^{(im)}\). At an interaction with active pairs \(x,y\), samples \(z,\widetilde z\), and updates \(x^+,y^+\), Lemma~\ref{lem:convex-relative-secant} gives
\begin{equation}
\label{eq:v2-actual-linear-recursion}
x^+-y^+=(I-\eta\mathbf{H}_{\widetilde z}(x,y))(x-y)-\eta P\bigl[\nabla f(x;z)-\nabla f(x;\widetilde z)\bigr],
\end{equation}
where the additive term is nonzero only when the replaced sample is drawn and is evaluated at the original state \(x\).
Embed each \(A=I-\eta\mathbf{H}_{\widetilde z}(x,y)\) into \({\mathcal T}_c^M\oplus{\mathcal T}_s\) (identity on inactive clients), and define the round-boundary averaging projection
\begin{equation}
\label{eq:v2-rebroadcast-projection}
\begin{gathered}
J(c_1,\ldots,c_M,s)=(\bar c,\ldots,\bar c,s),\qquad \bar c=\frac1M\sum_m c_m,\\
\|J(c_1,\ldots,c_M,s)\|^2=M\|\bar c\|^2+\|s\|^2\le\sum_m\|c_m\|^2+\|s\|^2.
\end{gathered}
\end{equation}
Both \(A\) (by \eqref{eq:v2-secant-contractions}) and \(J\) are nonexpansive in the stacked Euclidean norm, which equals \(W(c,s)=\sqrt{M\|c\|^2+\|s\|^2}\) at round anchors.
Numbering all interactions and boundary projections before a target anchor by \(r=0,\ldots,R-1\), with actual stacked difference \(\boldsymbol d_r\), operator \(A_r\), and embedded additive term \(\boldsymbol b_r\) (zero at boundaries), induction gives
\begin{equation}
\label{eq:v2-exact-superposition}
\boldsymbol d_0=0,\quad \boldsymbol d_{r+1}=A_r\boldsymbol d_r+\boldsymbol b_r,\qquad
\boldsymbol d_R=\sum_{r=0}^{R-1}A_{R-1}\cdots A_{r+1}\boldsymbol b_r,
\end{equation}
where the bounds hold pathwise for every admissible secant.

\begin{lemma}[A scalar stability bound for SFL-V2]
\label{lem:v2-coarse-stability}
Under the common setting, suppose
\begin{equation}
\eta MK\beta_{L_c}\le\tfrac12,\qquad
\eta^2\beta_{L_c}\bigl[K(K-1)B_c+MK(MK-1)B_s\bigr]\le\tfrac12.
\label{eq:convex-stability-v2-path-condition}
\end{equation}
Then
\begin{equation}
\label{eq:native-convex-stability-final}
\frac1T\sum_{t<T}\Delta_{\boldsymbol\omega^{(t)}}^2
\le48\eta^2\min\{\beta,B_c+B_s\}V\bar R,
\end{equation}
and \eqref{eq:stability-bridge-output} gives the same bound for \(\Delta_{\bar{\boldsymbol\omega}}^2\) and \(\Delta_{\widehat{\boldsymbol\omega}}^2\).
\end{lemma}

\begin{proof}
At each draw by client \(m\), set \(e_\ell=\|P_\ell[\nabla_\ell f(\boldsymbol\omega_m^{(q,k)}(S);Z_{im})-\nabla_\ell f(\boldsymbol\omega_m^{(q,k)}(S);Z'_{im})]\| \) (\(\ell\in\{c,s\}\)). Since projection is nonexpansive, Lemma~\ref{lem:cutlayer-gradient} and self-bounding give
\begin{equation}
e_c^2\le4B_c\bigl(b_{im}^{(q,k)}\bigr)^2,\qquad e_s^2\le4B_s\bigl(b_{im}^{(q,k)}\bigr)^2,\qquad
e_c^2+e_s^2\le4\min\{\beta,B_c+B_s\}\bigl(b_{im}^{(q,k)}\bigr)^2.
\label{eq:v2-original-injection-energy}
\end{equation}
In \eqref{eq:v2-exact-superposition}, no operator product increases the stacked norm, and \(W\) bounds Euclidean distance at round boundaries. Hence
\begin{equation}
\|\boldsymbol\omega^{(t)}(S)-\boldsymbol\omega^{(t)}(S^{(im)})\|
\le2\eta\sqrt{\min\{\beta,B_c+B_s\}}\sum_{q<t}\sum_{k<K}I_{im}^{(q,k)}b_{im}^{(q,k)}.
\label{eq:v2-coarse-pathwise}
\end{equation}
Condition~\eqref{eq:convex-stability-v2-path-condition} ensures Lemma~\ref{lem:path-loss-pullback}. Set \(C_0=2\eta\sqrt{\min\{\beta,B_c+B_s\}}\); Lemma~\ref{lem:stability-sampling-bridge} then gives \eqref{eq:native-convex-stability-final} (if \(C_0=0\), coupled runs coincide pathwise).
\end{proof}

For the feedback estimate, use the additional condition
\begin{equation}
\eta MK(\beta_c+L_s+\lambda)\le\tfrac12.
\label{eq:v2-mds-round-step-condition}
\end{equation}
The following lemma bounds transfer before and after client averaging.

\begin{lemma}[Propagation within and between rounds]
\label{lem:v2-mds-round-propagation}
Under \eqref{eq:v2-mds-round-step-condition} in Section~\ref{sec:v2-native-setting}, suppose two runs start a round at the same anchor, use the same client order and differ only in the example drawn at one step. If the client and server gradient differences at that step have norms at most \(e_c,e_s\), respectively, then
\begin{equation}
\label{eq:v2-fresh-mds}
\|\overline\Delta_c^+\|
\le\frac{\eta e_c}{M}+2\eta^2K\lambda e_s
+2\eta^3K^2\lambda^2e_c,\qquad
\|\Delta_s^+\|\le2\eta e_s+2\eta^2K\lambda e_c.
\end{equation}
For possibly different admissible anchors but identical client order and examples throughout the round,
\begin{equation}
M\|\Delta_c^+\|^2+\|\Delta_s^+\|^2
\le M\|\Delta_c\|^2+\|\Delta_s\|^2.
\label{eq:v2-native-weighted-energy}
\end{equation}
If the initial difference in this case is \((\Delta_c,0)\), then
\begin{equation}
\|\Delta_s^+\|\le2\eta MK\lambda\|\Delta_c\|.
\label{eq:v2-client-server-transfer}
\end{equation}
The energy inequality itself needs only the common setting.
\end{lemma}

\begin{proof}
All calculations apply to arbitrary vectors propagated through the fixed
operators of Section~\ref{sec:v2-native-operators}. When client \(m\) is
active, \eqref{eq:v2-secant-contractions} gives
\[
\|c_m^+\|\le\|c_m\|+\eta\lambda\|s\|,
\qquad \|s^+\|\le\|s\|+\eta\lambda\|c_m\|.
\]
Inactive clients are unchanged. Condition
\eqref{eq:v2-mds-round-step-condition} implies
\(M\eta^2K^2\lambda^2=(\eta MK\lambda)^2/M\le1/(4M)\le1/4\).
Consider the remaining steps of the round. At the start of these steps,
suppose the component for client \(m\) has norm at most \(u\), all other client
components are zero and the server component has norm at most \(v\).
Let \(Y\) be the largest server norm from this point through the end of the round,
including the current value. Each client has at most \(K\) steps left.
At each such step the norm for client \(\ell\) is at most
\(u\mathbf1_{\{\ell=m\}}+\eta K\lambda Y\). Summing all server increments and then
all client increments gives
\begin{align}
Y&\le v+\eta\lambda\sum_{\text{remaining steps}}\|c_{\rm active}\|
\le v+\eta K\lambda u+M\eta^2K^2\lambda^2Y,\notag\\*
Y&\le\frac{v+\eta K\lambda u}{1-M\eta^2K^2\lambda^2}\le2(v+\eta K\lambda u),\notag\\*
\|\bar c_{\rm end}\|
&\le\frac1M\sum_\ell\|c_{\ell,\rm end}\|
\le\frac uM+\eta K\lambda Y\le\frac uM+2\eta K\lambda v+2\eta^2K^2\lambda^2u.
\label{eq:v2-native-suffix}
\end{align}
These bounds also hold if no steps remain. When the two runs differ at only
one draw, they coincide up to that draw. Applying \eqref{eq:v2-native-suffix}
immediately afterwards with \(u=\eta e_c\) and \(v=\eta e_s\) proves
\eqref{eq:v2-fresh-mds}.

If the runs use the same examples throughout the round, all additive terms vanish.
Nonexpansiveness of each update and \eqref{eq:v2-rebroadcast-projection} imply
\[
M\|\Delta_c^+\|^2+\|\Delta_s^+\|^2
\le\sum\nolimits_m\|\Delta_{c,m}^{\rm end}\|^2+\|\Delta_s^{\rm end}\|^2
\le M\|\Delta_c\|^2+\|\Delta_s\|^2.
\]
This proves \eqref{eq:v2-native-weighted-energy} for the actual differences
and, with the same fixed operators, for any input with identical client components.
For \((\Delta_c,0)\), summation gives
\[
\|c_m\|\le\|\Delta_c\|+\eta K\lambda Y,\qquad
Y\le M\eta K\lambda\|\Delta_c\|+M\eta^2K^2\lambda^2 Y,
\qquad
\|\Delta_s^+\|\le Y\le2M\eta K\lambda\|\Delta_c\|,
\]
which proves \eqref{eq:v2-client-server-transfer} for the given order of the clients and their \(K\) consecutive updates.
\end{proof}

\proofmark{3}{Feedback across rounds}{st-fb}
\begin{proof}[Proof of Theorem~\ref{thm:main-v2-feedback-stability}(i)]
Fix the realized secant factors. Under \eqref{eq:convex-stability-v2-path-condition} and \eqref{eq:v2-mds-round-step-condition}, \(M\eta^2K^2\lambda^2\le1/4\). We bound perturbations injected into the client and server blocks separately, then superpose them via \eqref{eq:v2-exact-superposition}.

\smallskip\noindent\textbf{Step 1: Client-injected perturbation and cross-round transfer.}
Consider first a perturbation of norm \(u\) injected into one client block at a single draw, and let \((c_0,s_0)\) be its end-of-round contribution. By \eqref{eq:v2-native-suffix},
\begin{equation}
\label{eq:v2-client-first-energy}
\begin{gathered}
\|c_0\|\le\frac uM(1+2M\eta^2K^2\lambda^2),\qquad\|s_0\|\le2\eta K\lambda u,\\
W(c_0,s_0)^2\le\frac{u^2}{M}\bigl[(1+2M\eta^2K^2\lambda^2)^2+4M\eta^2K^2\lambda^2\bigr]\le\frac{13u^2}{4M}\le\frac{4u^2}{M}.
\end{gathered}
\end{equation}
With the secant factors fixed, each later round is linear and \(W\)-nonexpansive. Splitting \((c,s)=(c,0)+(0,s)\), the \((0,s)\) part maps to server norm at most \(\|s\|\) by \eqref{eq:v2-native-weighted-energy}, while \((c,0)\) maps to server norm at most \(2M\eta K\lambda\|c\|\) by \eqref{eq:v2-client-server-transfer}. After \(h\ge0\) later rounds,
\begin{equation}
\label{eq:v2-client-response}
\begin{gathered}
\|c_h\|\le\frac{W(c_h,s_h)}{\sqrt M}\le\frac{2u}{M},\qquad
\|s_{h+1}\|\le\|s_h\|+4\eta K\lambda u\implies\|s_h\|\le4(h+1)\eta K\lambda u,\\
\|c_h\|^2+\|s_h\|^2\le\frac{4u^2}{M^2}+16(h+1)^2\eta^2K^2\lambda^2u^2.
\end{gathered}
\end{equation}

\smallskip\noindent\textbf{Step 2: Server-injected perturbation and superposition.}
For a perturbation of norm \(v\) injected into the server block, \(W\)-nonexpansiveness gives at every later round boundary
\begin{equation}
\|c\|^2+\|s\|^2\le W(c,s)^2\le v^2.
\label{eq:v2-server-response}
\end{equation}
For a replaced-example draw in round \(q<t\), there are \(h=t-q-1\) full rounds before anchor \(t\) (\(h+1\le T\)). Combining \(\|c_h\|^2+\|s_h\|^2\le W(c_h,s_h)^2\le4u^2/M\) (by \eqref{eq:v2-client-first-energy} and \eqref{eq:v2-native-weighted-energy}) with \eqref{eq:v2-client-response} gives \(\|c_h\|^2+\|s_h\|^2\le d\,u^2\), where \(d=\min\{4/M,\,4/M^2+16(\eta KT\lambda)^2\}\). Setting \(u=\eta e_c\) and \(v=\eta e_s\), applying \eqref{eq:v2-server-response} and \eqref{eq:v2-original-injection-energy}, and summing in \eqref{eq:v2-exact-superposition} yields
\begin{equation}
\|\boldsymbol\omega^{(t)}(S)-\boldsymbol\omega^{(t)}(S^{(im)})\|
\le2\eta(\sqrt{dB_c}+\sqrt{B_s})
\sum\nolimits_{q<t,k<K}I_{im}^{(q,k)}b_{im}^{(q,k)}.
\label{eq:v2-feedback-pathwise}
\end{equation}
\Needspace{6\baselineskip}
Applying Lemma~\ref{lem:stability-sampling-bridge} with \(C_0=2\eta(\sqrt{dB_c}+\sqrt{B_s})\) gives
\begin{equation}
\Delta_{\bar{\boldsymbol\omega}}^2\le\frac1T\sum_{t<T}\Delta_{\boldsymbol\omega^{(t)}}^2
\le48\eta^2 V\bar R\,(\sqrt{dB_c}+\sqrt{B_s})^2,
\label{eq:v2-mds-feedback-coefficient}
\end{equation}
and \((\sqrt{dB_c}+\sqrt{B_s})^2\le2(dB_c+B_s)\) proves part~(i).
\end{proof}

\begin{proof}[Proof of Theorem~\ref{thm:main-v2-feedback-stability}(ii)]
Taking \(c_1\le1/2\) gives \(\eta KT\lambda\le1/(2M)\), so
\(d\le 8/M^2\). By Cauchy--Schwarz,
\begin{equation}
(\sqrt{dB_c}+\sqrt{B_s})^2
\le(\sqrt{8B_c}/M+\sqrt{B_s})^2
\le9(B_c/M^2+B_s).
\label{eq:v2-weak-feedback-gamma}
\end{equation}
Substitution into \eqref{eq:v2-mds-feedback-coefficient} proves the claim.
\end{proof}

\begin{remark}[Strict improvement over the scalar bound]
\label{rmk:v2-strict-block-gain}
Separating client and server blocks can strictly tighten the coefficient even on a single cut and trajectory. For example, let the client send \(a=w_c\) and the server predict \((a+w_s/8,\sqrt3\,w_s/8)\) under half squared loss with square-integrable responses. The two columns have squared norms \(1,1/16\) and inner product \(1/8\), giving \(B_c=\beta_c=L_a=1\), \(B_s=L_s=1/16\), \(\Lambda_{L_c}=1\), \(\lambda=L_{sa}=1/8\) and \(\beta=(17+\sqrt{241})/32\). For \(M=4\), fixed \(K,T\) and \(\eta>0\) small enough that \(d\le8/M^2\) and both bounds apply, the coefficient of \(\eta^2 V\bar R\) in \eqref{eq:native-convex-stability-final} is \(48\beta\approx48.79\), whereas \eqref{eq:v2-mds-feedback-coefficient} gives at most \(48(\sqrt8/4+1/4)^2\approx43.97\).
\end{remark}

\subsection[Nonconvex stability (Theorem~\ref*{thm:main-nonconvex-stability})]{Nonconvex stability}
\label{sec:nonconvex-stability}
\label{sec:nonconvex-stability-proofs}

Take \(0<c\le1/2\) in main-text Theorem~\ref{thm:main-nonconvex-stability}, and set \(\Gamma=\eta^2\min\{\beta,B_c+B_s\}/M^2\) for SFL-V1 and \(\Gamma=\eta^2\min\{\beta,B_c+B_s\}\) for SSL and SFL-V2.

\proofmark{3}{A common stability estimate}{st-common}
\begin{proof}[Proof of Theorem~\ref{thm:main-nonconvex-stability}: a common estimate]
Fix a replacement position \((i,m)\) and write \(d_q=\|\boldsymbol\omega^{(q)}(S)-\boldsymbol\omega^{(q)}(S^{(im)})\|\).
For any pre-update pair \(x,y\) and draws \(z,z'\),
\begin{equation}
\label{eq:nonconvex-original-state-injection}
\begin{aligned}
&(x-\eta\nabla f(x;z))-(y-\eta\nabla f(y;z'))\\
&\qquad=[x-y-\eta(\nabla f(x;z')-\nabla f(y;z'))]-\eta[\nabla f(x;z)-\nabla f(x;z')].
\end{aligned}
\end{equation}
Smoothness bounds the first bracket by \((1+\eta\beta)\|x-y\|\). By \eqref{eq:convex-v1-ssl-energy}, the additive term on client \(m\) has norm at most \(2\eta\sqrt{\min\{\beta,B_c+B_s\}}\,I_{im}^{(q,k)}b_{im}^{(q,k)}\) at the original iterate \(x\). On other clients the additive term vanishes.

For SSL, composing \(MK\) such steps multiplies \(d_q\) by \((1+\eta\beta)^{MK}\). For SFL-V1, each replica composes \(K\) steps, only replica \(m\) incurs an additive term, and averaging divides it by \(M\):
\[
d_{q+1}\le(1+\eta\beta)^K d_q+\frac{2\eta\sqrt{\min\{\beta,B_c+B_s\}}}{M}(1+\eta\beta)^K\sum\nolimits_{k<K}I_{im}^{(q,k)}b_{im}^{(q,k)}.
\]

For SFL-V2, let \(a\) be the maximum current client-replica discrepancy, \(s\) the shared-server discrepancy, and \(\mathbf{H}_c=\bigl(\begin{smallmatrix}\beta_c&\lambda\\\lambda&B_s\end{smallmatrix}\bigr)\).
By Lemma~\ref{lem:cut-resolved-block-perturbation}, at each step of client \(m\) (and with zero additive term for other clients; the first coordinate is at least \(a\), covering inactive replicas),
\[
\binom{a^+}{s^+}\le(I+\eta\mathbf{H}_c)\binom{a}{s}
+\eta I_{im}^{(q,k)}\binom{\|\nabla_cf(\boldsymbol\omega_m^{(q,k)};Z_{im})-\nabla_cf(\boldsymbol\omega_m^{(q,k)};Z'_{im})\|}{\|\nabla_sf(\boldsymbol\omega_m^{(q,k)};Z_{im})-\nabla_sf(\boldsymbol\omega_m^{(q,k)};Z'_{im})\|}.
\]
Because \(\mathbf{H}_c\) is symmetric and entrywise nonnegative, \(\|I+\eta\mathbf{H}_c\|_2=1+\eta\|\mathbf{H}_c\|_2\), so \(\delta=\sqrt{a^2+s^2}\) satisfies \(\delta^+\le(1+\eta\|\mathbf{H}_c\|_2)\delta+2\eta\sqrt{\min\{\beta,B_c+B_s\}}\,I_{im}^{(q,k)}b_{im}^{(q,k)}\) with \(\delta_{\rm start}=d_q\) and \(d_{q+1}\le\delta_{\rm end}\) (client averaging cannot enlarge \(a\)).

Setting \(\chi_{\rm SSL}=(1+\eta\beta)^{MK}\), \(\chi_{\rm V1}=(1+\eta\beta)^K\), and \(\chi_{\rm V2}=(1+\eta\|\mathbf{H}_c\|_2)^{MK}\), the horizon conditions with \(\|\mathbf H_c\|_2\le\beta_{L_c}\) give \(\chi^{t-q}\le e^c\), so iterating from \(d_0=0\) yields
\begin{equation}
\label{eq:nonconvex-original-state-accumulation}
d_t\le 2\sqrt\Gamma\sum\nolimits_{q<t}\chi^{t-q}\sum\nolimits_{k<K}I_{im}^{(q,k)}b_{im}^{(q,k)}
\le 2e^c\sqrt\Gamma\sum\nolimits_{q<t,k<K}I_{im}^{(q,k)}b_{im}^{(q,k)}.
\end{equation}
Since \(c\le1/2\) ensures Lemma~\ref{lem:path-loss-pullback}, applying Lemma~\ref{lem:stability-sampling-bridge} with \(C_0=2e^c\sqrt\Gamma\) yields
\begin{equation}
\label{eq:small-horizon-nonconvex-stability}
\Delta_{\widehat{\boldsymbol\omega}}^2=\frac1T\sum_{t<T}\Delta_{\boldsymbol\omega^{(t)}}^2\le 48e^{2c}\Gamma V\bar R.
\end{equation}
\end{proof}

\proofmark{3}{SFL-V2 with client averaging}{st-v2}
\begin{proof}[Proof of Theorem~\ref{thm:main-nonconvex-stability}: completion for SFL-V2]
Fix \((i,m)\). Let \(a_\ell\) be the actual difference norm of client replica \(\ell\), \(s\) the server difference norm, and \(e_b=\|\nabla_b f(x;Z_{im})-\nabla_b f(x;Z'_{im})\|\) (\(b\in\{c,s\}\)) at the original pre-update pair \(x\).

\smallskip\noindent\textbf{Step 1: Entrywise nonnegative linear majorization.}
By \eqref{eq:nonconvex-original-state-injection} and Lemma~\ref{lem:cut-resolved-block-perturbation} (using only actual and mixed states in \(\Omega_{L_c}\)), an update of client \(\ell\) satisfies
\begin{equation}
\label{eq:ncf-actual-comparison}
a_\ell^+\le(1+\eta\beta_c)a_\ell+\eta\lambda s+\eta I e_c,\qquad
s^+\le(1+\eta B_s)s+\eta\lambda a_\ell+\eta I e_s,
\end{equation}
where \(I\) indicates that client \(m\) draws index \(i\) at this step. Inactive client differences are unchanged. Let \(P_\ell\) act on \((a_1,\ldots,a_M,s)\) as \(I_2+\eta\bigl(\begin{smallmatrix}\beta_c&\lambda\\\lambda&B_s\end{smallmatrix}\bigr)\) on \((\ell,s)\) and the identity elsewhere, and let \(J(a_1,\ldots,a_M,s)=(\bar a,\ldots,\bar a,s)\) (\(\bar a=M^{-1}\sum_\ell a_\ell\)) at round boundaries. Because \(P_\ell\) and \(J\) are entrywise nonnegative and \(\bar a\) bounds the actual averaged client difference, induction bounds the actual distances by the linear superposition of the additive terms in \eqref{eq:ncf-actual-comparison}.

\smallskip\noindent\textbf{Step 2: Normalization to contract the interaction operators.}
Set \(\widehat P_\ell=P_\ell/(1+\eta\beta_{L_c})\). By definition of \(\beta_{L_c}\) and Jensen's inequality,
\begin{equation}
\label{eq:ncf-discounted-norm}
\|P_\ell\|_2\le 1+\eta\beta_{L_c},\qquad \|\widehat P_\ell\|_2\le 1,\qquad \|J\|_2\le 1.
\end{equation}
Every diagonal entry of \(\widehat P_\ell\) is at most \(1\) (since \(\beta_c,B_s\le\beta_{L_c}\)), and its off-diagonal entries are at most \(\eta\lambda\), so normalized coordinates obey
\begin{equation}
\label{eq:ncf-discounted-count}
\widehat a_\ell^+\le\widehat a_\ell+\eta\lambda\widehat s,\qquad
\widehat s^+\le\widehat s+\eta\lambda\widehat a_\ell,
\end{equation}
while inactive coordinates are multiplied by \((1+\eta\beta_{L_c})^{-1}\le1\) and cannot increase. Because the scalar \(1+\eta\beta_{L_c}\) commutes with \(J\), any product containing \(n\le MKT\) interaction matrices \(P_\ell\) interspersed with boundary matrices \(J\) equals \((1+\eta\beta_{L_c})^n\) times the normalized product, with
\begin{equation}
\label{eq:ncf-growth}
(1+\eta\beta_{L_c})^{MKT}\le e^{\eta MKT\beta_{L_c}}\le e^c.
\end{equation}

\smallskip\noindent\textbf{Step 3: Applying the convex transfer bounds and averaging over draws.}
Since \(\lambda\le\beta_{L_c}\) and \(\eta MKT\beta_{L_c}\le1/2\), we have \(M\eta^2K^2\lambda^2\le1/(4M)\) and \(\eta KT\lambda\le1/(2M)\), so \eqref{eq:v2-native-suffix}, \eqref{eq:v2-client-server-transfer} and \eqref{eq:v2-client-first-energy}--\eqref{eq:v2-server-response} apply via \eqref{eq:ncf-discounted-norm}--\eqref{eq:ncf-discounted-count}, bounding each normalized client input \(u=\eta e_c\) by \(\sqrt8\,u/M\) and server input \(v=\eta e_s\) by \(v\).
\par\Needspace{5\baselineskip}
At each draw by client \(m\), Lemma~\ref{lem:cutlayer-gradient} gives \(e_b\le2\sqrt{B_b}\,b_{im}^{(q,k)}\) for the unprojected gradients. Restoring the factor in \eqref{eq:ncf-growth} yields
\[
d_t\le 2e^c\eta(\sqrt{8B_c}/M+\sqrt{B_s})\sum\nolimits_{q<t,k<K}I_{im}^{(q,k)}b_{im}^{(q,k)}.
\]
Applying Lemma~\ref{lem:stability-sampling-bridge} with \(C_0=2e^c\eta(\sqrt{8B_c}/M+\sqrt{B_s})\) and taking the minimum with \eqref{eq:small-horizon-nonconvex-stability} gives
\begin{equation}
\Delta_{\widehat{\boldsymbol\omega}}^2
\le 48e^{2c}\eta^2V\bar R\min\bigl\{\beta,B_c+B_s,(\sqrt{8B_c}/M+\sqrt{B_s})^2\bigr\}.
\label{eq:ncf-clipped}
\end{equation}
Finally, \eqref{eq:v2-weak-feedback-gamma} yields the stated order.
\end{proof}

\Needspace{8\baselineskip}
\section{Generalization and Excess Risk}
\label{sec:gen-metric}
To pass from stability to generalization, we first show that \(\mathbb E R(\boldsymbol\omega^{(0)})<\infty\) ensures the required moments are finite.
We then use Section~\ref{sec:stability} to bound the generalization gap (Theorems~\ref{thm:main-convex-generalization} and~\ref{thm:main-nonconvex-generalization}) and combine these bounds with the optimization estimates in Section~\ref{sec:optimization-analysis} to prove Corollaries~\ref{cor:main-convex-population-risk} and~\ref{thm:main-nonconvex-population-risk}.

\subsection{Finite moments}
\label{sec:J-statistical-closure}
Use the sampling, neighboring datasets and common seed \(U\) from Section~\ref{sec:common-tools}, and the regularity conditions and loss self-bound of Section~\ref{sec:supp-proof-setting} on \(\Omega=\Omega_{L_c}\).
Starting from \(\boldsymbol\omega^{(0)}\), consider finitely many operations using only previously generated states and observations in \(\mathcal P=\{Z_{im},Z'_{im}:i\in[N],m\in[M]\}\): copying blocks, taking measurable finite convex combinations, assembling a client block and a server block (possibly from different clients, times, or neighboring runs), selecting among finitely many states, and applying main-text Eq.~(\ref{eq:elem_update}).
Initial blocks have depth \(0\); copying, averaging, selection, and assembly take the maximum input depth; an update adds \(1\) to the maximum pre-update depth. Assume all generated and comparison states remain in \(\Omega\) with deterministic maximum depth \(J\).

\begin{lemma}[Finite loss moments]
\label{lem:J-finite-moments}
Under these conventions, suppose $\mathbb E R(\boldsymbol\omega^{(0)})<\infty$
as required for the main-text generalization results.
Every state \(\boldsymbol\omega\) obtained by these operations has finite expected
population risk, finite expected empirical risk on \(S,S'\) and each
\(S^{(im)}\), and finite expected loss at each observation in
\(\mathcal P\) and at a fresh observation from any client. The corresponding
sample gradients have finite second moments. For any two such states
\(\boldsymbol\omega,\boldsymbol\omega'\),
\(\mathbb E\|\boldsymbol\omega-\boldsymbol\omega^{(0)}\|^2<\infty\) and
\(\mathbb E\|\boldsymbol\omega-\boldsymbol\omega'\|^2<\infty\).
This includes all finite protocol trajectories on the original and replacement datasets,
mixed coordinates, temporal parameter averages and uniformly selected
anchors, without a moment assumption on \(\|\boldsymbol\omega^{(0)}\|\).
If \(\mathbb E R(\boldsymbol\omega^{(0)})=0\), all generated states equal \(\boldsymbol\omega^{(0)}\) almost surely
and all the stated risks vanish. If \(\eta=0\) or \(\beta=0\), all generated
states equal \(\boldsymbol\omega^{(0)}\) and their expected generalization gap is zero.
\end{lemma}

\begin{proof}
By independence of \(\boldsymbol\omega^{(0)}\) from \(\mathcal P\) and Tonelli's theorem, every listed dataset \(D\) satisfies \(\mathbb E R_D(\boldsymbol\omega^{(0)})=\mathbb E R(\boldsymbol\omega^{(0)})\). Set
\(G_0=\max_{z\in\mathcal P}\|\nabla f(\boldsymbol\omega^{(0)};z)\|\) and \(a_j=\eta\sum_{\ell=0}^{j-1}(1+\sqrt2\beta\eta)^\ell\) (\(a_0=0\)).
Self-bounding gives
\begin{equation}
 \mathbb E G_0^2
 \le2\beta\sum_{m,i}\mathbb E
       [f(\boldsymbol\omega^{(0)};Z_{im})+f(\boldsymbol\omega^{(0)};Z'_{im})]
 =4\beta MN \mathbb E R(\boldsymbol\omega^{(0)})<\infty.
 \label{eq:J-pool-moment}
\end{equation}
Each generated block of depth at most \(j\) is within \(a_jG_0\) of
its initial block. Copies, selections and convex combinations preserve
this bound. If the input pair \(\boldsymbol\omega\) has depth at most \(j\), then
\(\|\boldsymbol\omega-\boldsymbol\omega^{(0)}\|\le\sqrt2a_jG_0\); for either block \(b\in\{c,s\}\),
\begin{align*}
 \|\boldsymbol\omega_b-\eta\nabla_bf(\boldsymbol\omega;z)-\boldsymbol\omega_b^{(0)}\|
 &\le a_jG_0+\eta\|\nabla_b f(\boldsymbol\omega;z)\|\\*
 &\le a_jG_0+\eta\bigl(\|\nabla f(\boldsymbol\omega^{(0)};z)\|
                       +\beta\|\boldsymbol\omega-\boldsymbol\omega^{(0)}\|\bigr)\\*
 &\le\bigl[(1+\sqrt2\beta\eta)a_j+\eta\bigr]G_0
 =a_{j+1}G_0.
\end{align*}
These lines use the triangle inequality, coordinate projection and
gradient Lipschitz continuity, followed by the depth hypothesis.
Both gradients have the same input, so one increment covers the entire
elementary interaction. Induction on the finite computation~proves
\begin{equation}
 \begin{aligned}
 \mathbb E\|\boldsymbol\omega-\boldsymbol\omega^{(0)}\|^2
 &\le2a_J^2\mathbb E G_0^2\le8\beta MN a_J^2\mathbb E R(\boldsymbol\omega^{(0)}),\\
 \mathbb E\|\boldsymbol\omega-\boldsymbol\omega'\|^2
 &\le8a_J^2\mathbb E G_0^2\le32\beta MN a_J^2\mathbb E R(\boldsymbol\omega^{(0)}).
 \end{aligned}
 \label{eq:J-displacement}
\end{equation}
The second line uses the bound \(2a_JG_0\) on the norm of each block difference.

For each fixed \(z\), apply \eqref{eq:fullmodel-loss-comparison}
with \(x=\boldsymbol\omega^{(0)}\) and \(y=\boldsymbol\omega\):
\(f(\boldsymbol\omega;z)\le2f(\boldsymbol\omega^{(0)};z)
+\beta\|\boldsymbol\omega-\boldsymbol\omega^{(0)}\|^2\).
No independence of \(\boldsymbol\omega\) and \(z\) is required. Averaging this inequality
over any listed dataset, or integrating it over a fresh population
observation, and then using \eqref{eq:J-displacement}, gives separately
\begin{equation}
 \begin{aligned}
 \mathbb E R_D(\boldsymbol\omega),\ \mathbb E R(\boldsymbol\omega)
 &\le(2+8\beta^2MN a_J^2)\mathbb E R(\boldsymbol\omega^{(0)})<\infty,\\
 \mathbb E f(\boldsymbol\omega;Z_{im}),\ \mathbb E f(\boldsymbol\omega;Z'_{im}),\
 \mathbb E R_m(\boldsymbol\omega)
 &\le(2M+8\beta^2MN a_J^2)\mathbb E R(\boldsymbol\omega^{(0)})<\infty.
 \end{aligned}
 \label{eq:J-loss-moments}
\end{equation}
Here \(\mathbb E R_m(\boldsymbol\omega^{(0)})\le M\mathbb E R(\boldsymbol\omega^{(0)})\); each quantity on the
same line satisfies that line's bound. Self-bounding then supplies all gradient second moments, including
\[
 \mathbb E\|\nabla R_D(\boldsymbol\omega)\|^2
 \le\frac1{MN}\sum\nolimits_{m,i}\mathbb E\|\nabla f(\boldsymbol\omega;Z_{im}(D))\|^2
 \le2\beta\mathbb E R_D(\boldsymbol\omega)<\infty.
\]

Each protocol performs \(TMK\) local updates. Their dependency depth is at most \(TK\) for SFL-V1 and \(TMK\) for SSL and SFL-V2. All \(MN\) replacement runs share \(G_0\), and mixing existing blocks does not increase the maximum depth. The coefficients are finite sums, empty at depth zero.

If \(\mathbb E R(\boldsymbol\omega^{(0)})=0\), \eqref{eq:J-pool-moment} forces \(G_0=0\), so all states equal the initial model and all stated risks vanish. If \(\eta=0\) (zero increments) or \(\beta=0\) (zero gradients by self-bounding), every state equals the data-independent \(\boldsymbol\omega^{(0)}\), so the expected generalization gap is zero.
\end{proof}

\subsection[From stability to generalization (Theorems~\ref*{thm:main-convex-generalization} and~\ref*{thm:main-nonconvex-generalization})]{From stability to generalization}
\label{sec:J-native-applications}
Draw the round index \(\widehat t\) uniformly and independently of both training runs, and use it for both neighboring datasets.
Conditioning on the trajectories gives the risk-averaging identity in
Eq.~\eqref{eq:fullmodel-uniform-output}, also with \(R_S\) replaced by \(R\),
and the stability identity in Eq.~\eqref{eq:stability-bridge-output}.
Lemma~\ref{lem:J-finite-moments} makes these risks and discrepancies finite.

\begin{lemma}[Generalization from loss-dependent stability]
\label{lem:J-closure}
Assume the hypotheses of Lemma~\ref{lem:J-finite-moments}
and the independent observation setting of main-text
Section~\ref{sec:stability-generalization-prelim}.
Suppose a deterministic $a\ge0$ satisfies
\begin{equation}
\Delta_{\widehat{\boldsymbol\omega}}^2
\le a\,[\mathbb E R_S(\widehat{\boldsymbol\omega})+\mathbb E R(\widehat{\boldsymbol\omega})],
\qquad \beta a\le\tfrac14.
\label{eq:J-source-premise}
\end{equation}
The expected generalization error then satisfies
\begin{equation}
\epsilon_{\rm gen}(\widehat{\boldsymbol\omega})
\le4(\sqrt{\beta a}+\beta a)\mathbb E R_S(\widehat{\boldsymbol\omega}).
\label{eq:J-balanced}
\end{equation}
For convex losses, the left side may be replaced by
$\epsilon_{\rm gen}(\bar{\boldsymbol\omega})$. The risk factor remains
$\mathbb E R_S(\widehat{\boldsymbol\omega})=T^{-1}\sum_{t<T}\mathbb E R_S(\boldsymbol\omega^{(t)})$,
the average empirical risk at the round anchors.
\end{lemma}
\begin{proof}
Writing \(\mathbb E R(\widehat{\boldsymbol\omega})=\mathbb E R_S(\widehat{\boldsymbol\omega})+\epsilon_{\rm gen}(\widehat{\boldsymbol\omega})\) in \eqref{eq:J-source-premise} and applying main-text Lemma~\ref{lem:smooth-stability-to-generalization} gives, for every \(\gamma>0\),
\[
\epsilon_{\rm gen}(\widehat{\boldsymbol\omega})
\le\frac\beta\gamma\mathbb E R_S(\widehat{\boldsymbol\omega})+\frac{\beta+\gamma}{2}\Delta_{\widehat{\boldsymbol\omega}}^2
\le\left[\frac\beta\gamma+a(\beta+\gamma)\right]\mathbb E R_S(\widehat{\boldsymbol\omega})+\frac{a(\beta+\gamma)}2\epsilon_{\rm gen}(\widehat{\boldsymbol\omega}).
\]
For \(\beta a>0\), take \(\gamma=\sqrt{\beta/a}\), so \(a(\beta+\gamma)/2=(\beta a+\sqrt{\beta a})/2\le3/8\). Moving the gap term to the left and dividing by \(1-(\beta a+\sqrt{\beta a})/2\ge5/8\) yields
\[
\epsilon_{\rm gen}(\widehat{\boldsymbol\omega})
\le\frac{2\sqrt{\beta a}+\beta a}{1-(\beta a+\sqrt{\beta a})/2}\mathbb E R_S(\widehat{\boldsymbol\omega})
\le\left(\frac{16}{5}\sqrt{\beta a}+\frac85\beta a\right)\mathbb E R_S(\widehat{\boldsymbol\omega})
\le4(\sqrt{\beta a}+\beta a)\mathbb E R_S(\widehat{\boldsymbol\omega}).
\]
If \(a=0\), discrepancies vanish and the replacement identity gives zero gap; if \(\beta=0\), self-bounding makes each loss constant on \(\Omega\), again giving zero gap.

For convex losses with \(\beta a>0\), Jensen's inequality gives \(\mathbb E R_S(\bar{\boldsymbol\omega})\le\mathbb E R_S(\widehat{\boldsymbol\omega})\) and \(\Delta_{\bar{\boldsymbol\omega}}^2\le\Delta_{\widehat{\boldsymbol\omega}}^2\). Applying main-text Lemma~\ref{lem:smooth-stability-to-generalization} with \(\gamma=\sqrt{\beta/a}\) and substituting the bound on \(\epsilon_{\rm gen}(\widehat{\boldsymbol\omega})\) above yields
\begin{align*}
\epsilon_{\rm gen}(\bar{\boldsymbol\omega})
&\le(2\sqrt{\beta a}+\beta a)\mathbb E R_S(\widehat{\boldsymbol\omega})+\frac{\beta a+\sqrt{\beta a}}2\epsilon_{\rm gen}(\widehat{\boldsymbol\omega})\\*
&\le\frac{2\sqrt{\beta a}+\beta a}{1-(\beta a+\sqrt{\beta a})/2}\mathbb E R_S(\widehat{\boldsymbol\omega})
\le4(\sqrt{\beta a}+\beta a)\mathbb E R_S(\widehat{\boldsymbol\omega}).
\end{align*}
The zero cases follow as before.
\end{proof}

\proofmark{3}{Proof of Theorems 10 and 15}{gen-proof}
\begin{proof}[Proof of main-text Theorems~\ref{thm:main-convex-generalization} and~\ref{thm:main-nonconvex-generalization}]
Under the stated conditions, \(V\le H\) by main-text Eq.~(\ref{eq:common-risk-factors}) and Theorem~\ref{thm:main-convex-generalization}.
Convex stability gives \eqref{eq:J-source-premise} with
\begin{equation}
a=48\eta^2V
\begin{cases}
\min\{\beta,B_c+B_s\}/M^2,&\mathrm{SFL\text{-}V1},\\
\min\{\beta,B_c+B_s,(\sqrt{8B_c}/M+\sqrt{B_s})^2\},&\mathrm{SFL\text{-}V2},\\
\min\{\beta,B_c+B_s\},&\mathrm{SSL}.
\end{cases}
\label{eq:native-v2-excess-coefficients}
\end{equation}
For SFL-V2 we combine \eqref{eq:native-convex-stability-final} and \eqref{eq:v2-mds-feedback-coefficient} under weak feedback.
By \eqref{eq:v2-weak-feedback-gamma}, \(a\le432\eta^2Hb\) with \(b\) from main-text Eq.~(\ref{eq:main-convex-generalization-smallness}), so \(\beta a\le1/4\) for sufficiently small \(c\).

For Theorem~\ref{thm:main-nonconvex-generalization}, \eqref{eq:small-horizon-nonconvex-stability} and \eqref{eq:ncf-clipped} give the coefficient in \eqref{eq:native-v2-excess-coefficients} times \(e^{2c_h}\le e\), with horizon constant \(0<c_h\le1/2\). The risks in \eqref{eq:J-source-premise} follow the nonconvex trajectory. For SFL-V2, \(a\le48e^{2c_h}\eta^2H\min\{\beta,B_c+B_s\}\) gives \(\beta a\le1/4\) by main-text condition~(\ref{eq:main-nonconvex-generalization-smallness}), while \(a\le432e^{2c_h}\eta^2Hb\) preserves the block weights. Substitution in Lemma~\ref{lem:J-closure} proves both bounds. For the convex average the risk factor remains the mean anchor risk.
\end{proof}

\Needspace{11\baselineskip}
\subsection[Convex excess risk rates (Corollary~\ref*{cor:main-convex-population-risk})]{Convex excess risk rates}
\label{sec:native-v2-finite-excess}
\label{sec:fullmodel-population-risk}
\begin{proof}[Proof of main-text Corollary~\ref{cor:main-convex-population-risk}]
By main-text Eq.~(\ref{eq:excess_decomp}), \(0\le\mathbb E R_S^\ast\le R(\boldsymbol\omega^\ast)\), all risks are finite by Lemma~\ref{lem:J-finite-moments}, and convexity bounds the averaged model's empirical gap by the mean anchor gap. With \(a\) from Lemma~\ref{lem:J-closure},
\[
\mathbb E[R(\bar{\boldsymbol\omega})-R(\boldsymbol\omega^\ast)]
\le[1+4(\sqrt{\beta a}+\beta a)]\frac1T\sum\nolimits_{t<T}\mathbb E[R_S(\boldsymbol\omega^{(t)})-R_S^\ast]
+4(\sqrt{\beta a}+\beta a)R(\boldsymbol\omega^\ast).
\]
Set \(K=1\), \(T=N\) (so \(V\le2\)). Constants implicit in \(\lesssim\) and \(O(\cdot)\) below may depend on the uniform bounds in Corollary~\ref{cor:main-convex-population-risk}, but not on \(M,N\), or the cut.

For SSL and SFL-V1, let \(\alpha=\eta\) (SSL) or \(\alpha=\eta/M\) (SFL-V1), with \(0<\alpha\le1/(256\beta M)\). Theorem~\ref{thm:fullmodel-convex} (using \(160[\alpha+\alpha^2M\beta]\le320\alpha\) for SSL and zero drift at \(K=1\) for SFL-V1) gives
\begin{align*}
\frac1N\sum\nolimits_{t<N}\mathbb E[R_S(\boldsymbol\omega^{(t)})-R_S^\ast]
&\le\frac{D_0^2}{MN\alpha}+320\alpha\min\{\beta,B_c+B_s\}\,R(\boldsymbol\omega^\ast),\\
a&\le96\alpha^2\min\{\beta,B_c+B_s\},\qquad \beta a\le96/256^2<1/4,\\
4(\sqrt{\beta a}+\beta a)&\le6\sqrt{96}\,\alpha\sqrt{\beta\min\{\beta,B_c+B_s\}}\le3.
\end{align*}
Substituting into the decomposition yields
\[
\mathbb E[R(\bar{\boldsymbol\omega})-R(\boldsymbol\omega^\ast)]
\lesssim\frac1{MN\alpha}+\frac1{MN}+\alpha R(\boldsymbol\omega^\ast).
\]
Choosing \(\alpha=\min\{1/(256\beta M),[MNR(\boldsymbol\omega^\ast)]^{-1/2}\}\) when \(R(\boldsymbol\omega^\ast)>0\) (and the cap when \(R(\boldsymbol\omega^\ast)=0\)) gives \(O(\sqrt{R(\boldsymbol\omega^\ast)/(MN)}+1/N)\), with \(\eta=\alpha\) (SSL) or \(\eta=M\alpha\) (SFL-V1).

For SFL-V2, take \(0<\eta\le c/M\) with \(c\) small enough that \(\eta M\beta_{L_c}\le1/128\), \(\eta\beta\le2\), and \(\eta^2\beta_{L_c}M(M-1)B_s\le1/2\).
For the general rate, \eqref{eq:native-convex-stability-final} gives \(a=48\eta^2V\min\{\beta,B_c+B_s\}\) with \(\beta a\le1/4\) independently of \(N\lambda_{L_c}\), while Theorem~\ref{thm:native-v2-convex-optimization} (using \(D_c^2+D_s^2/M\le D_0^2\) and \(\eta M\beta_{L_c}\le1/128\)) gives
\begin{align*}
\frac1N\sum\nolimits_{t<N}\mathbb E[R_S(\boldsymbol\omega^{(t)})-R_S^\ast]
&\lesssim\frac1{N\eta}+\eta(B_c/M+B_s)R(\boldsymbol\omega^\ast),\\*
4(\sqrt{\beta a}+\beta a)&\lesssim\eta\sqrt{\beta\min\{\beta,B_c+B_s\}},
\end{align*}
so \(\mathbb E[R(\bar{\boldsymbol\omega})-R(\boldsymbol\omega^\ast)]\lesssim\frac1{N\eta}+\frac1N+\eta R(\boldsymbol\omega^\ast)\). Setting \(\eta=c\min\{M^{-1},[NR(\boldsymbol\omega^\ast)]^{-1/2}\}\) (or \(c/M\) if \(R(\boldsymbol\omega^\ast)=0\)) yields \(O(\sqrt{R(\boldsymbol\omega^\ast)/N}+M/N)\).

When \(N\lambda_{L_c}\) is also uniformly bounded, decreasing \(c\) ensures \(\eta M(\beta_c+L_s+\lambda_{L_c})\le1/2\) and \(\eta N\lambda_{L_c}\le1/(2M)\), so \eqref{eq:native-v2-excess-coefficients} gives \(a\le864\eta^2\min\{\beta,B_c/M^2+B_s\}\). Under \(B_s\le B_c/M^2\), \(B_c/M+B_s\le2B_c/M\) and \(\sqrt{\beta\min\{\beta,B_c/M^2+B_s\}}\le\sqrt{2\beta B_c}/M\), improving the bound to \(\mathbb E[R(\bar{\boldsymbol\omega})-R(\boldsymbol\omega^\ast)]\lesssim\frac1{N\eta}+\frac1{MN}+\frac{\eta R(\boldsymbol\omega^\ast)}{M}\). Choosing \(\eta=c\min\{M^{-1},\sqrt{M/[NR(\boldsymbol\omega^\ast)]}\}\) (or \(c/M\) if \(R(\boldsymbol\omega^\ast)=0\)) proves the sharpened rate \(O(\sqrt{R(\boldsymbol\omega^\ast)/(MN)}+M/N)\).
\end{proof}

\Needspace{10\baselineskip}
\subsection[Nonconvex excess risk under PL (Corollary~\ref*{thm:main-nonconvex-population-risk})]{Nonconvex excess risk under PL}
\label{sec:fullmodel-population-pl}
\begin{proof}[Proof of main-text Corollary~\ref{thm:main-nonconvex-population-risk}]
The expected PL inequality turns the stationarity bound into an optimization-gap bound; we close its empirical-risk dependence via the coefficient condition and combine with generalization.

The expected output inequality in main-text Corollary~\ref{thm:main-nonconvex-population-risk}, together with
$\mathbb E R_S^\ast\le R(\boldsymbol\omega^\ast)$ from main-text Eq.~(\ref{eq:excess_decomp}), gives
\begin{equation}
0\le\mathbb E R_S(\widehat{\boldsymbol\omega})
\le R(\boldsymbol\omega^\ast)+\frac{\mathbb E\|\nabla R_S(\widehat{\boldsymbol\omega})\|^2}{2\mu}.
\label{eq:pl-risk-comparison}
\end{equation}
All quantities are finite by Lemma~\ref{lem:J-finite-moments}, the
nonnegative empirical minimum and the stated initial moment. Apply the
same risk decomposition as in the convex proof, now with the expected PL inequality:
\begin{align*}
\mathbb E[R(\widehat{\boldsymbol\omega})-R(\boldsymbol\omega^\ast)]
&\le4(\sqrt{\beta a}+\beta a)\mathbb E R_S(\widehat{\boldsymbol\omega})
 +\frac{\mathbb E\|\nabla R_S(\widehat{\boldsymbol\omega})\|^2}{2\mu}\\*
&\le4(\sqrt{\beta a}+\beta a)R(\boldsymbol\omega^\ast)
 +\frac{1+4(\sqrt{\beta a}+\beta a)}{2\mu}
  \mathbb E\|\nabla R_S(\widehat{\boldsymbol\omega})\|^2.
\end{align*}
For \(a\) we use \eqref{eq:native-v2-excess-coefficients} multiplied by \(e^{2c_h}\), as in the proof of Theorem~\ref{thm:main-nonconvex-generalization}. For SFL-V2, main-text condition~(\ref{eq:main-nonconvex-generalization-smallness}) ensures $\beta a\le1/4$. The statistical term separates the two blocks.

To bound the remaining gradient term, let \(A=2\Delta_0/(\eta MKT)\) for SSL and
\(A=2\Delta_0/(\eta KT)\) for SFL-V1 and SFL-V2.
Let \(L_\eta\) be the complete empirical-risk coefficient in the corresponding
bound of Theorems~\ref{thm:fullmodel-nonconvex}
and~\ref{thm:native-v2-nonconvex-stationarity}.
It is at most \(320\) times the full risk coefficient in the corresponding
branch of main-text Eq.~(\ref{eq:main-nonconvex-pl-closure}) before multiplication by \(1/\mu\). Thus \(c\le1/320\) in the corollary's
coefficient condition ensures \(L_\eta\le\mu\).
For SFL-V2, the weighted gradient controls the full gradient since \(M\ge1\).
The optimization bound and \eqref{eq:pl-risk-comparison} give
\[
\begin{aligned}
\mathbb E\|\nabla R_S(\widehat{\boldsymbol\omega})\|^2
&\le A+L_\eta\mathbb E R_S(\widehat{\boldsymbol\omega})
\le A+L_\eta R(\boldsymbol\omega^\ast)
 +\frac{L_\eta}{2\mu}\mathbb E\|\nabla R_S(\widehat{\boldsymbol\omega})\|^2,\\
\mathbb E\|\nabla R_S(\widehat{\boldsymbol\omega})\|^2
&\le\frac{A+L_\eta R(\boldsymbol\omega^\ast)}{1-L_\eta/(2\mu)}
\le2[A+L_\eta R(\boldsymbol\omega^\ast)].
\end{aligned}
\]
The denominator is at least \(1/2\) by the coefficient bound above.
Also $\beta a\le1/4$ gives
$4(\sqrt{\beta a}+\beta a)\le3$. Hence
\begin{equation}
\mathbb E[R(\widehat{\boldsymbol\omega})-R(\boldsymbol\omega^\ast)]
\le4(\sqrt{\beta a}+\beta a)R(\boldsymbol\omega^\ast)
 +\frac4\mu[A+L_\eta R(\boldsymbol\omega^\ast)].
\label{eq:native-pl-closed}
\end{equation}
Substituting the three exact stationarity bounds proves the main-text
expression. For SFL-V2 use
$\min\{B_c,\beta\}\le B_c$, $\min\{B_s,\beta\}\le B_s$,
$\beta_c\le\beta_{L_c}$ and $L_s=B_s$; their multipliers are
nonnegative. For SSL and SFL-V1 retain $\min\{\beta,B_c+B_s\}$.
The constants $16,320,6,9,36,12$ remain those of the
stationarity bounds used above and are absorbed only into the universal
constant displayed as $\lesssim$ in the main text.
\end{proof}

\Needspace{13\baselineskip}
\section{Cut Selection and Population Risk}
\label{sec:case-risk-substitution}

\subsection[Risk rankings for fixed designs (Proposition~\ref*{prop:reversal})]{Risk rankings for fixed designs}
\label{sec:case-population-reference}

\begin{proof}[Proof of main-text Proposition~\ref{prop:reversal}]
Condition on initialization, permutations and, for the randomized output, the
selected round. On client \(m\) each active pair obeys
\(w^+=(I-\eta X_m^\top X_m)w+\eta X_m^\top Y\).
Since copying and averaging are linear, the difference from training on
the client means \(\mu_m=\mathbb E Y_m\) is
\[
\mathcal A(S)-\mathcal A(\mu)=\sum_{m,j} A_{mj}(Y_{I_{mj},m}-\mu_m),
\]
where \(I_{mj}\) is the index at the \(j\)-th draw of client \(m\).
The matrices \(A_{mj}\) are fixed under this conditioning and vanish
for updates after the chosen output. Finite expected initial risk and
independence give finite second moments for \(Y_m\) and
\(X_m\boldsymbol\omega^{(0)}\). Indeed, conditioning on either vector
and fixing a value with finite conditional loss gives the claim for the other.
At each step the residual is the initial residual plus \(X_m\) times the
change from initialization. Induction over the finitely many steps gives
finite second moments for all increments and predictions, even if the
designs are singular.

Condition also on the indices. For client \(\ell\)'s prediction, record \((i,m)\)
contributes the centered vector
\[
\left(\sum_{j:I_{mj}=i}X_\ell A_{mj}\right)(Y_{im}-\mu_m).
\]
Distinct records contribute independent vectors. Replacing one record
changes all its occurrences together, so the expected squared change
is twice the expected squared norm of this vector. The linear term in
the risk expansion about \(\mathcal A(\mu)\) has mean zero. Summing the
remaining terms with the loss factor \(1/2\) and averaging over clients
and the conditioning variables gives
\begin{equation}
\mathbb E R(\mathcal A(S))-\mathbb E R(\mathcal A(\mu))
=\frac1{4M}\sum_{\ell=1}^M\sum_{m,i}
\mathbb E\left\|X_\ell\bigl(\mathcal A(S)-\mathcal A(S^{(im)})\bigr)\right\|^2 .
\label{eq:prediction-replacement}
\end{equation}
In particular, when every \(X_\ell=I\) this is \(MN\Delta_{\mathcal A}^2/4\).

Now average over the indices. In the squared prediction error a single
draw contributes the covariance \(\Sigma_m=\operatorname{Cov}(Y_m)\).
Two distinct draws by the same client have cross covariance \(\Sigma_m/N\),
since their indices agree with probability \(1/N\). Different clients are
independent. Thus the expected risk is affine in \(1/N\), even after averaging
over the conditioning variables. Its endpoints are the risks for fresh draws
and for one record per client. Subtracting gives the formula for \(D_N\).
The sequence starts at \(D_1\) and tends monotonically to \(D_\infty\).
It takes both signs precisely when the endpoints have opposite signs.
When the signs differ, the crossing is at \(1-D_1/D_\infty\), with a tie if this is an integer.

For the signed gap, the quadratic terms in the model cancel and the terms
in \(\|Y\|^2\) agree in expectation. With
\(\bar Y_m=N^{-1}\sum_iY_{im}\), the remaining term is
\[
\epsilon_{\rm gen}(N)=\frac1M\sum_m
\mathbb E\langle X_m\mathcal A(S),\bar Y_m-\mu_m\rangle
=\frac1{MN}\sum_{m,j}\mathbb E\operatorname{tr}(X_m A_{mj}\Sigma_m).
\]
Each sampled response has covariance \(\Sigma_m/N\) with its own client
mean and zero covariance with all others. The matrices have the same law
for every \(N\), proving the gap identity.
\end{proof}

\begin{proof}[Calculation for the three-coordinate example]
Only coordinate 2 changes sides, so all other coordinates cancel in the comparisons. With \(q=1-\eta=511/512\), the update there is \(w^+=qw+\eta Y\).
The four server steps retain \(q^4\) of the anchor and give position \(j\) weight \(\eta q^{4-j}\). Client averaging retains \(q\) and gives each position weight \(\eta/4\).
To average the models at the start of the 64 rounds, multiply these weights by \(\sum_{\ell=0}^{62-t}q^{4\ell}/64\) and \(\sum_{\ell=0}^{62-t}q^\ell/64\), respectively, in round \(t\). The last round has zero weight.
For each \(0\le t\le62\), let \(d_t\) be the sum of the four resulting weights, \(u=\sum_t d_t\) and \(A\) the sum of the individual squared weights over all rounds. Geometric summation gives
\[
 A=\begin{cases}
 \displaystyle\frac{\sum_{j=1}^4 q^{2(4-j)}}{(\sum_{j=1}^4 q^{4-j})^2}\sum_t d_t^2,
 &\text{cut 1},\quad d_t=(1-q^{4(63-t)})/64,\\[5pt]
 \displaystyle\frac14\sum_t d_t^2,
 &\text{cut 2},\quad d_t=(1-q^{63-t})/64.
 \end{cases}
\]
Responses have unit variance. Two positions never share a record within a round. Across rounds they do so with probability \(1/(4N)\) by independent permutations and uniform local sampling. Independence of distinct records gives the output variance
\[
 V_{\rm out}=A+\frac{u^2-\sum_t d_t^2}{4N}.
\]

The conditional mean \(u/20\) is independent of indices and orders. Hence \(V_{\rm out}\) also equals the expected sum of squared total weights per record. An independent replacement changes all uses of a record together. The difference of two independent responses has variance two, so the expected squared change is twice the squared total weight of that record. Averaging gives a contribution of \(2V_{\rm out}/(4N)\) to \(\Delta_{\mathcal A}^2\).
The signed gap contribution is \(u/(4N)\) by the calculation above.
Both quantities are strictly smaller at cut 2 for every \(N\).
Indeed, all positive \(d_t\) decrease, the four normalized position weights become equal, and
\(u^2-\sum_t d_t^2=\sum_{t\ne s}d_t d_s\) decreases.

The bias is \((u-1)/20\), so coordinate 2 contributes \(\big[(1-u)^2/400+V_{\rm out}\big]/2\) to expected excess risk. Here \(V_{\rm out}/2\) equals \(N\) times this coordinate's contribution to \(\Delta_{\mathcal A}^2\). The bias term is independent of \(N\).
Cut 1 has smaller bias magnitude but higher variance. The sums at \(q=511/512\) put the intercept of \(D_N\) (cut 1 minus cut 2) between
\(-0.000224268\) and \(-0.000224267\), and the coefficient of \(1/N\) between
\(0.00498147\) and \(0.00498148\).
The difference decreases strictly with \(N\), changing sign between \(N=22\) and \(N=23\).

For a single anchor at round \(t\), the corresponding total weight from
round \(j<t\) is \((1-r)r^{t-1-j}\), with \(r=q^4\) at cut~1 and \(r=q\)
at cut~2. Later rounds have zero weight. The normalized weights within
each round are unchanged. Substituting these weights in \(u,A,V_{\rm out}\)
gives the risk of each anchor. For the randomized output we average these
risks over \(t=0,\ldots,63\), whereas the final model uses \(t=64\).
For \(1\le t\le64\) and \(j<t\), the ratio of the cut~1 to cut~2 round weights is
\((1+q+q^2+q^3)q^{3(t-1-j)}\ge (1+q+q^2+q^3)q^{189}>1\).
Thus cut~2 again has smaller variance and signed gap at every positive \(t\), with a tie at \(t=0\).
The risk differences satisfy
\[
\begin{array}{lcc}
&10^9D_\infty&10^8(D_1-D_\infty)\\
\text{Uniform round start}&(-148379,-148378)&(639668,639669)\\
\text{Final model}&(-231785,-231784)&(1737032,1737033)
\end{array}
\]
where each interval encloses the indicated value. The two crossings lie
in \((43,44)\) and \((74,75)\), respectively. Evaluating the average
model includes cross terms between different anchors. Averaging their
individual risks excludes these terms.
\end{proof}

\subsection[Deep linear networks (Eq.~\ref*{eq:main-deep-linear-direct-profile})]{Deep linear networks}
The network derivations below work on the common convex product region (including mixed states and comparison segments) and exhibit specific derivative constants for Assumption~\ref{ass:cut-layer-regularity}; whenever a proposed \(L_a\) or \(L_s\) would vanish, replacing it by an arbitrary \(\delta>0\) preserves \(L_a,L_s>0\) without affecting positive proposals.

For the scalar network of main-text Section~\ref{sec:case-deep-linear} (\(\rho,R_x>0\), \(1\le L_c\le L-1\)), the positive constants
\begin{equation}
\label{eq:architecture-deep-profile}
\begin{aligned}
\Lambda_{L_c}^2&=R_x^2L_c\rho^{2(L_c-1)},\qquad L_a=\rho^{2(L-L_c)},\\
L_s&=R_x^2(L-L_c)\rho^{2(L-1)}
 +R_{\rm res}R_x\sqrt{(L-L_c)(L-L_c-1)}\rho^{L-2},\\
L_{sa}&=\sqrt{L-L_c}\rho^{L-L_c-1}(R_x\rho^L+R_{\rm res})
\end{aligned}
\end{equation}
give main-text Eq.~(\ref{eq:main-deep-linear-direct-profile}).

\begin{proof}[Derivation of main-text Eq.~(\ref{eq:main-deep-linear-direct-profile}) and first-order progress]
Use the cut representation \(a=x\prod_{j\le L_c}w_j\) and
prediction \(q=x\prod_jw_j=a\prod_{j>L_c}w_j\).
Polynomial differentiation gives
\begin{equation}
\label{eq:architecture-deep-derivatives}
\begin{gathered}
\partial_{w_i}q=x\prod_{j\ne i}w_j,\quad
\partial_{w_iw_k}^2q=x\prod_{j\ne i,k}w_j\ (i\ne k),\quad
\partial_{w_iw_i}^2q=0,\\
\|D_ca\|_2^2=x^2\sum\nolimits_{i\le L_c}\prod_{j\le L_c,\,j\ne i}w_j^2
\le R_x^2L_c\rho^{2(L_c-1)}\quad(L_c\ge1),\\
\partial_{aa}^2\phi=\prod_{j>L_c}w_j^2\le\rho^{2(L-L_c)},\qquad
|\partial_a\phi|^2=(q-y)^2\prod_{j>L_c}w_j^2\le2\rho^{2(L-L_c)}\phi,\\
\|\nabla_cf\|_2^2=(q-y)^2\sum\nolimits_{i\le L_c}x^2\prod_{j\ne i}w_j^2
\le2R_x^2L_c\rho^{2(L-1)}f.
\end{gathered}
\end{equation}

For the server, the rank-one norm identity and
the \((L-L_c)(L-L_c-1)\) off-diagonal prediction Hessian entries yield
\begin{equation}
\label{eq:architecture-deep-server}
\begin{aligned}
&\nabla_{ss}^2f=\nabla_sq\nabla_sq^T+(q-y)\nabla_{ss}^2q,\qquad
\|\nabla_sq\|_2^2\le R_x^2(L-L_c)\rho^{2(L-1)},\\
&\|\nabla_{ss}^2q\|_2\le\|\nabla_{ss}^2q\|_{\rm F}
\le R_x\sqrt{(L-L_c)(L-L_c-1)}\rho^{L-2}\quad(L-L_c\ge2),\\
&\|\nabla_{ss}^2f\|_2\le L_s,\qquad
\|\nabla_sf\|_2^2=(q-y)^2\|\nabla_sq\|_2^2
\le2R_x^2(L-L_c)\rho^{2(L-1)}f\le2L_sf.
\end{aligned}
\end{equation}
When \(L-L_c=1\), \(\nabla_{ss}^2q=0\). The residual bound holds on each server segment, giving server smoothness, and the last line proves server self-bounding.

At the interface,
\begin{equation}
\label{eq:architecture-deep-interface}
\begin{aligned}
&D_s(\partial_a\phi)=(2q-y)\bigl[\nabla_s(\textstyle\prod_{j>L_c}w_j)\bigr]^T,\qquad
D_a(\nabla_s\phi)=(2q-y)\nabla_s(\textstyle\prod_{j>L_c}w_j),\\
&\bigl\|(2q-y)\nabla_s(\textstyle\prod_{j>L_c}w_j)\bigr\|_2
\le(|q|+|q-y|)\bigl\|\nabla_s(\textstyle\prod_{j>L_c}w_j)\bigr\|_2\\
&\quad \le(R_x\rho^L+R_{\rm res})\sqrt{L-L_c}\rho^{L-L_c-1}\quad(L-L_c\ge1).
\end{aligned}
\end{equation}
For fixed server state, activation and residual bounds persist on activation segments by affine interpolation; for fixed attained activation, server segments lie in the product domain. Multiplying \(L_{sa}\) by \(\Lambda_{L_c}\) gives \(\lambda_{L_c}\) in (35).
Similarly, the client Hessian \(\nabla_{cc}^2f=\nabla_cq\nabla_cq^T+(q-y)\nabla_{cc}^2q\) has \(L_c(L_c-1)\) off-diagonal prediction-Hessian entries, giving
\begin{equation}
\label{eq:architecture-deep-client}
\begin{aligned}
\|\nabla_{cc}^2f\|_2&\le\|\nabla_cq\|_2^2+|q-y|\|\nabla_{cc}^2q\|_{\rm F}\\
&\le R_x^2L_c\rho^{2(L-1)}+R_{\rm res}R_x\sqrt{L_c(L_c-1)}\rho^{L-2}=:\beta_c.
\end{aligned}
\end{equation}
The derivative formulas hold even at zero weights. The displayed upper bounds are positive because \(R_x,\rho>0\) and \(1\le L_c<L\).

For adjacent internal cuts (\(1\le L_c\le L-2\)) with \(d=L-L_c\) and \(M>1\), subtracting \([B_c(L_c)/M^2+B_s(L_c)]\) from \([B_c(L_c+1)/M^2+B_s(L_c+1)]\) gives
\[
R_x^2\rho^{2(L-1)}\left(\frac1{M^2}-1\right)
+R_{\rm res}R_x\rho^{L-2}\bigl[\sqrt{(d-1)(d-2)}-\sqrt{d(d-1)}\bigr]<0,
\]
since the first term is strictly negative and the second is nonpositive. Moreover, \(L_c(L-L_c)=L^2/4-(L_c-L/2)^2\), so \(\lambda_{L_c}\) peaks at the integer cut(s) nearest \(L/2\) (for \(L=2\), there is only one internal cut).

To compare first-order local progress across cuts, fix \(S\) and a common anchor \(\boldsymbol\omega\) with \(g=\nabla R_S(\boldsymbol\omega)\). At \(\eta=0\), each draw has conditional expected gradient \(\nabla R_{S_m}(\boldsymbol\omega)\) and every permutation visits each client once, so averaging only client endpoints yields \(\mathbb E[\boldsymbol\omega^+-\boldsymbol\omega\mid S,\boldsymbol\omega]=-\eta K(g_c,Mg_s)+O(\eta^2)\) and \(\mathbb E[R_S(\boldsymbol\omega^+)-R_S(\boldsymbol\omega)\mid S,\boldsymbol\omega]=-\eta K(\|g_c\|_2^2+M\|g_s\|_2^2)+O(\eta^2)\).
For \(p=\prod_j w_j\), \(\partial_{w_j}p=\prod_{i\ne j}w_i\) and \(\partial_{w_j}R_S=(\prod_{i\ne j}w_i)\partial_pR_S\), so
\[
\mathbb E[p^+-p\mid S,\boldsymbol\omega]
=-\eta K\left[\sum\nolimits_{j\le L_c}\prod_{i\ne j}w_i^2+M\sum\nolimits_{j>L_c}\prod_{i\ne j}w_i^2\right]\partial_pR_S(p)+O(\eta^2).
\]
Moving layer \(L_c+1\) to the client changes the bracket by \(-(M-1)\prod_{i\ne L_c+1}w_i^2\), reducing the first-order expected empirical-risk decrease by \(\eta K(M-1)(\partial_{w_{L_c+1}}R_S)^2\) for fixed \(M,K,S,\boldsymbol\omega\) as \(\eta\to0\).
\end{proof}

\subsection[Linear softmax heads (Eq.~\ref*{eq:main-linear-softmax-profile})]{Linear softmax heads}
Use the linear server, cross-entropy loss and positive bounds in main-text
Section~\ref{sec:case-linear-softmax}. The required derivative constants are
\begin{equation}
\label{eq:architecture-softmax-profile}
L_a=R_W^2/2,\quad L_s=R_a^2/2,\quad
L_{sa}=\sqrt2+R_WR_a/2.
\end{equation}
These choices give main-text Eq.~(\ref{eq:main-linear-softmax-profile}).

\begin{proof}[Derivation of main-text Eq.~(\ref{eq:main-linear-softmax-profile})]
For a logit vector \(u\), write \(p=\operatorname{softmax}(u)\) and
\(\mathbf{H}=\operatorname{Diag}(p)-pp^T\). The globally nonnegative logit loss
\(\psi(u)=\log\sum_ke^{u_k}-u_y\) has gradient \(p-e_y\) and Hessian \(\mathbf{H}\).
Since \(\mathbf{H}\) is symmetric,
\begin{equation}
\label{eq:architecture-softmax-logits}
\begin{aligned}
&\sum_j|\mathbf{H}_{ij}|=2p_i(1-p_i)\le\tfrac12,
\quad\|\mathbf{H}\|_2\le\tfrac12,\\
&\|p-e_y\|_2^2=(1-p_y)^2+\sum_{k\ne y}p_k^2\le2(1-p_y)^2\le2.
\end{aligned}
\end{equation}
Apply the row-sum inequality to a largest-magnitude eigenvector component
to obtain this norm bound. Global logit smoothness gives
\(0\le\psi(u-2\nabla\psi(u))\le\psi(u)-\|\nabla\psi(u)\|_2^2\), so
\(\|p-e_y\|_2^2\le\psi(u)\). At \(u=Wa\), for a matrix direction \(U\),
\begin{equation}
\label{eq:architecture-softmax-blocks}
\begin{alignedat}{2}
&\nabla_a\phi=W^T(p-e_y),&\quad& \nabla_W\phi=(p-e_y)a^T,\\
&\nabla_{aa}^2\phi=W^T\mathbf{H}W,&\quad& \|\nabla_{aa}^2\phi\|_2\le R_W^2/2,\\
&D_W\nabla_W\phi[U]=(\mathbf{H}Ua)a^T,
&\quad& \|D_W\nabla_W\phi[U]\|_{\rm F}\le\tfrac12R_a^2\|U\|_{\rm F},\\
&D_W\nabla_a\phi[U]=U^T(p-e_y)+W^T\mathbf{H}Ua,
&\quad& \|D_W\nabla_a\phi[U]\|_2\le(\sqrt2+R_WR_a/2)\|U\|_{\rm F},\\
&\|\nabla_a\phi\|_2^2\le R_W^2\|p-e_y\|_2^2\le R_W^2\phi,
&\quad& \|\nabla_W\phi\|_{\rm F}^2=\|p-e_y\|_2^2\|a\|_2^2\le R_a^2\phi.
\end{alignedat}
\end{equation}
These inequalities use \(\|Ua\|_2\le\|U\|_{\rm F}\|a\|_2\) and the
Frobenius norm of a rank-one matrix. The other mixed derivative is the
adjoint and has the same norm. Integration on the activation ball and
convex server domain proves all comparisons in \eqref{eq:architecture-softmax-profile}; the final
line proves the two self-bounds, including the one-class zero-loss case.
\end{proof}

\subsection[Smooth feedforward and residual networks (Eq.~\ref*{eq:main-feedforward-certificate})]{Smooth feedforward and residual networks}
\begin{proof}[Derivation of main-text Eq.~(\ref{eq:main-feedforward-certificate})]
Use the layer maps and nonnegative bounds \(a_j,b_i\) in main-text Section~\ref{sec:case-smooth-feedforward}, with distinct parameters \(W^i\) per layer. By the chain rule, submultiplicativity, and Cauchy--Schwarz,
\begin{equation}
\label{eq:architecture-layerwise-chain}
\|D_{W^i}h_{L_c}\|_2\le b_i\prod_{j=i+1}^{L_c}a_j,\qquad
\|D_{\boldsymbol\omega_c}h_{L_c}u\|_2^2
\le\left(\sum\nolimits_{i=1}^{L_c}b_i^2\prod_{j=i+1}^{L_c}a_j^2\right)\sum\nolimits_{i=1}^{L_c}\|u_i\|_2^2.
\end{equation}
Taking the supremum over unit \(u\) selects \(\Lambda_{L_c}=\bigl(\sum_{i=1}^{L_c}b_i^2\prod_{j=i+1}^{L_c}a_j^2\bigr)^{1/2}\), which yields the representation Lipschitz bound by the mean-value argument in Lemma~\ref{lem:cut-resolved-block-perturbation} and gives the feedforward line of main-text Eq.~(\ref{eq:main-feedforward-certificate}) via \(B_c=\Lambda_{L_c}^2L_a\).
For residual blocks, \(a_j\le1+\varepsilon_j\) and \(\prod_{j=i+1}^{L_c}(1+\varepsilon_j)^2\le\exp(2\sum_{j=i+1}^{L_c}\varepsilon_j)\) give the residual line (with \(\Lambda=B_c=0\) if the client block is empty).
Subtracting \([B_c(L_c)/M^2+B_s(L_c)]\) from \([B_c(L_c+1)/M^2+B_s(L_c+1)]\) gives \((B_c(L_c+1)-B_c(L_c))/M^2-[B_s(L_c)-B_s(L_c+1)]\), which is negative precisely when the adjacent-cut inequality after main-text Eq.~(\ref{eq:main-feedforward-certificate}) holds.
\end{proof}

\endgroup
% Leave figures and tables in the part of the experiment they describe.
\setlength{\intextsep}{10pt plus 2pt minus 2pt}
\setlength{\textfloatsep}{12pt plus 2pt minus 2pt}
\Needspace{8\baselineskip}
\section{Experimental Methods and Cut Comparisons}
\label{sec:experimental-details}

\subsection{Controlled convex and nonconvex experiments}
The three models in main-text Section~\ref{sec:analytical-experiments} use FP64, batch size one, seeds 0--99 and the sampling rules in main-text Section~\ref{sec:alg}.
For each seed, a separate data-independent random stream selects a client uniformly and then a record uniformly within that client. We replace it with an independent draw from the same client's distribution. The runs share initialization, client order and sample indices. We retain identical replacements and runs that never select the replaced position. Pointwise 95\% Student-\(t\) intervals use 99 degrees of freedom. We compute population risks analytically or by exact enumeration.

The squared-loss model uses \(f(\boldsymbol\omega;x,y)=\tfrac12(x^\top\boldsymbol\omega-y)^2\) in 8 dimensions (4 per block), initialized at \(0\): independent feature coordinates \(\pm1/\sqrt8\), \(y=x^\top(\boldsymbol1/\sqrt8+\mu_m)+\xi\) with balanced \(\mu_m=\pm\delta e_1\) and \(\xi=\pm\sigma\). Figure~\ref{fig:convex-paired}(a,b) sets \(\delta=0\), \(\sigma=0.1\), and \(M\in\{2,4,8,16\}\).

The coupled quadratic uses \(f(\boldsymbol\omega;y)=\tfrac12\|\boldsymbol\omega-y\|^2+\kappa(w_1-y_1)(w_2-y_2)\), initialized at \((1,1)\): \(y=\mu_m+\sigma\varepsilon\) with independent Rademacher \(\varepsilon\in\{\pm1\}^2\) (convex for \(0\le\kappa<1\)). Figure~\ref{fig:convex-paired}(c,d) sets \(\kappa=0.25\), \(\mu_m=0\), \(\sigma=0.1\), with paired risk-ratio Student-\(t\) intervals computed on the log scale and exponentiated.

The nonconvex cosine loss uses \(f(\boldsymbol\omega;x,y)=1-\cos(x^\top\boldsymbol\omega-y)\), initialized at \((0.2,-0.1)\): two Rademacher features scaled by \(1/\sqrt2\), balanced client phases \(\pi/6,\pi/3\), and Rademacher noise \(\sigma=0.1\). Figure~\ref{fig:main-data-budget-controls}(a) varies \(N\in\{8,32,128,512\}\) at \(M=4\). Figure~\ref{fig:main-data-budget-controls}(b) varies \(M\in\{2,4,8,16\}\) at \(MN=1024\).

For \(K\in\{1,2,4,8\}\) at fixed \(KT=256\) and \(\eta=2^{-14}\), we average the squared gradient norm over round starts relative to its initial value for each seed. Paired changes (\(K=8\) minus \(K=1\)) are \(+0.00046\) (\([-0.00117,+0.00209]\)) for SSL, \(+0.00012\) (\([-0.00030,+0.00053]\)) for SFL-V1, and \(+0.00046\) (\([-0.00052,+0.00143]\)) for SFL-V2.

\subsection{Fitting and population risk in the six-layer model}
\label{sec:case-study-methods}

For Figure~\ref{fig:case-excess-trace} and Table~\ref{tab:case-risk-decomposition}, we run SFL-V2 in FP64 at cuts~1--5. For each seed (0--99), we match the data, initialization \(w_j^{(0)}\sim 0.8+\mathrm{Unif}[-0.01,0.01]\) and sampling across cuts. We replace client~1's first record with an independent draw. By IID symmetry across clients and records, the expected squared distance is the same as for uniform replacement over \((i,m)\) in main-text Definition~\ref{def:on-average-l2-stability}.
Inputs are \(x=(\cos U,\sin U)\) with \(U\sim\mathrm{Unif}[0,2\pi)\), and labels are \(y=x_1/2-x_2/4+e\) with independent \(e\sim\mathrm{Unif}[-0.05,0.05]\), giving \(\mathbb E x_1^2=\mathbb E x_2^2=\frac12\), \(\mathbb E x_1x_2=0\), \(\mathbb E e=0\), \(\mathbb E e^2=0.05^2/3\).
For predictor \(px_1\) (\(p=\prod_{j=1}^6w_j\), which attains any real value via \(w_1=p\), \(w_{j>1}=1\)),
\begin{equation}
\label{eq:case-linear-exact-excess}
R(\boldsymbol\omega)=\frac{(p-1/2)^2}{4}+R^\ast_{\rm lin},\qquad
R^\ast_{\rm lin}=\frac{(1/4)^2}{4}+\frac{0.05^2}{6},
\end{equation}
where \((1/4)^2/4\) is approximation error from omitting \(x_2\).
On the pooled \(MN\) records, \(p_S^\ast=(\sum_n x_{n1}y_n)/(\sum_n x_{n1}^2)\) (set to \(0\) on the null event \(\sum_n x_{n1}^2=0\)) minimizes \(R_S\) with \(R_S(p)-R_S(p_S^\ast)=\frac{(p-p_S^\ast)^2}{2MN}\sum_n x_{n1}^2\ge0\).
Subtracting main-text Eq.~(\ref{eq:excess_decomp}) across two cuts cancels the empirical minimum, leaving the change in optimization error plus the change in signed generalization gap. Table~\ref{tab:case-risk-decomposition} uses the original dataset in each pair and 10,000 joint bootstrap resamples of the 100 seeds (seed 20261007).

All recorded iterates satisfied \(|w_j|\le1\).
With \(|x_1|\le1\) and residual bound~2, the smoothness bound \(\beta=6+2\sqrt{30}\) gives \(\eta MKT\beta_{L_c}\ge0.512(6+2\sqrt{30})>8.68\) for Figure~\ref{fig:case-excess-trace}(a), exceeding the \(1/2\) cap of the finite-horizon proof; the comparison therefore relies on the exact risk identity and the first-order update calculation from main-text Section~\ref{sec:case-deep-linear}.

\subsection{Image classification and language modeling}

ResNet-18 replaces the ImageNet stem with a $3\times3$ stride-one convolution, removes max pooling, and uses 32-group GroupNorm (no shared batch statistics). Cuts C0 and C1--C8 follow the stem and complete residual blocks, respectively. Training uses 4-pixel zero padding, random $32\times32$ crops, random horizontal flips, scaling by $1/255$, and channel normalization with means $(0.4914,\,0.4822,\,0.4465)$ and standard deviations $(0.2470,\,0.2435,\,0.2616)$; evaluation omits augmentation.

Cuts L6, L12 and L18 follow complete transformer blocks in Pythia. We fine-tune all parameters without dropout on 128-token AG News sequences. We strip whitespace from the \texttt{text} field, remove exact duplicates (giving training records priority) and discard records with $<2$ tokens. We truncate or pad to 128 tokens, using EOS only for masked padding and appending no EOS token.

Split seed 20260926 fixes disjoint training, replacement and validation pools (40,000, 5,000 and 5,000 for CIFAR-10; 95,977, 11,997 and 11,998 for AG News), keeping official test splits separate (10,000 images; 7,599 processed records). For both IID and Dirichlet partitions, we assign records to clients without replacement. For the latter, we draw class proportions once per client and allocate records in \(N\) passes, reshuffling clients each pass and renormalizing over nonempty classes.

Figure~\ref{fig:network-cut-main} uses $(M,N,K,T)=(8,4096,4,400)$, batch size 64, $\eta=0.1$ on CIFAR-10 (SSL/SFL-V1 at C0, C4, C8; SFL-V2 at C0--C8) and $(4,1024,2,512)$, batch size 4, $\eta=0.001$ on AG News (all protocols at L6, L12, L18).
During training, the active client samples each minibatch uniformly with replacement and differentiates the mean per-record loss (mean valid next-token loss per record for Pythia), giving budget $(\text{batch size})MKT$ (Figures~\ref{fig:convex-paired}--\ref{fig:case-excess-trace} use batch size 1).
We choose cuts, stepsizes and stopping points without using test data. Training weights records equally, whereas test PPL weights valid tokens equally. Figure~\ref{fig:network-cut-main} reports exploratory pointwise 95\% bootstrap intervals from 10,000 resamples of five matched seeds (seed 20261004).

\subsection{Data reuse and output choice in language models}
\label{sec:llm-formal}

Table~\ref{tab:llm-formal-settings} covers SFL-V2 at L6/L12/L18 and SSL/SFL-V1 at L12. We use FP32 SGD (\(\eta=0.001\), no momentum or weight decay), \(M=4\), \(K=2\), batches of four and fresh round permutations. Cuts share initialization, data and sampling seeds within each partition.

\begin{table}[!htbp]
\centering\small
\setlength{\heavyrulewidth}{0.7pt}
\setlength{\lightrulewidth}{0.35pt}
\setlength{\cmidrulewidth}{0.3pt}
\renewcommand{\arraystretch}{1.04}
\begin{tabular*}{\linewidth}{@{\extracolsep{\fill}}llrrrrr@{}}
\toprule
\multirow{2}{*}{\textbf{Dataset}} & \multirow{2}{*}{\textbf{Model}}
& \multicolumn{2}{c}{\textbf{Client data}} & \multicolumn{3}{c}{\textbf{Training}} \\
\cmidrule(lr){3-4}\cmidrule(l){5-7}
& & $N$ & \textbf{Sequence length} & $T$ & \textbf{Record draws} & \textbf{Runs} \\
\midrule
AG News 4k & \multirow{3}{*}{Pythia-410M} & 1,024 & 128 & 4,096 & 131,072 & 50 \\
AG News 32k & & 8,192 & 128 & 512 & 16,384 & 50 \\
AG News 65k & & 16,384 & 128 & 4,096 & 131,072 & 50 \\
\midrule
WikiText 16M & \multirow{2}{*}{Pythia-410M} & 8,192 & 512 & 4,096 & 131,072 & 25 \\
WikiText 67M & & 32,768 & 512 & 4,096 & 131,072 & 25 \\
WikiText 67M & Pythia-1.4B & 32,768 & 512 & 4,096 & 131,072 & 25 \\
\bottomrule
\end{tabular*}
\caption{Data size and sampling budgets for language-model cut comparisons. $N$ counts unique records per client;
draws include repeats. Sequence length counts token slots, including padding;
valid target counts vary across AG News records.
WikiText sizes count token positions in distinct training records.}
\label{tab:llm-formal-settings}
\end{table}

Before formal runs, WikiText stepsizes were chosen separately for Pythia-410M and Pythia-1.4B on seeds 10000--10001 ($M=4,N=8192,K=2,T=64$, batch size 4, 512-token records) from $\{10^{-4},3\times10^{-4},10^{-3}\}$ on SFL-V2 (L6, L12, L18) and SSL/SFL-V1 (L12) by relative change in 256-record validation NLL without touching test data; both chose $10^{-3}$, and AG News kept $0.001$.

We use IID and Dirichlet \(\alpha=0.1\) partitions on AG News and IID partitions on WikiText-103~\citep{merity2017pointer}. The two Pythia models share a tokenizer.

\Needspace{7\baselineskip}
We keep the official WikiText splits and give held-out articles priority during deduplication. We append EOS to each article and pack it into nonoverlapping 512-token records, dropping incomplete tails. Training, replacement and held-out articles are disjoint; the validation and test pools hold 459 and 528 records from 60 articles each (269,808 predicted test tokens), and pretraining overlap was not audited.
Curve subsets use 256 AG News or 2,048 WikiText training records and 256 AG News or all 459 WikiText validation records; full test uses all 7,599 AG News or 528 WikiText records.

\begin{table}[!htbp]
\centering\small
\setlength{\tabcolsep}{5pt}
\setlength{\heavyrulewidth}{0.7pt}
\setlength{\lightrulewidth}{0.35pt}
\setlength{\cmidrulewidth}{0.3pt}
\renewcommand{\arraystretch}{1.04}
\newcommand{\wikichange}[2]{$#1$ & $[#2]$}
\begin{tabular*}{.86\linewidth}{@{\extracolsep{\fill}}lrrr@{}}
\toprule
\textbf{Model} & \textbf{Token slots} & \textbf{PPL change (\%)} & \textbf{95\% interval} \\
\midrule
\multirow{2}{*}{Pythia-410M} & 16M & \wikichange{+0.59}{+0.55,+0.62} \\
                    & 67M & \wikichange{+0.79}{+0.77,+0.81} \\
Pythia-1.4B & 67M & \wikichange{+0.55}{+0.54,+0.57} \\
\bottomrule
\end{tabular*}
\caption{WikiText-103 test PPL change from L6 to L18 (SFL-V2, IID, token slots in distinct training records). Entries give geometric means of paired L18/L6 ratios minus one (\%) and exploratory pointwise 95\% bootstrap intervals (10,000 five-seed resamples); all seeds favor L6 at \(T=4,096\).}
\label{tab:wikitext-cut-contrasts}
\end{table}

For Table~\ref{tab:wikitext-cut-contrasts} and main-text Table~\ref{tab:llm-formal-cut-contrasts}, 10,000 five-seed resamples (seed 20261018) apply \(100(\exp(\cdot)-1)\) to the mean paired difference in final token-weighted test NLL (L18 minus L6). In shorter-budget AG News 32k runs (512 rounds, 16,384 draws; Table~\ref{tab:llm-formal-settings}), L18 raises test PPL by \(+1.85\%\) (\([+1.79,+1.90]\%\)) under IID and \(+1.74\%\) (\([+1.44,+2.08]\%\)) under Dirichlet \(\alpha=0.1\); all seeds agree on sign within each setting (exact two-sided sign test \(p=0.0625\), Holm-adjusted \(0.5625\) across all nine settings).

\Needspace{15\baselineskip}
\begin{table}[H]
\centering\small
\renewcommand{\arraystretch}{1.12}
\begin{tabular*}{.88\linewidth}{@{\extracolsep{\fill}}lrrrr@{}}
\toprule
\multirow{2}{*}{\textbf{Partition}} & \multicolumn{2}{c}{\textbf{4,096 records}} &
\multicolumn{2}{c}{\textbf{65,536 records}}\\
\cmidrule(lr){2-3}\cmidrule(l){4-5}
& Random round & Final & Random round & Final\\
\midrule
IID & $-0.59610$ & $-0.57248$ & $+0.01575$ & $+0.01153$\\
Dirichlet (\(\alpha=0.1\)) & $-0.59569$ & $-0.56260$ & $+0.01574$ & $+0.00892$\\
\bottomrule
\end{tabular*}
\caption{AG News test NLL per record (L18 minus L6) at a shared uniform round start and at completion (five matched seeds, 131,072 draws).}
\label{tab:ag-output}
\end{table}

To isolate the effect of the output rule, we use the same mean per-record test NLL for both outputs in Table~\ref{tab:ag-output}. For each seed, we sample one round uniformly from \(0,\ldots,T-1\) and use it for all cuts. Under both output rules and partitions, all five pairs favor L18 at 4,096 records and L6 at 65,536.

\Needspace{10\baselineskip}
For each of nine settings and five seeds, we compare L6, L12 and L18 retrospectively. At \(T/16\) (round 32 or 256), token-weighted validation NLL on the fixed subsets selects the same best cut as final test NLL in 44 of 45 triples. These comparisons share evaluation pools. Validation selects L18 in all ten 4,096-record AG News triples and L6 otherwise. In the sole mismatch (non-IID AG News, 65,536 records, seed~2), L12 beats L6 on the test set by \(0.000470\) NLL. Agreement falls to 43 of 45 at both \(7T/8\) and \(T\).

At initialization, let \(G_c,G_s\) denote the squared block norms of the gradient of the mean per-record training loss on a fixed subset. These differ from the uniform bounds \(B_c,B_s\). Moving one layer to the client reduces \(G_c/M^2+G_s\) by \(1-M^{-2}\) times that layer's squared gradient norm. Minimizing this score selects L18 in all 45 triples, agreeing with the final test choice in the ten 4,096-record comparisons alone.

\end{document}